\documentclass[3p,number,times,fleqn,preprint]{elsarticle}

\usepackage{times}
\usepackage{stackengine}
\usepackage{comment}
\usepackage{soul}
\usepackage{url}
\usepackage[hidelinks]{hyperref}
\usepackage[utf8]{inputenc}
\usepackage[small]{caption}
\usepackage{graphicx}
\usepackage{amsmath}
\usepackage{booktabs}
\usepackage{tikz}
\usepackage{multirow}
\usepackage{algorithm}
\usepackage{algorithmic}
\usepackage[switch]{lineno}
\usepackage{xspace}

\usepackage{latexsym}
\usepackage{amsfonts}
\usepackage{amssymb}
\usepackage{enumitem}

\pgfdeclarelayer{background}
\pgfdeclarelayer{foreground}
\pgfsetlayers{background,main,foreground}

\usepackage{amsthm}
\newtheorem{theorem}{Theorem}

\newtheorem{example}[theorem]{Example}
\newtheorem{proposition}[theorem]{Proposition}
\newtheorem{lemma}[theorem]{Lemma}

\usepackage{tikz}
\usetikzlibrary{automata}
\usetikzlibrary{positioning,arrows,fit,calc}
\usetikzlibrary{decorations.pathmorphing}
\usetikzlibrary{shapes}
\usetikzlibrary{backgrounds}
\usepackage{multirow}
\usepackage{booktabs}
\usepackage{xcolor,colortbl}
\usepackage{setspace}
\usetikzlibrary{decorations.pathreplacing} 
\usetikzlibrary{matrix}

\usepackage{thmtools,thm-restate}

\usepackage{pifont}

\newcommand{\avec}[1]{\boldsymbol{#1}}

\newcommand{\LTL}{\textsl{LTL}}

\newcommand{\D}{\mathcal{D}}
\newcommand{\nxt}{{\ensuremath\raisebox{0.25ex}{\text{\scriptsize$\bigcirc$}}}}

\newcommand{\op}{{\boldsymbol{o}}}

\newcommand{\Abox}{\mathcal D}

\newcommand{\q}{\ensuremath{\boldsymbol{q}}\xspace}

\newcommand{\qr}{\boldsymbol{r}}

\newcommand{\sig}{\mathit{sig}}

\newcommand{\Qp}{\mathcal{Q}_p}
\newcommand{\dep}{\mathit{dp}}

\usepackage[mathscr]{euscript}
 \let\mathscr\relax
\usepackage[scr]{rsfso}

\newcommand{\tp}{t_+}
\newcommand{\tm}{t_-}
\newcommand{\cp}{\alpha}
\newcommand{\cm}{\zeta}
\newcommand{\tpcp}{t_+^{\alpha}}
\newcommand{\tmcm}{t_-^{\zeta}}

\tikzset{
  basic box/.style = {
    shape = rectangle,
    align = center,
    draw  = #1,
    rounded corners},
  header node/.style = {
    font          = \strut\Large\ttfamily,
    text depth    = +0pt,
    fill          = white,
    draw},
  header/.style = {%
    inner ysep = +1.5em,
    append after command = {
      \pgfextra{\let\TikZlastnode\tikzlastnode}
      node [header node] (header-\TikZlastnode) at (\TikZlastnode.north) {#1}
    }
  },
  hv/.style = {to path = {-|(\tikztotarget)\tikztonodes}},
  vh/.style = {to path = {|-(\tikztotarget)\tikztonodes}},
  fat blue line/.style = {ultra thick, blue}
}

\newcommand{\slin}[3]
{
{
\scriptsize
\draw[-, very thick] ($({#1}) +(0,0.09)$) -- node[above=0.1] {#2}  node[below=0.1] {#3} ($({#1}) +(0,-0.09)$);
}
}

\newcommand{\NL}{\textsc{NL}}
\newcommand{\NP}{\textsc{NP}}
\newcommand{\coNP}{\textsc{coNP}}

\newcommand{\LogSpace}{\textsc{L}}
\newcommand{\NLogSpace}{\textsc{NL}}
\newcommand{\PTime}{\textsc{P}}

\newcommand{\ExpTime}{\textsc{ExpTime}}

\newcommand{\OptP}{\sharp {\cdot} \textsc{OptP}[\log n]}

\newcommand{\Dmc}{\ensuremath{\mathcal{D}}\xspace}

\newcommand{\Q}{\mathcal{Q}}

\newcommand{\Qnd}{\mathcal{Q}[\nxt\Diamond]}
\newcommand{\Qpd}{\mathcal{Q}_p[\Diamond]}
\newcommand{\Qpnd}{\mathcal{Q}_p[\nxt\Diamond]}
\newcommand{\Qint}{\ensuremath{\mathcal{Q}_{\textit{in}}}\xspace}

\newcommand{\sQpnd}{\mathcal{Q}^\sigma_p[\nxt\Diamond]}

\newcommand{\sQpd}{\mathcal{Q}^\sigma_p[\Diamond]}

\newcommand{\fr}{\mathcal{F}}
\newcommand{\frs}{\mathcal{F}\!\!_s}
\newcommand{\frw}{\mathcal{F}\!\!_w}

\newcommand{\sepa}{\mathsf{fit}}
\newcommand{\sepms}{\mathsf{spec}}
\newcommand{\sepmg}{\mathsf{gen}}
\newcommand{\short}{\mathsf{short}}
\newcommand{\lng}{\mathsf{long}}

\newcommand{\blockE}{\boldsymbol{e}}
\newcommand{\blockF}{\boldsymbol{f}}
\newcommand{\blockT}{\boldsymbol{t}}
\newcommand{\blockS}{\boldsymbol{s}}
\newcommand{\blockA}{\boldsymbol{a}}
\newcommand{\blockN}{\boldsymbol{n}}
\newcommand{\blockB}{\boldsymbol{b}}

\begin{document}
	
\begin{frontmatter}

\title{The Space of Fitting Queries for Temporal Data Examples}


\author[bbk]{Vladislav Ryzhikov}
\ead{v.ryzhikov@bbk.ac.uk}

\author[liv]{Frank Wolter}
\ead{wolter@liverpool.ac.uk}

\author[bbk]{Michael Zakharyaschev}
\ead{m.zakharyaschev@bbk.ac.uk}

\address[bbk]{School of Computing and Mathematical Sciences, Birkbeck, University of London, UK}
\address[liv]{Department of Computer Science, University of Liverpool, UK}

\begin{abstract}
	A query fits a set of positive and negative data examples if it returns all positive examples and none of the negative ones. Fitting queries underpin the query-by-example paradigm, serve as summaries of positive examples, and define the search space for query learning. In this article, we investigate this space for temporal data and temporal conjunctive path queries. We first determine the computational complexity of two fundamental problems: \emph{existence}, which asks whether any fitting query exists, and \emph{verification}, which asks whether a given query fits a given set of examples. We then analyse the structure of the fitting space, establishing tight complexity bounds for the existence and verification of ({\it i}) most specific (logically strongest), ({\it ii}) most general (logically weakest), and ({\it iii}) shortest and longest fitting queries. We also determine the complexity of deciding uniqueness of such queries and of counting them. Most of our results are accompanied by optimal  algorithms for constructing fitting queries. Finally, we outline a SAT encoding of fitting queries, which offers an alternative way of constructing the required queries using off-the-shelf SAT solvers. 
\end{abstract}


\end{frontmatter}


\section{Introduction}\label{intro}

A logical formula is said to \emph{fit} (or separate, or be consistent with) a set $E = (E^{+},E^{-})$ of positive and negative data examples if it is true in every positive example and false in every negative one. When the formula is regarded as a query, this means that all positive examples are returned as answers to the query and no negative example is.

Fitting formulas and queries have been studied extensively in knowledge representation (KR), database theory, and database management. In KR, they play a central role in work on least general generalisations of examples~\cite{Plotkin,Nebel91} and on concept and query learning from examples, for instance, of temporal logic formulas~\cite{DBLP:conf/aips/CamachoM19,DBLP:conf/tacas/RahaRFN22}, of description logic concepts~\cite{polconceptlearning,DBLP:conf/nesy/SarkerXDRH17,DBLP:conf/dlog/GortworstOOT26}, of SHACL shapes~\cite{DBLP:conf/semweb/GortworstOOT26}, and of queries under ontologies~\cite{DBLP:journals/ai/JungLPW22}. In databases, they lie at the core of the query-by-example paradigm, which supports database users in constructing queries and schema mappings from  data examples~\cite{DBLP:journals/tods/AlexeCKT11,martins2019reverse,DBLP:journals/sigmod/CateFJL23}. Fitting queries also underpin inductive logic programming~\cite{DBLP:journals/ml/CropperDEM22} and have more recently been proposed for automated feature extraction in classifier engineering~\cite{DBLP:journals/tods/KimelfeldR18,DBLP:journals/jcss/BarceloBDK21}.

Three basic algorithmic problems are fundamental to the study of fitting queries:
\begin{description}
\item[\emph{fitting verification}:] given a query $\q$ from a class $\mathcal{Q}$ and an example set $E$, decide whether $\q$ fits $E$;

\item[\emph{fitting existence}:] given $E$ and $\Q$, decide whether there exists a query $\q\in \mathcal{Q}$ that fits $E$;

\item[\emph{fitting query computation}:] given $\Q$ and $E$, compute a query $\q \in \Q$ that fits $E$ or report that none exists.
\end{description}
While these problems are basic and central to many other tasks, typical applications require more than an arbitrary fitting query: one usually seeks queries that occupy a particular position within the space $\sepa(E,\mathcal{Q})$ of all queries in $\mathcal{Q}$ that fit $E$. The three positions most commonly considered in the literature are:
\begin{itemize}
\item[--] \emph{most specific} (or logically strongest) queries in $\sepa(E,\mathcal{Q})$, denoted $\sepms(E,\mathcal{Q})$;

\item[--] \emph{most general} (or logically weakest) queries in $\sepa(E,\mathcal{Q})$, denoted $\sepmg(E,\mathcal{Q})$;

\item[--] \emph{shortest} queries in $\sepa(E,\mathcal{Q})$. 
\end{itemize}
The interest in most specific fitting queries arises in KR applications where one wishes
to capture the maximal amount of information entailed by the positive examples. If the most specific query is unique, one obtains a single query that summarises---and potentially explains---the content of the positive examples~\cite{DBLP:conf/ijcai/Baader03,DBLP:phd/de/Turhan2007,DBLP:journals/ws/ColucciDGS16,aaaithis,DBLP:conf/semweb/GortworstOOT26}. If they exist, most specific fitting queries can be constructed from the positive examples alone, without reference to the negative ones. By contrast, most general fitting queries rely on the negative examples and summarise the minimal information from the positive examples needed to distinguish them from the negative ones. If it is unique, the most general fitting query therefore provides a single weakest generalisation of the positive examples.
Computing shortest queries is the standard approach when fitting is used in learning applications. Shortest queries reflect Occam's razor, according to which one should prefer a hypothesis of minimal description length among all hypotheses that fit the examples~\cite{10.1145/76359.76371}.

Studying the most specific (logically strongest) and most general (logically weakest) fitting queries also yields a succinct description of the full space $\sepa(E,\mathcal{Q})$. 
This \emph{fitting space} forms a convex subset of $\mathcal{Q}$ with respect to the containment (or logical entailment) relation $\q \models \q'$ between queries $\q, \q' \in \mathcal{Q}$, and is an instance of the more general notion of version spaces~\cite{DBLP:journals/ai/Mitchell82}. 
If $\sepa(E,\mathcal{Q})$ is finite, it can be represented by its extremal elements, namely the most specific and most general fitting queries for $E$ in $\mathcal{Q}$. In fact, many known algorithms check the existence of a fitting query by looking for a most specific
one~\cite{DBLP:conf/icdt/CateD15,DBLP:conf/icdt/Barcelo017,GuJuSa-IJCAI18,DBLP:conf/ijcai/FunkJLPW19,DBLP:journals/sigmod/CateFJL23}. 

A comprehensive structural and complexity analysis of the most specific and most general fittings in the class of first-order conjunctive queries (CQs), which play a fundamental role in database theory, was recently carried out in~\cite{tenCate2026Extremal,DBLP:conf/pods/CateDFL23}. Our ultimate aim is to understand the structure of fitting spaces for \emph{temporal} data examples, in which each fact (tuple) is equipped with a timestamp from a linearly ordered timeline indicating when it occurred.

Most temporal query languages proposed in the database and knowledge representation literature (see, e.g.,~\cite{DBLP:reference/db/ChomickiT18a,BaBL-JWS15,BoLT-JWS15,DBLP:journals/ai/ArtaleKKRWZ21} and references therein) contain as their core the class $\Qnd$ of conjunctive queries in propositional linear temporal logic \LTL{} over the timeline $(\mathbb N, <)$, built using the operators $\land$ (conjunction), $\nxt$ (next time), and $\Diamond$ (eventually). The remaining two standard \LTL-operators---always in the future and until---involve universal quantification.
Data instances for $\Qnd$-queries are sequences $\delta_{0}, \dots, \delta_{n}$ representing temporal evolutions, where each $\delta_{i}$ is the set of atomic propositions that are true at time point $i$.
(We note in passing that relaxing conjunctive queries to positive existential ones by allowing disjunction yields trivial fitting queries: one can simply take the disjunction of all positive examples, viewed as formulas.)

\begin{example}\label{exm:1}\em
Consider the following logs of events $A$, $B$, $C$ recorded during three different runs of some system:\\
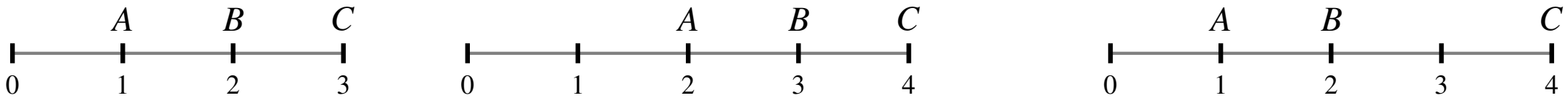
\centerline{
\begin{tikzpicture}[nd/.style={draw,thick,circle,inner sep=0pt,minimum size=1.5mm,fill=white}]
\draw[thick,gray,-] (0,0) -- (3,0);
\slin{0,0}{}{\scriptsize$0$};
\slin{1,0}{\small$A$}{\scriptsize$1$};
\slin{2,0}{\small$B$}{\scriptsize$2$};
\slin{3,0}{\small$C$}{\scriptsize$3$};
\end{tikzpicture}
\qquad
\begin{tikzpicture}[nd/.style={draw,thick,circle,inner sep=0pt,minimum size=1.5mm,fill=white}]
\draw[thick,gray,-] (0,0) -- (4,0);
\slin{0,0}{}{\scriptsize$0$};
\slin{1,0}{}{\scriptsize$1$};
\slin{2,0}{\small$A$}{\scriptsize$2$};
\slin{3,0}{\small$B$}{\scriptsize$3$};
\slin{4,0}{\small$C$}{\scriptsize$4$};
\end{tikzpicture}
\qquad\qquad
\begin{tikzpicture}[nd/.style={draw,thick,circle,inner sep=0pt,minimum size=1.5mm,fill=white}]
\draw[thick,gray,-] (0,0) -- (4,0);
\slin{0,0}{}{\scriptsize$0$};
\slin{1,0}{\small$A$}{\scriptsize$1$};
\slin{2,0}{\small$B$}{\scriptsize$2$};
\slin{3,0}{}{\scriptsize$3$};
\slin{4,0}{\small$C$}{\scriptsize$4$};
\end{tikzpicture}
}\\
For instance, event $A$ could mean high temperature (say, above $1000^\circ$C), $B$ high power (say, above 10\,MW), and $C$ low power (below 0.2\,MW). Suppose the first two runs ended in system crashes, while the third run was successful. Treating the first two logs as positive examples (in $E^+$) of a crash and the third as a negative example (in $E^-$), we can interpret the $\Qnd$-queries that fit $E = (E^+,E^-)$ as possible explanations of the observed phenomenon. The space of such explanations, $\sepa(E, \Qnd)$, includes, for example, the queries
\begin{equation*}
\q_1 = \Diamond \big(A \land \nxt (B \land \nxt C)\big), \quad \q_2 = \Diamond (A \land \nxt \nxt C), \quad \q_3 = \Diamond (B \land \nxt C), \quad \q_4 = \Diamond A \land \Diamond C \land \Diamond\Diamond (B \land \nxt C),
\end{equation*}
all of which hold at time point $0$ in the positive examples and fail in the negative one.
Query $\q_1$ says that a crash might be caused by high temperature followed immediately by an instant power drop from high to low. By contrast, $\q_2$ and $\q_3$ suggest that high temperature either followed two steps later by lower power or an instant power drop alone could each be sufficient to cause a crash.
In fact, $\q_1$ is the unique most specific---logically strongest---explanation in $\sepa(E, \Qnd)$, while $\q_2$ and $\q_3$ are the non-equivalent most general---logically weakest---ones. Explanation $\q_4$ is weaker than $\q_1$ but stronger than $\q_3$.
Note also that no explanation using $\Diamond$ alone exists. \qed
\end{example}

An apparent difference between queries $\q_1$ and $\q_4$ is that positive examples of $\q_1$ must contain occurrences of the events of interest $A$, $B$, $C$ in a fixed order---first $A$, then $B$, then $C$---whereas positive examples of $\q_4$ are not constrained to any particular order of these events, except that at least one  occurrence of $C$ must immediately follow an occurrence of $B$ at time $\ge 2$. We call queries of the former type \emph{path queries} and those of the latter type \emph{branching queries}, where each branch is itself a path query.
%
%
This article considers only path queries; branching queries require different techniques and are left for a forthcoming paper whose results are previewed in Section~\ref{sec:conc}.

Thus, the focus of this article is the class $\Qpnd$ of path queries of the form
\[
\q = \rho_0 \land \op_1 \big(\rho_1 \land \op_2 (\rho_2 \land \dots \land \op_n \rho_n) \big),
\]
where the $\rho_i$ are conjunctions of atoms (propositional variables) and $\op_i \in \{\nxt, \Diamond\}$. We also  consider two important subclasses of $\Qpnd$:
\begin{itemize}
\item[--] the class $\Qpd$ of \emph{path $\Diamond$-queries}, which do not use $\nxt$, and
	
\item[--] the class $\Qint$ of \emph{interval queries} where $\rho_{0}=\top$ (the empty conjunction, i.e., the logical constant $\top$ for truth), $\op_{1}=\Diamond$, $\rho_1 \ne \top$, and $\op_{i}=\nxt$, for $1 < i \le n$.
\end{itemize}
Intuitively, queries in $\Qint$ single out an interval of a fixed length starting at some time point $\geq 1$. For instance, $\q_{1}$ and $\q_{3}$ from Example~\ref{exm:1} are in $\Qint$, and $\q_2$ can be equivalently represented as $\q_2 = \Diamond (A \land \nxt (\top \land \nxt C))$, which is also in $\Qint$.
Answering queries in $\Qpd$ and $\Qint$ as well as the fitting problems for these classes bears some resemblance to classical string matching~\cite{DBLP:books/daglib/0020103}, a connection we discuss further in Section~\ref{related}.

The aim of this article is to investigate the \emph{computational complexity} of the following existence, verification, and counting problems for each query class $\Q \in \{\Qpnd, \Qpd, \Qint\}$:
\begin{description}
\item[\emph{fitting existence}:] is $\sepa(E,\Q) \ne \emptyset$?

\item[\emph{fitting verification}:] is a query $\q$ in $\sepa(E,\Q)$? do we have $\q \in \mathsf{extrem}(E,\Q)$? is $\q$ the unique element of $\sepa(E,\Q)$? is $\q$ the unique element of $\mathsf{extrem}(E,\Q)$?

\item[\emph{fitting counting}:] determine the cardinality $|\sepa(E,\Q)|$ of $\sepa(E,\Q)$ and $|\mathsf{extrem}(E,\Q)|$ of $\mathsf{extrem}(E,\Q)$; and decide whether $|\sepa(E,\Q)| = 1$ or $|\mathsf{extrem}(E,\Q)| =1$.
\end{description}
Here, uniqueness is understood modulo equivalence and $\mathsf{extrem}$ ranges over $\sepms$, $\sepmg$, $\short$, and $\lng$, where $\short(E,\Q)$ and $\lng(E,\Q)$ denote the sets of queries $\q \in \sepa(E,\Q)$ with the smallest and largest number of (nested) temporal operators, respectively, assuming $\rho_n \ne \top$. Note that the last two sets comprise the shortest and longest queries with respect to \emph{temporal depth} rather than the total number of query symbols. For example, the query $A \land B \land C$ is deemed shorter than $\nxt \nxt A$. In other words, we adopt the \emph{temporal Occam's razor}: when multiple explanations fit the evidence, the one requiring the fewest assumptions about time is preferable. (In fact, our techniques easily  extend to the total number of query symbols, as will be demonstrated in the  forthcoming paper on branching queries, where temporal depth is less appropriate.) 
Counting fitting queries provides a quantitative measure of the extent to which the given examples determine a query in the chosen query language. From a learning perspective, counting the number of shortest fitting queries measures the ambiguity that remains after adopting a standard simplicity bias. From a knowledge representation perspective, counting most specific fitting queries reveals the multiplicity of logically incomparable maximal summaries of the positive examples, whereas counting most general fitting queries provides the multiplicity of logically minimal conditions that distinguish the positive examples from the negative ones. 

Our first main contribution is tight complexity bounds for fitting existence together with algorithms constructing a fitting query. The complexity results are summarised in Table~\ref{T:sep-existence}, where we distinguish the cases in which the number of all examples is bounded, only the number of positive examples is bounded, and the unbounded case (which behaves in the same way as the bounded number of negative examples case). While the bounded cases might be less relevant for learning applications, in KR applications, most specific queries are typically derived from a  small number of examples. (Throughout the article we use standard names for complexity classes. Thus, $\text{AC}^0$ denotes the class of languages recognisable by Boolean circuits of constant depth and polynomial size (equivalently, those describable by first-order formulas with $+$ and $\times$), and \LogSpace{} (\NLogSpace{}) denotes the class of decision problems solvable by a deterministic (respectively, non-deterministic) Turing machine in logarithmic space~\cite{DBLP:books/daglib/0023084}.)

\begin{table}[htp]
\begin{center}
		\begin{tabular}{c|c|c|c}
			{query class} & $\mathsf{b}^+$ and $\mathsf{b}^-$ & $\mathsf{b}^+$ & $\mathsf{b}^-$ {or unbounded} \\
			\hline
			$\Qpd$, \ $\Qpnd$ & $\NLogSpace${-complete} [Th.~\ref{thm:ptimeproofs1}, \ref{thm:ptimeproofs2}] & $\NP${-complete} [Th.~\ref{thm:NPforthree}] & $\NP${-complete} [Th.~\ref{thm:NPforthree}]   \\
			$\Qint$ & { in } $\text{AC}^0$ [Th.~\ref{thm:ac0}] & { in }$\text{AC}^0$ [Th.~\ref{thm:ac0}] & $\NP${-complete} [Th.~\ref{thm:intervalNP}]
		\end{tabular}%
\caption{Complexity of fitting existence for a given example set $E$, where $\mathsf{b}^+$\,/\,$\mathsf{b}^-$ means that $|E^+|$\,/\,$|E^-|$ is bounded.}
\label{T:sep-existence}
	\end{center}
\end{table}

The results of Table~\ref{T:sep-existence} stand in sharp contrast to the case of CQs, where fitting existence is \textsc{coNExpTime}-complete in the unbounded case~\cite{DBLP:conf/icdt/CateD15,DBLP:conf/cp/Willard10}, and \ExpTime-complete even for acyclic queries~\cite{DBLP:conf/ijcai/FunkJLPW19}. One can also readily show that, in the bounded case, these problems remain \NP- and \PTime-hard, respectively.

To establish the complexity results of Table~\ref{T:sep-existence}, we first determine the complexity of query containment, which turns out to be in $\text{AC}^0$ for $\Qint$ and in \LogSpace{} (but not in $\text{AC}^0$) for $\Qpd$ and $\Qpnd$. (For comparison, query containment is \NP-complete for arbitrary CQs~\cite{Chandra&Merlin77} and \textsc{LogCFL}-complete for tree-shaped and bounded treewidth CQs~\cite{DBLP:conf/icalp/GottlobLS99}.)
For the upper bounds in Table~\ref{T:sep-existence}, we develop a new way of representing the positive and negative examples in a single product-like structure, where fitting queries correspond to certain paths. 
This data structure enables us not only to derive optimal complexity upper bounds but also to extract fitting queries explicitly. Our approach differs substantially from the dynamic programming approaches used in string matching, 
which typically yield polynomial-time but not optimal complexity bounds.

\begin{table}[htp]
\begin{center}
		\begin{tabular}{c|c|c|c}
query class	  & $\q \in \sepms/\sepmg(E,\mathcal{Q})$? & $\q \in \sepms/\sepmg(E,\mathcal{Q})$ unique? & $\q \in \short/\lng(E,\mathcal{Q})$? \\\hline
			$\Qpd$, $\Qpnd$, $\Qint$ & in \LogSpace{}  [Th.~\ref{cor:most}] & $\coNP$-complete [Th.~\ref{thm:uniqueveri}] & $\coNP$-complete [Th.~\ref{thm:vercount}]
		\end{tabular}
\caption{Complexity of fitting verification for input $\q$ and $E$.}
\label{T:verification}
\end{center}
\end{table}%

Our second main contribution is a complexity analysis of fitting verification, summarised in Table~\ref{T:verification}. For all three query classes, checking whether a given query is a most specific or most general fitting query is tractable (in fact, in \LogSpace{}). To establish these upper bounds, we show that suitable strengthening and weakening frontiers can be computed in logarithmic space. These frontiers reduce the verification of extremality to checking whether a polynomial number of strictly stronger or weaker queries fit the examples. In sharp contrast, deciding whether a given query is the unique most specific or most general fitting query is $\coNP$-complete. The same complexity is obtained for verifying whether a given query is a shortest or longest fitting query. 

\begin{table}[htp]
\begin{center}
\begin{tabular}{c|c|c|c|c|c|c}
&\multicolumn{3}{c|}{$\Qpd/\Qpnd$} & \multicolumn{3}{c}{$\Qint$}\\\hline
		 & $\mathsf{b}^+$ and $\mathsf{b}^-$ & $\mathsf{b}^+$ & $\mathsf{b}^-$ {or unb.} & $\mathsf{b}^+$ and $\mathsf{b}^-$ & $\mathsf{b}^+$ & $\mathsf{b}^-$ {or unb.} \\
\hline
 count $|\sepa|$, $|\sepmg|$ & \multicolumn{6}{c}{$\sharp \PTime$-c.\ [Th.~\ref{thm:main11}]}   \\\hline
count $|\sepms|$ &  ? & \multicolumn{2}{c|}{$\sharp \PTime$-c. [Th.~\ref{thm:main11}, \ref{thm:main11b}]} & \multicolumn{2}{c|}{in FP [Th.~\ref{th:unique-count-main}] } & $\sharp \PTime$-c.\ [Th.~\ref{thm:main11}]\\\hline
 count $|\short|$, $|\lng|$ & $\sharp \PTime$-c. [Th.~\ref{Optc}]& \multicolumn{2}{c|}{$\OptP$-c.\ [Th.~\ref{Optc}]} & \multicolumn{2}{c|}{$\sharp \PTime$-c. [Th.~\ref{Optc-nxt}]} & $\OptP$-c.\ [Th.~\ref{Optc-nxt}] \\\hline
$|\sepa| = 1$? & in \PTime{} [Th.~\ref{th:unique-count-main}] & \multicolumn{2}{c|}{ \textup{US}-c.\ [Th.~\ref{thm:main11}, \ref{thm:main11b}]} & \multicolumn{2}{c|}{in \PTime{} [Th.~\ref{th:unique-count-main}]} & \textup{US}-c.\ [Th.~\ref{thm:main11}] \\\hline
$|\sepmg| = 1$? & in \PTime{}\,/\,? [Th.~\ref{th:qpd-sepmg-unique}] &\multicolumn{2}{c|}{ \textup{US}-c.\ [Th.~\ref{thm:main11}--\ref{Optc}]} & \multicolumn{2}{c|}{?} & \textup{US}-c.\ [Th.~\ref{thm:main11}, \ref{Optc-nxt}] \\\hline
$|\sepms| = 1$? & in \PTime{} [Th.~\ref{th:unique-count-main}] & \multicolumn{2}{c|}{ \textup{US}-c.\ [Th.~\ref{thm:main11}--\ref{Optc}]} & \multicolumn{2}{c|}{in \PTime{} [Th.~\ref{th:unique-count-main}]} & \textup{US}-c.\ [Th.~\ref{thm:main11}, \ref{Optc-nxt}]\\\hline
$|\short|/|\lng|=1$? & in \PTime{} [Th.~\ref{th:unique-count-main}] &\multicolumn{2}{c|}{ $\geq$ \textup{US} $\leq \Theta_2^p$\ [Th.~\ref{Optc}]} & \multicolumn{2}{c|}{in \PTime{} [Th.~\ref{th:unique-count-main}]} &  $\geq$ \textup{US} $\leq \Theta_2^p$\ [Th.~\ref{Optc-nxt}] \\
\end{tabular}%
\caption{Complexity of fitting counting for input $E$ (? indicates that the problem is still open).}
\label{count-T}
\end{center}
\end{table}%


Our third main contribution is a complexity analysis of counting fitting queries and deciding their uniqueness, summarised in Table~\ref{count-T}. We identify a number of tractable cases when the numbers of positive and negative examples are bounded, or, for interval queries, when only the number of positive examples is bounded. For most of the remaining problems, we establish intractability by parsimonious reductions from three families of satisfiability problems: counting the satisfying assignments of a propositional formula, which is $\sharp\PTime$-complete; deciding whether a propositional formula has exactly one satisfying assignment, which is $\textup{US}$-complete; and counting satisfying assignments of minimum or maximum cardinality, which is $\OptP$-complete. Our tractability results rely on the graph representations of fitting queries and the polynomial-size frontiers developed in this article. Interestingly, for many of the intractable problems, reductions in the opposite direction, to SAT and model counting, are also possible. This makes it possible to analyse the fitting space in practice with existing SAT solvers and model counters. A detailed development of this approach is beyond the scope of this article, so we only indicate briefly how it could be implemented.

\subsection{Related Work and Context}\label{related}
 
We
now discuss related work and context that has not yet been covered in the introduction. We first have a closer look at the relationship between fitting and string matching problems, then consider work on fittings for CQs, and finally discuss temporal logic formula learning.

\paragraph{String Matching} We clarify the connection between fitting path queries over temporal data instances and classical string matching. To this end, we view temporal data instances as words over an alphabet of sets of atomic propositions.
Assuming, for simplicity, that exactly one atomic proposition holds at each time point of the input instance, we can import string-matching terminology in a direct and intuitive way. Under this assumption, temporal patterns defined by interval queries correspond to \emph{subwords} (i.e., contiguous substrings) of a temporal data instance, whereas patterns defined by path $\Diamond$-queries correspond to \emph{subsequences} of the instance (not necessarily contiguous). Consequently, an interval query is satisfied by all positive examples precisely when it is a common subword of these examples. Analogously, a path $\Diamond$-query is satisfied by all positive examples precisely when it is a common subsequence shared by them. Searching for a longest interval query (respectively, a longest path $\Diamond$-query) that holds in all positive examples therefore amounts to computing a longest common subword (respectively, a longest common subsequence) of the positive examples---a classical problem in string matching.

Common subsequences and subwords have been studied extensively in the string-matching literature, with well-established applications in computational linguistics, bioinformatics, and version control systems~\cite{878178,4609376,DBLP:conf/focs/AbboudBW15,DBLP:journals/cor/BlumDSJLMR21}. While some of our algorithms and results are inspired by string matching approaches, we note that our setting often focuses on questions that have not been considered within the string-matching framework. For example, most specific and most general queries do not admit a direct analogue in string matching, as they operate over \emph{sets} of atomic propositions and employ a satisfaction notion based on set containment (i.e., the data instance must contain a superset of the atoms specified by the query). Also, path $\nxt\Diamond$-queries have not been studied in the string-matching literature.

\paragraph{Query-By-Example and Fitting Conjunctive Queries}
As mentioned earlier, our approach has been inspired by the investigation of extremal fitting for first-order conjunctive queries (CQs)~\cite{tenCate2026Extremal,DBLP:conf/pods/CateDFL23}. Our results turn out to be quite different. For instance, while fitting existence for CQs is \textsc{coNExpTime}-complete and fitting queries are exponential in the size of the examples (with the extremal ones being even larger), the extremal fitting problems for \LTL-queries are often complete for SAT-related complexity classes, with fitting queries being of polynomial size. The database literature on query-by-example and reverse query engineering is extensive~\cite{martins2019reverse}. Besides the work mentioned already, there is theoretical work on relaxations of fitting existence for CQs to reduce
complexity~\cite{DBLP:conf/icdt/Barcelo017} and a systematic study of different types of algorithms for constructing fitting CQs is provided  in~\cite{DBLP:journals/sigmod/CateFJL23}. Dual to work on fitting queries is work on the learnability and definability of queries. In~\cite{DBLP:journals/tods/ArenasD16}, the definability of first-order queries is investigated. Further work ranges from reconstructing relational join and select-project-join queries from examples \cite{DBLP:conf/sigmod/ZhangEPS13,DBLP:conf/pods/WeissC17} to systems such as FastQRE \cite{kalashnikov2018fastqre}. Other approaches use provenance annotations to infer conjunctive queries \cite{deutch2019reverse}, and investigate the learnability of XML twig and path queries \cite{DBLP:conf/icdt/StaworkoW12}, tree patterns over graphs \cite{DBLP:journals/tods/CohenW16}, and SPARQL queries \cite{DBLP:conf/www/ArenasDK16}. In knowledge representation, query-by-example has been extended to ontology-enriched databases, for instance for expressive Horn description logics \cite{GuJuSa-IJCAI18} and DL-Lite \cite{DBLP:conf/gcai/Ortiz19}. Related work also investigates exact and approximate query definability in ontology-based data management \cite{DBLP:conf/cikm/CimaCL21}, as well as logical separability under ontologies for various fragments of first-order logic and description logics \cite{DBLP:journals/ai/JungLPW22}. While these investigations address query reconstruction, learnability, definability, and fitting in different settings, our focus is on the structure and complexity of the fitting space for temporal conjunctive path queries, including its extremal elements.


\paragraph{Learning Temporal Logic Formulas}
Learning temporal formulas from examples is a broad research area that has numerous applications and employs a variety of techniques ranging from automata theory to inductive logic programming and SAT. For instance, in~\cite{lemieux2015general}, the authors use execution traces to mine \LTL{} specifications and in~\cite{RosaMcIlraith2011} examples are used to learn temporal control rules for planning. In~\cite{DBLP:conf/fmcad/NeiderG18}, SAT is used to compute suitable fitting \LTL{} formulas, in~\cite{DBLP:conf/aips/CamachoM19}, automata-based techniques are used, and inductive logic programming is employed in~\cite{IeloEtAl2026}.
In~\cite{DBLP:journals/fmsd/RahaRFN26}, the authors decompose \LTL{}-formulas into combinations of path formulas similar to ours to facilitate scalable anytime learning. Other approaches employ Bayesian inference for contrastive explanations~\cite{KimEtAl2019}, syntax-guided synthesis of past-time formulas~\cite{ArifEtAl2020}, and SAT-based learning of PSL specifications~\cite{RoyFismanNeider2020}. The dual question of learnability and definability of temporal formulas is considered in~\cite{DBLP:conf/kr/FortinKRSWZ22,DBLP:conf/ijcai/FortinKRSWZ23,DBLP:conf/mfcs/CateFOS26}. On the complexity side,~\cite{DBLP:conf/icgi/FijalkowL21,MascleFijalkowLagarde2023} study the existence and approximability of fitting \LTL{} formulas of bounded syntactic size, obtaining hardness results even for weak fragments. A systematic complexity analysis of size-bounded learning for \LTL{}, CTL, and ATL is given in~\cite{BordaisNeiderRoy2025}. Our focus differs from this work in that we investigate the structure of the entire fitting space under logical entailment, including most specific and most general, shortest and longest fitting queries, their uniqueness, and their counting complexity. 

\subsection{Structure}
The article is organised as follows.
Section~\ref{prelims} introduces temporal data instances and the query languages under consideration, and Section~\ref{sec:cont} studies query containment.
Section~\ref{sec:example} introduces and illustrates the fitting problems studied in this article.
Section~\ref{sec:sep-existence} develops graph representations of fitting queries and uses them to establish the complexity of fitting existence.
In Section~\ref{sec:frontiers}, we construct strengthening and weakening frontiers, which play a central role in the analysis of fitting verification in Section~\ref{sec:complexity}.
Section~\ref{sec:counting} investigates the complexity of counting fitting queries and deciding their uniqueness.
Section~\ref{algs} presents algorithms for computing extremal fitting queries and establishes the remaining tractability results for counting and uniqueness.
In Section~\ref{sec:sat}, we sketch the reduction of (extremal) fitting query computation to SAT-related problems. 
Finally, Section~\ref{sec:conc} concludes with open problems and directions for future research.

\subsection{Conference Version}
This article extends our conference paper~\cite{DBLP:conf/ijcai/JungRWZ24} by establishing tight complexity bounds for fitting existence, deciding uniqueness, and counting for temporal path queries, thereby settling questions left open there. Unlike the present article, \cite{DBLP:conf/ijcai/JungRWZ24} also considers branching (non-path) queries, which are beyond our scope here. The frontier characterisations and normal forms presented here build in part on results from our earlier conference papers~\cite{DBLP:conf/kr/FortinKRSWZ22,DBLP:conf/ijcai/FortinKRSWZ23}.


\section{Data and Queries in Linear Temporal Logic \LTL}\label{prelims}

Fix a countably-infinite set of unary predicate symbols, called \emph{atoms}. A \emph{signature}, $\sigma$, is any finite set of atoms. A (\emph{temporal}) \emph{data instance} is any finite set $\Abox \ne \emptyset$ of \emph{facts} of the form $A(\ell)$ with an atom $A$ and a \emph{timestamp} $\ell \in \mathbb N$, saying that $A$ happened at time $\ell$. The \emph{signature} $\sig(\Abox)$ of $\Abox$ is the set of its atoms. The maximal timestamp in $\Abox$ is denoted by $\max\Abox$. We assume that $A(\max \D) \in \D$ for at least one $A \in \sig (\D)$, and that if $\{A(\ell) \in \D \mid A \in \sig (\D)\} = \emptyset$, for some $\ell < \max\D$, then $\top(\ell) \in \D$, where $\top$ is a (non-signature) \emph{logical constant} `\emph{truth}'\!. When writing or depicting $\D$, the placeholders $\top(\ell)$ are omitted. The \emph{size} $|\Abox|$ of $\Abox$ is defined as the number of $B(\ell) \in \D$, for $B \in \sig (\D) \cup \{\top\}$.
Where convenient, we also represent $\Abox$ as the word $\delta_0 \dots \delta_{\max\Abox}$ over the alphabet $2^{\sig(\D)}$ with $\delta_i = \{A \in \sig(\D) \mid A(i) \in \Abox\}$, for each $i \le \max\D$. By definition, $\delta_{\max\D} \ne \emptyset$.
For example, the data instance $\D = \{A(2),B(2),A(3),A(4)\}$ of size $6$, illustrated in the picture below with $\top(0)$ and $\top(1)$ omitted, is also given by the word $\emptyset \emptyset \{A,B\} \{A\} \{A\}$ or $\emptyset^2 \{A,B\} \{A\}^2$ in standard formal language notation. The concatenation of data instances $\D_1$ and $\D_2$ is denoted by $\D_1\D_2$.\\
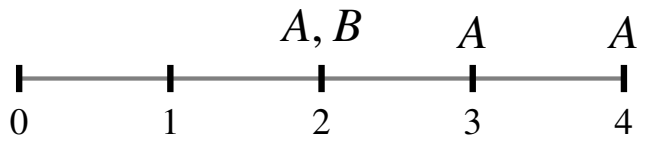
\centerline{
\begin{tikzpicture}[nd/.style={draw,thick,circle,inner sep=0pt,minimum size=1.5mm,fill=white}]
\draw[thick,gray,-] (0,0) -- (4,0);
\slin{0,0}{}{\scriptsize$0$};
\slin{1,0}{}{\scriptsize$1$};
\slin{2,0}{\small$A,B$}{\scriptsize$2$};
\slin{3,0}{\small$A$}{\scriptsize$3$};
\slin{4,0}{\small$A$}{\scriptsize$4$};
\end{tikzpicture}
}

In classical database theory, the most basic query class is \emph{conjunctive queries} (CQs), built from atomic formulas using $\land$ and $\exists$. To query our temporal data instances, the natural analogues are $\LTL$-formulas built from (propositional) atoms and $\top$ using $\land$ and the temporal operators $\nxt$ for `next time' and $\Diamond$ for `sometime in the future' (as the other two standard \LTL-operators `always in the future' and `until' involve universal quantification).
Recall from Section~\ref{intro} that we distinguish between path queries, where the temporal events of interest occur in a fixed order (as in $A \land \nxt (B \land \Diamond C)$), and branching queries, where the order of some events is arbitrary (as in $A \land \Diamond B \land \Diamond C$). This article investigates path queries.

Thus, here we focus on the class $\Qpnd$ of \emph{path $\nxt\Diamond$-queries}, built from atoms and $\top$ using $\land$, $\nxt$ and $\Diamond$ with the requirement that, of any two distinct temporal operators, one always falls within the scope of the other. The \emph{temporal depth} $\dep(\q)$ of such a query $\q$ is the number of  temporal operators in $\q$; the \emph{signature} $\sig(\q)$ of $\q$ is the set of atoms in $\q$. The \emph{size} $|\q|$ of $\q$ is the number of occurrences of symbols in $\q$. Given a class $\Q$ of queries and a signature $\sigma$, we set $\Q^\sigma = \{\q \in \Q \mid \sig(\q) \subseteq \sigma\}$.

Given a data instance $\D$, a query $\q$ and any $n \in \mathbb N$, the \emph{truth-relation} $\D,n \models \q$, saying that $\q$ is true in  $\D$ at time $n$, is defined as usual in temporal logic under the \emph{strict semantics}; see, e.g.,~\cite{gkwz,DBLP:books/cu/Demri2016} and further references therein:
\begin{itemize}
\item[--] $\D,n \models \top$ for all $n \in \mathbb N$;

\item[--] $\D,n \models A$ iff $A(n) \in \D$, for all atoms $A$;

\item[--] $\D,n \models \q' \land \q''$ iff $\D,n \models \q'$ and $\D,n \models \q''$;

\item[--] $\D,n \models \nxt\q'$ iff $\D,n+1 \models \q'$;

\item[--] $\D,n \models \Diamond \q'$ iff $\D,m \models \q'$, for some $m > n$.
\end{itemize}
The \emph{query evaluation problem} is to decide, given a query $\q$, a data instance $\D$, and a timestamp $\ell \le \max \D$, whether $\D, \ell \models \q$. A data instance $\D$ is a \emph{positive example} for a query $\q$ if $\D,0 \models \q$; otherwise, $\D$ is a \emph{negative example} for $\q$.

We write $\q \models \q'$ if $\D,0 \models \q$ implies $\D,0 \models \q'$ for all data instances $\D$, and $\q \equiv \q'$ if $\q \models \q'$ and $\q' \models \q$, in which case $\q$ and $\q'$ are called \emph{equivalent}. For example, for any query $\q$, we have:
\begin{equation}\label{equiv1}
\Diamond\nxt\q \equiv \nxt\Diamond \q \equiv \Diamond\Diamond \q \equiv \Diamond (\top \land \Diamond \q), \qquad
\nxt\nxt \q \equiv \nxt (\top \land \nxt \q), \qquad
\Diamond \top \equiv \nxt \top \equiv \top.
\end{equation}
It follows from~\eqref{equiv1} and Boolean logic that every $\Qpnd$-query is equivalent to a query of the form
\begin{equation}\label{dnpath}
	\q = \rho_0 \land \op_1 \big(\rho_1 \land \op_2 (\rho_2 \land \dots \land \op_{n-1} (\rho_{n-1} \land \op_n \rho_n) \cdots ) \big),
\end{equation}
where $\op_i \in \{\nxt, \Diamond\}$, the $\rho_i$ are conjunctions of atoms (with the empty conjunction being $\top$), $\rho_n \ne \top$ if $n\ne 0$, and whenever $\rho_i = \top$, $0 < i < n$, then $\op_i = \op_{i+1}$. 
Such a query $\q$ is said to be in \emph{normal form} if the atoms within each conjunction $\rho_i$ are arranged in lexicographic order with no repetitions (assuming some fixed order on the atoms). It is readily seen that conversion to normal form can be done by a \emph{logspace transducer}. It follows immediately from Lemma~\ref{lem:containment} to be proved in the next section that, for any two queries $\q,\q'$ in normal form, we have $\q \equiv \q'$ iff $\q = \q'$. 

From now on, we assume all $\Qpnd$-queries to be in normal form unless indicated otherwise.
To simplify notation in the proofs throughout the article, we abbreviate~\eqref{dnpath} to the sequence
$\q = \rho_0 \op_1 \rho_1 \dots \op_n \rho_n$, treating the conjunctions $\rho_i$ as sets of atoms, the empty set as $\top$, and often omitting $\rho_0 = \top$.  
We write $\nxt^k$ and $\Diamond^k$ for $k$ consecutive occurrences of $\nxt$ and $\Diamond$, respectively, with $\top$ between consecutive operators; e.g., $\q' \nxt^3 \Diamond^2 \q''$ abbreviates $\q' \nxt \top \nxt \top \nxt \top \Diamond \top \Diamond \q''$.

We also consider two important subclasses of $\Qpnd$:
\begin{itemize}
\item[--] the class $\Qpd$ of \emph{path $\Diamond$-queries}, that is, $\Qpnd$-queries without $\nxt$, and

\item[--] the class $\Qint$ of \emph{interval queries} of the form~\eqref{dnpath} with $\rho_{0}=\top$, $\op_{1}=\Diamond$, $\rho_1 \ne \top$, and $\op_{i}=\nxt$, for $1 < i \le n$, that is, of the form $\q = \Diamond \rho_1 \nxt \rho_2 \nxt \rho_3 \dots \nxt \rho_n$, where $\rho_1 \ne \top$.
\end{itemize}
%
%
In the proofs of some of our results below, we mention the class of $\Qp[\nxt]$-queries, that is, $\Qpnd$-queries without $\Diamond$. Computationally, this query class behaves similarly to propositional conjunctive formulas. 

Observe that there is a close link between evaluating certain $\Qpnd$-queries and algorithms for finding patterns in strings \cite{DBLP:books/daglib/0020103}. A \emph{sequence} is a data instance $\D=\delta_{0}\dots\delta_{k}$  with $\delta_{0}=\emptyset$ and $|\delta_{i}| =1$, for $i >0$. A \emph{sequence query} is a path query of the form \eqref{dnpath} with $\rho_{0}= \top$ and $|\rho_{i}| = 1$, for $i>0$. Querying sequences using sequence queries corresponds to the following matching problems:
\begin{itemize}
\item[--] for any sequence query $\q \in \Qpd$ of the form \eqref{dnpath}, we have $\D,0\models \q$ iff $\rho_{1}\dots\rho_{n}$ is a \emph{subsequence} of $\D$;
		
\item[--] for any sequence query $\q \in \Qint$ of the form~\eqref{dnpath}, we have $\D,0\models \q$ iff $\rho_{1}\dots\rho_{n}$ is a \emph{subword} of $\D$.
\end{itemize}
Before investigating the fitting problems for the classes of temporal queries introduced above, we consider the containment problem, which has become fundamental in database theory since the seminal work of Chandra and Merlin~\cite{Chandra&Merlin77}.


\section{Query Containment}\label{sec:cont}

The \emph{query containment problem} for a class $\Q$ of queries is formulated as follows: given any queries $\q,\q' \in \Q$, decide whether $\q \models \q'$. In contrast to conjunctive queries, where query containment is \NP-complete~\cite{Chandra&Merlin77}, query containment is tractable for the temporal path queries defined above:

\begin{theorem}\label{thm:containment}
The query containment problem for $\Qpnd$ is in \LogSpace{}.
\end{theorem}
\begin{proof}
Suppose we are given two $\Qpnd$-queries $\q = \rho_0 \op_1 \rho_1 \dots \op_n \rho_n$ and 
$\q' = \rho'_0 \op'_1 \rho'_1 \dots \op'_m \rho'_m$ with $\op_i,\op'_i \in \{\nxt, \Diamond\}$.
A function $h \colon [0,m] \rightarrow [0,n]$ is called (\emph{strictly}) \emph{monotone} if $h(i) < h(j)$ whenever $i <j$.
A monotone function $h\colon [0,m] \rightarrow [0,n]$ is called  a \emph{containment witness} for $\q$ and $\q'$ if the following conditions hold:
\begin{itemize}
\item[--] $h(0)=0$;
	
\item[--] $\rho_{i}' \subseteq \rho_{h(i)}$, for all $i \in [0,m]$;
	
\item[--] if $i < m$ and $\op_{i+1}'=\nxt$, then $\op_{h(i+1)}=\nxt$ and $h(i+1)=h(i)+1$.
\end{itemize}
Observe that checking the existence of a containment witness can be done in logspace in $|\q|$ and $|\q'|$. Indeed, suppose first that $\q,\q' \in \Qpd$. It is easily seen that a containment witness for $\q$ and $\q'$ exists iff there is a sequence of pairs $(0,j_0), \dots, (m, j_m)$, where $j_0 = 0$, $\rho'_0 \subseteq \rho_0$ and $j_{i+1} > j_i$ is \emph{minimal} with $\rho'_{i+1} \subseteq \rho_{j_{i+1}}$. Observe that checking $\rho'_i \subseteq \rho_j$, for given $i$ and $j$, requires two pointers to (the encodings of) $\q$ and $\q'$ stored in memory at every step of execution; checking the existence of the sequence of pairs mentioned above can be done using four pointers.

For $\Qpnd$-queries, we need a slightly more involved procedure. Let $k_0' \geq 0$ be minimal with $\op_{k_0'+1}'=\Diamond$ (so $\op_{1}'= \dots = \op_{k_0'}'=\nxt$) if it exists and $k_0' = m$ otherwise. We check if $\op_{1}= \dots = \op_{k_0'}=\nxt$ and $\rho'_0 \subseteq \rho_0$, \dots, $\rho'_{k_0'} \subseteq \rho_{k_0'}$. If this is not so, a containment witness does not exist. If this is the case and $k_0' = m$, a containment witness exists. Otherwise, let $k'_1 \geq 0$ be minimal with $\op_{k_0'+1+k_1'+1}'=\Diamond$. If no such $k_1'$ exists, choose $k_1'$ with $k_0'+1 + k_1' = m$. We find \emph{minimal} $k_0 > k_0'$ with $\op_{k_0+1}= \dots = \op_{k_0 + k_1'}=\nxt$ and $\rho'_{k_0'+1} \subseteq \rho_{k_0}$, \dots, $\rho'_{k_0'+1+k_1'} \subseteq \rho_{k_0 + k_1'}$. If there is no such $k_0$, a containment witness does not exist. If such $k_0$ exists and $k_0'+1 + k_1' = m$, a containment witness exists. Otherwise, we look for $k_2' \geq 0$ and $k_1 > k_0$ that satisfy conditions that are similar to those above. We proceed until we either decide that a  containment witness does not exist, or there is an iteration $i$ when we choose $k_i' \geq 0$ with $k_0'+1+k_1'+1 + \dots + k_{i-1}'+1 + k_i' = m$. Our procedure stops at this iteration. It is readily seen that this deterministic algorithm uses six pointers to $\q$ and $\q'$ to be stored in memory at every step of execution, and so requires only logarithmic space.

That $\Qpnd$-query containment lies in $\LogSpace$ is now immediate from the following analogue of the Chandra-Merlin criterion for conjunctive queries:

\begin{lemma}\label{lem:containment}
For any $\q,\q' \in \Qpnd$ $($in normal form$)$, we have $\q \models \q'$ iff there is a containment witness for $\q$ and $\q'$.
\end{lemma}
\begin{proof}
Given a data instance $\D = \delta_0\dots\delta_{\max \D}$ (with $\delta_i=\emptyset$ for $i>\max \D$), let $\q_\D=\delta_0\nxt\delta_1\nxt\dots\nxt\delta_{\max \D}$. A \emph{placement} of $\q$ of the form~\eqref{dnpath} in $\D$ is a monotone $g\colon[0,n]\to\mathbb N$ with $g(0)=0$, $\rho_i\subseteq\delta_{g(i)}$, and $g(i+1)=g(i)+1$ whenever $\op_{i+1}=\nxt$. Clearly, $\D,0\models\q$ iff $\q$ has a placement in $\D$. If $\rho_n\ne\top$, then $g$ is a containment witness for $\q_\D$ and $\q$.

($\Leftarrow$) Let $h$ be a containment witness for $\q$ and $\q'$, and $g$ a placement of $\q$ in some $\D$ with $\D,0\models\q$. Then $gh$ is obviously a placement of $\q'$ in $\D$. It follows that $\q\models\q'$.

($\Rightarrow$) Let $\q\models\q'$. We use induction on $m=\dep(\q')$. The instance $\rho_0\rho_1\dots\rho_n$ satisfies $\q$ at $0$, hence also $\q'$, and so $\rho'_0\subseteq\rho_0$. Thus, $h(0)=0$ is a witness for $m=0$. Let $m>0$. The induction hypothesis (IH) says that every pair $\boldsymbol{p}\models \boldsymbol{p}'$ of queries with $\dep(\boldsymbol{p}')<m$ has a containment witness.
Let $\q_{\le r}=\rho_0 \op_1\dots \op_r\rho_r$ and $\q_{>r}=\top \op_{r+1}\rho_{r+1}\dots \op_n\rho_n$ (with $\q_{>n}=\top$), and define $\q'_{\le k}$, $\q'_{>k}$ likewise. Tails are in normal form, and so are initial parts whose last conjunct is not $\top$.

\emph{Case} 1: there is $k$, $0<k<m$, with $\rho'_k\ne\top$ and $\op'_{k+1}=\Diamond$. 
Let $r$ be minimal with $\q_{\le r}\models\q'_{\le k}$; it exists as $\q\models\q'\models\q'_{\le k}$. If $r>0$, then $\rho_r\ne\top$, for otherwise $\q_{\le r-1}\equiv\q_{\le r}$ by~\eqref{equiv1}; so $\q_{\le r}$ is in normal form. As $\dep(\q'_{\le k})=k<m$, the IH gives a witness $h_0$ for $\q_{\le r}$ and $\q'_{\le k}$, and $r\ge h_0(k)\ge k>0$.
We claim that $\q_{>r}\models\q'_{>k}$. Let $\D=\delta_0\dots\delta_{\max \D}$ with $\D,0\models\q_{>r}$. By minimality of $r$, there is $\D_1$ with $\D_1,0\models\q_{\le r-1}$ and $\D_1,0\not\models\q'_{\le k}$. Take points $0=t_0<\dots<t_{r-1}=t$ at which $\rho_0,\dots,\rho_{r-1}$ hold in $\D_1$, with $t_{i+1}=t_i+1$ whenever $\op_{i+1}=\nxt$. Let $\alpha_j$ be the set of atoms at point $j\le t$ in $\D_1$ and
\(
\D_2=\alpha_0\dots\alpha_t\,(\rho_r\cup\delta_0)\,\delta_1\dots\delta_{\max \D}.
\)
Then $\D_2,0\models\q$ because $\rho_r$ holds at $t+1$ and the remaining conjuncts hold in the part $\delta_1\dots\delta_{\max \D}$ as $\D,0\models\q_{>r}$. Hence $\D_2,0\models\q'$.  Let $f$ be a placement of $\q'$ in $\D_2$. If $f(k)\le t$, then $f$ places $\q'_{\le k}$ in $\alpha_0\dots\alpha_t$, whose atoms come from $\D_1$, so $\D_1,0\models\q'_{\le k}$, which is impossible. Thus, $f(k)>t$, so $f$ places $\rho'_{k+1},\dots,\rho'_m$ in the part $\delta_1\dots\delta_{\max \D}$ and, as $\op'_{k+1}=\Diamond$, we have $\D,0\models\q'_{>k}$.
As $\dep(\q'_{>k})=m-k<m$, the IH gives a witness $h_1$ for $\q_{>r}$ and $\q'_{>k}$. Then $h(i)=h_0(i)$ for $i\le k$, and $h(k+j)=r+h_1(j)$ for $1\le j\le m-k$ is a witness for $\q$ and $\q'$. 

\emph{Case} 2: otherwise. Let $k\ge1$ be minimal with $\rho'_k\ne\top$ (it exists as $\rho'_m\ne\top$). Since a conjunct $\rho'_i=\top$, $0<i<m$, is flanked by equal operators, $\op'_1=\dots= \op'_k=:\op$ and, as Case~1 does not apply, we have $\op'_{k+1}=\dots= \op'_m=\nxt$.

If $\op = \nxt$, then $\q'=\rho'_0\nxt\rho'_1\dots\nxt\rho'_m$, so every placement of $\q'$ is the identity on $[0,m]$. A placement of $\q'$ in $\rho_0\dots\rho_n$  gives $n\ge m$ and $\rho'_i\subseteq\rho_i$, for $i\le m$. If $\op_i=\Diamond$, for some $1\le i\le m$, then $\D'=\rho_0\dots\rho_{i-1}\emptyset^m\rho_i\dots\rho_n$ satisfies $\q$ but not $\q'$, because point $m$ of $\D'$ is empty while $\rho'_m\ne\top$. Hence $\op_1=\dots=\op_m=\nxt$, and $h(i)=i$ is a witness.

If $\op=\Diamond$, then $\q'=\rho'_0\Diamond^k\rho'_k\nxt\rho'_{k+1}\dots\nxt\rho'_m$. We show that there is $j\ge k$ with $j+m-k\le n$, $\op_{j+1}=\dots= \op_{j+m-k}=\nxt$ and $\rho'_{k+\ell}\subseteq\rho_{j+\ell}$, for $0\le\ell\le m-k$. Then $h(i)=i$ for $i<k$ and $h(k+\ell)=j+\ell$ is a witness, as $\rho'_0\subseteq\rho_0$ and $\rho'_i=\top$ for $0<i<k$. Consider $\D=\rho_0w_1\rho_1\dots w_n\rho_n$, where $w_i=\emptyset^m$ if $\op_i=\Diamond$ and $i>k$, and $w_i=\varepsilon$ otherwise. Then $\D,0\models\q$, so $\D,0\models\q'$ via some placement $f$. Let $p_i$ be the point of $\D$ carrying $\rho_i$. Then $p_i=i$, for $i\le \min \{k,n\}$, and all other points are empty. As $\rho'_k\ne\top$, $f(k)=p_j$ for some $j$, and $j\ge k$ because $f(k)\ge k$. As $\rho'_m\ne\top$, $f(m)=f(k)+m-k=p_{j'}$ for some $j'\ge j$. Since $p_{j'}-p_j=m-k<m$, no gap $\emptyset^m$ lies between $p_j$ and $p_{j'}$, so $\op_{j+1}=\dots=\op_{j'}=\nxt$, $j'=j+m-k\le n$, and $f(k+\ell)=p_{j+\ell}$, whence $\rho'_{k+\ell}\subseteq\rho_{j+\ell}$.
\end{proof}
This completes the proof of Theorem~\ref{thm:containment}.
\end{proof}

Whether the obtained \LogSpace{} upper bound is tight for the query classes $\Qpnd$ and $\Qpd$ remains an open problem. The following observation makes this problem even more intriguing:

\begin{theorem}\label{th:cont-ac0}
Query containment for $\Qint$ is in $\text{AC}^0$, while for sequence $\Qpd$-queries \textup{(}and so for $\Qpd$\textup{)} it is not.
\end{theorem}
\begin{proof}
Given queries $\q, \q' \in \Qint$ as sets of timestamped atoms in a signature $\sigma$, we clearly have $\q \models \q'$ iff the following first-order sentence is true over a suitable structure representing $\q$ and $\q'$~\cite{Immerman1999}:
\[
\exists m \le \dep(\q) \ \forall n \le \dep(\q')  \, \bigwedge_{A \in \sigma} \big(A(n) \in \q' \to A(m + n) \in \q\big).
\]
In case $\sigma$ is not fixed, we need to provide further details of the structure $\mathcal A$ that encodes the input $\q$, $\q'$ to the query containment problem. Let $\q = \Diamond \rho_1 \nxt \rho_2 \dots \nxt \rho_n$ and
$\q' = \Diamond \rho'_1 \nxt \rho'_2 \dots \nxt \rho'_m$.
We use $\mathcal A$ with the domain $D = \{0, \dots, k\}$, for some $k \geq 1$, and a pair of binary relations $R(i,j)$ and $S(i,j)$ over $D$: $R(i,j)$ says that $A_i \in \rho_{j+1}$ and $S(i,j)$ that $A_i \in \rho_{j+1}'$.
For example, $\q = \Diamond (A_0 \land A_2 \land \nxt A_1)$ and $\q' = \Diamond (A_3 \land \nxt A_4)$ are encoded by $\mathcal A$ with $D=\{0, \dots, 4\}$, $R=\{(0,0), (2,0), (1,1) \}$, and $S = \{ (3,0), (4,1) \}$. Then $\q \models \q'$ iff $\mathcal{A} \models \exists x \forall y \forall i \, \big (S(i,y) \to R(i,x+y)\big)$, and so query containment for $\Qint$ is in $\text{AC}^0$~\cite{Immerman1999}.

On the other hand, it is known that the majority function $\mathsf{MAJ}_n(x_1,\dots,x_n)$---which returns 1 if more than $n/2$ of the input bits $x_i$ are 1---is not in (non-uniform) $\text{AC}^0$; see~\cite{Smolensky1987} and further references therein.
We represent the input bits $(x_1,\dots,x_n)$ as the pair of sequence queries $\q = \Diamond \{x_1\} \Diamond \{x_2\} \dots \Diamond \{x_n\}$ with atoms $\{0\}$, $\{1\}$ and $\q' = \Diamond \rho_1' \Diamond \rho_2' \dots \Diamond \rho_m'$, where $m = \lfloor n/2 +1 \rfloor$ and $\rho_i' = \{1\}$, for $i=1,\dots,m$. Then $\mathsf{MAJ}_n(x_1,\dots,x_n) = 1$ iff $\q \models \q'$. It remains to observe that (a binary encoding of) the queries $\q$, $\q'$ can be (uniformly) computed by an $\text{AC}^0$ circuit for given $x_1,\dots,x_n$, and so query containment for sequence $\Qpd$-queries cannot be in $\text{AC}^0$.
\end{proof}

As a consequence of Theorems~\ref{thm:containment} and~\ref{th:cont-ac0}, we obtain the respective bounds for query evaluation:
\begin{theorem}\label{thm:queryanswering}
Query evaluation is in \LogSpace{} for $\Qpnd$,
in $\textup{AC}^0$ for $\Qint$, and not in $\textup{AC}^0$ for \textup{(}sequence\textup{)} $\Qpd$-queries.
\end{theorem}
\begin{proof}
Given a data instance $\D = \delta_0 \dots \delta_n$, recall the query $\q_\D = \delta_0 \nxt \delta_1 \nxt \delta_2 \dots \nxt \delta_n $ from the proof of Lemma~\ref{lem:containment}. Then, for any $\Qpnd$-query $\q$, we have $\D,0 \models \q$ iff $\q_\D \models \q$, which gives the \LogSpace{} upper bound by Theorem~\ref{thm:containment}.
Similarly, we obtain the $\text{AC}^0$-upper bound for $\Qint$ using Theorem~\ref{th:cont-ac0} and the $\Qint$-query $\q'_\D = \Diamond \delta_1 \nxt \delta_2 \dots \nxt \delta_n$, which can be computed in $\text{AC}^0$.
Finally, query evaluation for sequence $\Qpd$-queries is not in $\text{AC}^0$ because of Theorem~\ref{th:cont-ac0} and $\q \models \q'$ iff $\D_{\q},0 \models \q'$, where $\D_{\q} = \emptyset \rho_1 \rho_2 \dots \rho_n$ whenever $\q= \Diamond \rho_1 \Diamond \rho_2 \dots \Diamond \rho_n$.
\end{proof}

The exact complexity of (sequence) $\Qpd$-query evaluation and containment remains unknown.
By Theorem~\ref{thm:queryanswering}, given a data instance $\D$ and a query $\q \in \Qpnd$, deciding if $\D$ is a positive (negative) example for $\q$ requires only logarithmic space in $|\D|$ and $|\q|$.

In the next section, we define and illustrate by examples the fitting  problems to be investigated in what follows.


\section{Example Sets and Fitting Queries}
\label{sec:example}

An \emph{example set} is a pair $E = (E^+, E^-)$ of finite non-empty sets $E^+$ and $E^-$ of data instances. We say that a query $\q$ \emph{fits} $E$ if all $\D \in E^+$ are positive examples for $\q$ and all $\D\in E^-$ are negative examples for $\q$. Note that the query $\top$ does not fit any $E$ as $E^- \ne \emptyset$. 
Given a class $\mathcal{Q}$ of queries, we denote by $\sepa(E,\mathcal{Q})$ the set of queries in $\mathcal{Q}$ that fit $E$.
Our general aim is to understand the structure of the \emph{fitting space} $\sepa(E,\mathcal{Q})$ for various query classes $\Q$.

As we only consider queries in normal form, equivalence of queries coincides with identity (see Section~\ref{prelims}), and so the containment relation $\models$ is a partial order on $\Q$.
It follows immediately from $E^+ \ne \emptyset$ and the definition of the truth-relation $\D,0 \models \q$ that, for any $\q \in \sepa(E,\mathcal{Q})$,
\begin{itemize}
\item[--] $\sig(\q) \subseteq \sig(E)$, where $\sig(E) = \bigcap \{ \sig (\D) \mid \D \in E^+\}$,

\item[--] $\dep(\q) \le \min \{\max \D \mid \D \in E^+\}$.
\end{itemize}
These two properties imply that the set $\sepa(E,\mathcal{Q})$ is finite. It should also be clear that all queries in $\sepa(E,\mathcal{Q})$ are of polynomial size in the size of examples in $E^+$. We refer to the $\models$-minimal elements of $\sepa(E,\mathcal{Q}) \ne \emptyset$ as \emph{most specific fitting queries for $E$ in $\Q$} and to the $\models$-maximal elements as \emph{most general fitting queries for $E$ in $\Q$}. The set of most specific fitting queries for $E$ in $\Q$ is denoted by $\sepms(E,\mathcal{Q})$ and the set of most general ones by $\sepmg(E,\mathcal{Q})$. If these sets are singletons, we call their only element the \emph{unique most specific/general fitting query for $E$ in $\Q$}.

\begin{example}\label{ex:lattice}\em
$(i)$ Suppose that $E = (\{\D^+\}, \{\D^-\})$ with $\D^+ = \{A(0),B(0),A(1),B(1)\}$ and $\D^- = \{A(0)\}$ depicted below.
\\
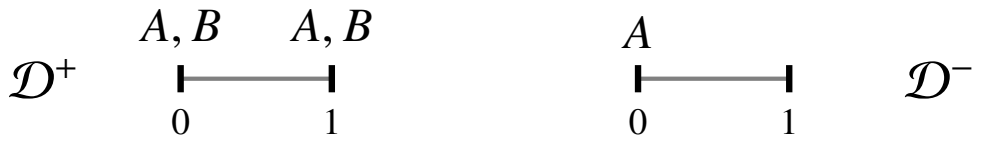
\centerline{
\begin{tikzpicture}[nd/.style={draw,thick,circle,inner sep=0pt,minimum size=1.5mm,fill=white}]
\draw[thick,gray,-] (0,0) -- (1,0);
\slin{0,0}{\small$A,B$}{\scriptsize$0$};
\slin{1,0}{\small$A,B$}{\scriptsize$1$};
\node at (-0.9,0) (n0) {$\D^+$};
\end{tikzpicture}
\qquad\qquad
\begin{tikzpicture}[nd/.style={draw,thick,circle,inner sep=0pt,minimum size=1.5mm,fill=white}]
\draw[thick,gray,-] (0,0) -- (1,0);
\slin{0,0}{\small$A$}{\scriptsize$0$};
\slin{1,0}{}{\scriptsize$1$};
\node at (2,0) (n1) {$\D^-$};
\end{tikzpicture}
}\\
The fitting space $\sepa(E,\Qpd)$ is shown below as a Hasse diagram with arrows indicating the partial order $\models$ and $\top,A \notin \sepa(E,\Qpd)$. Thus, the most general fitting $\Qpd$-queries for  $E$ comprise the set $\sepmg(E,\Qpd)= \{B, \Diamond A, \Diamond B\}$ and the unique most specific fitting $\Qpd$-query is $A\land B \land \Diamond(A\land B)$.\\
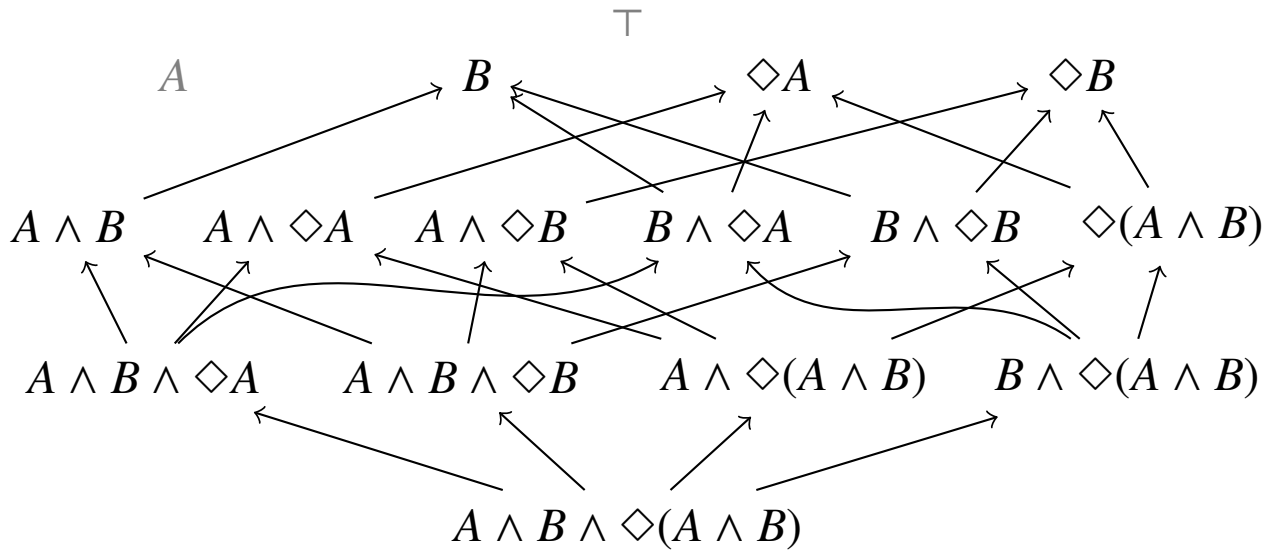
\centerline{
\begin{tikzpicture}[nd/.style={draw,thick,circle,inner sep=0pt,minimum size=1.5mm,fill=white}]

\node at (0,0) (n0) {\small $A \land B \land \Diamond (A \land B)$};

\node at (-3.2,1) (n1) {\small$A \land B \land \Diamond A$} edge[<-] (n0);

\node at (-1.1,1) (n2) {\small$A \land B \land \Diamond B$} edge[<-] (n0);

\node at (1.1,1) (n3) {\small$A \land \Diamond (A \land B)$} edge[<-] (n0);

\node at (3.3,1) (n4) {\small$B \land \Diamond (A \land B)$} edge[<-] (n0);

\node at (-3.7,2) (n21) {\small$A \land B$} edge[<-] (n1) edge[<-] (n2);

\node at (-2.3,2) (n22) {\small$A \land \Diamond A$} edge[<-] (n1) edge[<-] (n3);

\node at (-.9,2) (n23) {\small$A \land \Diamond B$} edge[<-] (n2) edge[<-] (n3);

\node at (.6,2) (n24) {\small$B \land \Diamond A$} edge[<-, out=-150,in=45] (n1) edge[<-, out=-50, in = 145] (n4);

\node at (2.1,2) (n25) {\small$B \land \Diamond B$} edge[<-] (n2) edge[<-] (n4);

\node at (3.6,2) (n26) {\small$\Diamond (A \land B)$} edge[<-] (n3) edge[<-] (n4);

\node at (-3, 3) (n31) {\small\textcolor{gray}{$A$}};

\node at (-1,3) (n32) {\small$B$} edge[<-] (n24) edge[<-] (n25) edge[<-] (n21);

\node at (1,3) (n33) {\small$\Diamond A$} edge[<-] (n22) edge[<-] (n24) edge[<-] (n26);

\node at (3,3) (n34) {\small$\Diamond B$} edge[<-] (n23) edge[<-] (n25) edge[<-] (n26);

\node at (0,3.35) (ntop) {\small \textcolor{gray}{$\top$}};

\end{tikzpicture}
}
Observe that $B \in \sepmg(E,\Qpd)$ is a \emph{shortest fitting query} for $E$ in $\Qpd$ with respect to the \emph{temporal depth} as $\dep(B) = 0$ and $A\land B \land \Diamond(A\land B) \in \sepms(E,\Qpd)$ of temporal depth 1 is a \emph{longest one}. As we shall see in Section~\ref{sec:complexity}, $\sepms(E,\Q)$ always contains a longest fitting query for $E$ in $\Q$, while $\sepmg(E,\Q)$ always contains a shortest one.

$(ii)$ For the example set $E = (\{\Abox^+_1,\Abox^+_2 \}, \{\Abox^-_1\})$ with $\Abox^+_1 = \{A(1), B(2) \}$,  $\Abox^+_2 = \{B(1), A(2)\}$, $\Abox^-_1 = \{C(0)\}$, we have
\\
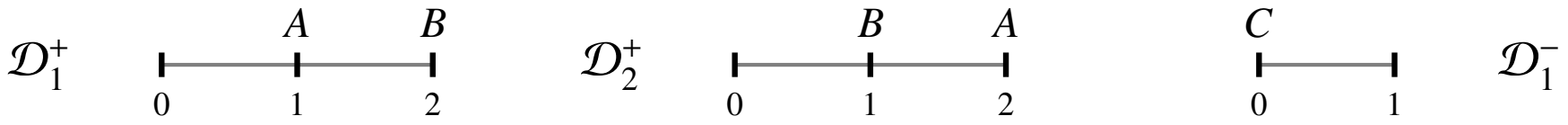
\centerline{
\begin{tikzpicture}[nd/.style={draw,thick,circle,inner sep=0pt,minimum size=1.5mm,fill=white}]
\draw[thick,gray,-] (0,0) -- (2,0);
\slin{0,0}{}{\scriptsize$0$};
\slin{1,0}{\small$A$}{\scriptsize$1$};
\slin{2,0}{\small$B$}{\scriptsize$2$};
\node at (-0.9,0) (n0) {$\D^+_1$};
\end{tikzpicture}
\qquad
\begin{tikzpicture}[nd/.style={draw,thick,circle,inner sep=0pt,minimum size=1.5mm,fill=white}]
\draw[thick,gray,-] (0,0) -- (2,0);
\slin{0,0}{}{\scriptsize$0$};
\slin{1,0}{\small$B$}{\scriptsize$1$};
\slin{2,0}{\small$A$}{\scriptsize$2$};
\node at (-0.9,0) (n0) {$\D^+_2$};
\end{tikzpicture}
\qquad\qquad
\begin{tikzpicture}[nd/.style={draw,thick,circle,inner sep=0pt,minimum size=1.5mm,fill=white}]
\draw[thick,gray,-] (0,0) -- (1,0);
\slin{0,0}{\small$C$}{\scriptsize$0$};
\slin{1,0}{}{\scriptsize$1$};
\node at (2,0) (n1) {$\D^-_1$};
\end{tikzpicture}
}\\
$\sepa(E,\Qpd) = \{\Diamond A, \Diamond B\} = \sepms(E,\Qpd) = \sepmg(E,\Qpd)$, and so there is no \emph{unique} most specific or general fitting query.  \qed
\end{example}


We are mainly concerned here with the following algorithmic problems for the classes $\Q \in \{\Qpnd, \Qpd, \Qint\}$: 
\begin{description}
\item[\quad\em Fitting existence\textup{:}] decide whether there exists a fitting query for a given example set $E$ in $\Q$ or, in other words, whether $\sepa(E,\Q) \ne \emptyset$.
\end{description}
Note that, as we saw in the previous section, \emph{fitting verification}, checking whether a given $\q \in \Q$ fits a given example set $E$, can be done in logarithmic space in the size of $\q$ and $E$, where the \emph{size} of $E = (E^+,E^-)$ is $\sum_{\D \in E^+ \cup E^-} |\D|$.
\begin{description}
\item[\quad\em Most specific/general and shortest/longest fitting verification\textup{:}] decide whether a given $\q \in \Q$ is an element of $\sepms(E,\mathcal{Q})$ or $\sepmg(E,\mathcal{Q})$, for a given example set $E$, and whether $\q$ is a shortest/longest fitting query for $E$ in $\Q$.

\item[\quad\em Counting fitting queries \textup{(}all, most specific, general, shortest, longest\textup{)}\textup{:}] given an example set $E$, count the elements of $\sepa(E,\Q)$, $\sepms(E,\mathcal{Q})$, $\sepmg(E,\mathcal{Q})$, as well as the number of shortest and longest queries in $\sepa(E,\Q)$.

\item[\quad\em Computing most specific/general and shortest/longest fitting queries\textup{:}] given an example set $E$, construct some query in $\sepms(E,\mathcal{Q})$, some query in $\sepmg(E,\mathcal{Q})$, as well as some shortest and longest queries in $\sepa(E,\Q)$.
\end{description}
We are also interested in deciding whether there is a unique most specific/general fitting query and computing it.


\section{Fitting Existence}\label{sec:sep-existence}

In this section, we investigate the computational complexity of the fitting  existence problem. The obtained results are collected in Table~\ref{T:sep-existence}.
We distinguish between the cases when the given example set $E$ is arbitrary and when the number of positive or negative examples in $E$ is bounded.
We begin with the following observation:


\begin{lemma}\label{th:data-reduction}
Fitting existence for $\Qp[\Diamond]$ is logspace reducible to fitting existence for $\Qp[\nxt\Diamond]$, with the reduction preserving the boundedness of the number of positive and negative examples.
\end{lemma}
\begin{proof}
Given an example set $E=(E^{+},E^{-})$, we construct (in logspace) a new example set  $F=(F^{+},F^{-})$, where $F^{-}=E^{-}$ and $F^+$ is obtained by extending $E^{+}$  with $\mathcal{D}'=\{ A(mn) \mid  A(n)\in \mathcal{D}, m=\max\mathcal{D}+2\}$, for every $\mathcal{D} \in E^{+}$. Observe that if $\Abox, 0 \models \q$ and $\Abox', 0\models \q$, for $\q \in \Qpnd$, then $\q$ is equivalent to a $\Qp[\Diamond]$-query. Indeed, it is readily seen that, for any new $\mathcal{D}'\in F^{+}$ and any $k<m$, no query of the form $A\wedge \nxt^{k}B$ with atoms $A,B$ is satisfied in any $\mathcal{D}',n$ and also $\mathcal{D}',0\not\models \nxt^{k}B$. On the other hand, $\dep(\q)<m$ if $\mathcal{D},0\models \q$,  for some $\mathcal{D}\in E^{+}$. Hence $\q$ does not contain $\nxt$. It follows that $E$ has a fitting query in $\Qp[\Diamond]$ iff $F$ has a fitting query in $\Qp[\Diamond]$  iff $F$ has a fitting query in $\Qpnd$.
\end{proof}

%
%
%
%

We now turn to the announced complexity results in Table~\ref{T:sep-existence}, starting with \NP-completeness. The upper bound is obvious as only queries of polynomial size in the size of the positive examples can fit a given  example set.

\begin{theorem}\label{thm:NPforthree}
If the number of positive or negative examples is unbounded, fitting existence for $\Qpd$ and $\Qpnd$ is $\NP$-complete.
\end{theorem}
\begin{proof}
We establish the $\NP$-lower bound by a straightforward polynomial-time reduction from the \emph{consistent subsequence problem} (CSSP) to fitting existence for $\Qp[\Diamond]$. Using the reformulation of subword and subsequence problems given in Section~\ref{prelims}, we can formulate the CSSP as follows:
\begin{description}
\item[\quad Given:] an example set $E=(E^{+},E^{-})$ with sets $E^{+}$ and $E^{-}$ of sequences.
	
\item[\quad Problem:] decide whether $E$ has a fitting sequence query in $\Qp[\Diamond]$.	
\end{description}
%
%
It is shown in~\cite{DBLP:journals/tcs/Fraser96} that CSSP is \NP{}-hard even if $|E^{+}|= 2$ or $|E^{-}|=1$. For the reduction, assume $E=(E^{+},E^{-})$ with sets of sequences $E^{+}$ and $E^{-}$ is given. Observe that a query $\q \in \Qp[\Diamond]$ of the form  \eqref{dnpath} that fits $E$ is almost a fitting sequence query already since $\rho_{0}=\emptyset$ and $|\rho_{i}|\leq 1$ follow from $\D,0\models \q$ for the sequences $\D\in E^{+}$. It remains to ensure that $|\rho_{i}|\geq 1$. But this can be achieved by replacing every data instance $\mathcal{D}\in E^{-}$ with $\mathcal{D}'=\{ A(mn) \mid  A(n)\in \mathcal{D}\}$, where $m=\max \{ \max \D \mid \D \in E^+ \cup E^- \}+2$. Consider the example set $F=(F^{+},F^{-})$ with $F^{+}=E^{+}$ and $F^{-} = \{\D' \mid \D \in E^-\}$. Observe that $\mathcal{D}',0\models \q$ iff $\mathcal{D},0\models \q$, for any sequence query $\q \in \Qp[\Diamond]$. We show that $E$ has a fitting sequence query in $\Qp[\Diamond]$ iff $F$ has a fitting query in $\Qp[\Diamond]$. We have already seen that any sequence $\Qp[\Diamond]$-query fitting $E$ also fits $F$. Conversely, if a query in $\Qp[\Diamond]$ of the form \eqref{dnpath} fits $F$, then the sequence query obtained from $\q$ by dropping all empty $\rho_{i}$ fits $E$.

It follows that fitting existence for $\Qp[\Diamond]$ is \NP{}-hard even if $|E^{+}|= 2$ or $|E^{-}|=1$. \NP{}-hardness of fitting existence for $\mathcal{Q}_{p}[\nxt\Diamond]$, even if the number of positive or negative examples is bounded, follows from Lemma~\ref{th:data-reduction}.
\end{proof}

The construction to obtain the \NP{}-lower bound for $\Qint$ is more involved.

\begin{theorem}\label{thm:intervalNP}
If the number of positive examples is unbounded, fitting existence for $\Qint$ is $\NP$-complete.
\end{theorem}
\begin{proof}
We first give a proof by reduction from SAT for an \emph{unbounded} number of negative examples and argue afterwards that a single negative example suffices.
Let $\varphi=\psi_1\wedge\dots\wedge \psi_k$ be a CNF with clauses $\psi_i$ over variables $x_1,\dots,x_{n}$. Define positive examples $E^+=\{\D_0,\D_1,\dots,\D_{n}\}$ with three atoms $M,A,\bar A$: 
\begin{align*}
& \D_0 = \{ M(1) \} \cup \{ A(i),\bar A(i) \mid i=1,\dots, n \}, \\
& \D_i = \{ M(1), M(n+1) \} \cup \{A(i),\bar A(n+i)\} \cup \{A(j),\bar{A}(j),A(n+j),\bar A(n+j) \mid 1 \le j\neq i \le n\}, \quad i= 1,\dots, n.
\end{align*}
For $\varphi = (x_1 \lor \neg x_2) \land (\neg x_1 \lor \neg x_3)$  with $n = 3$ and $k=2$, they  are shown in the picture below:
\\
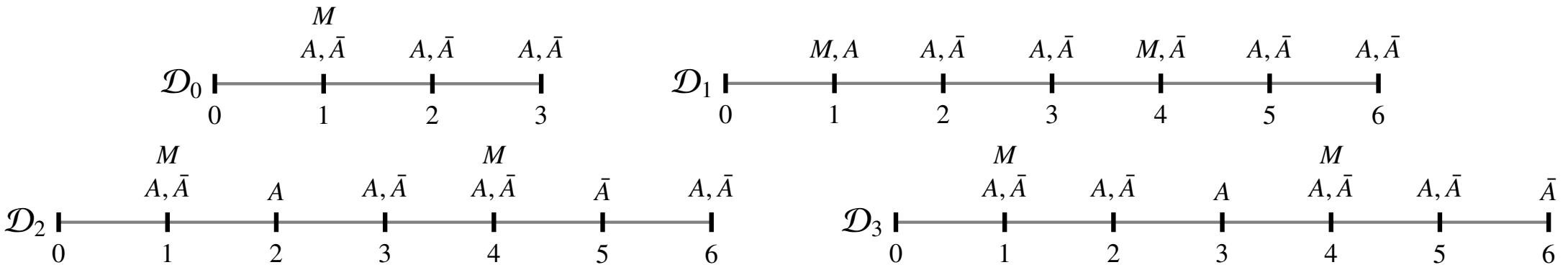
\centerline{
\begin{tikzpicture}[nd/.style={draw,thick,circle,inner sep=0pt,minimum size=1.5mm,fill=white}]
\draw[thick,gray,-] (0,0) -- (3,0);
\slin{0,0}{}{\scriptsize$0$};
\slin{1,0}{\scriptsize\stackanchor{$M$}{$A,\bar A$}}{\scriptsize$1$};
\slin{2,0}{\scriptsize{$A,\bar A$}}{\scriptsize$2$};
\slin{3,0}{\scriptsize{$A,\bar A$}}{\scriptsize$3$};
\node at (-0.3,0) (n0) {\small$\D_0$};
\end{tikzpicture}
\qquad
\begin{tikzpicture}[nd/.style={draw,thick,circle,inner sep=0pt,minimum size=1.5mm,fill=white}]
\draw[thick,gray,-] (0,0) -- (6,0);
\slin{0,0}{}{\scriptsize$0$};
\slin{1,0}{\scriptsize{$M,A$}}{\scriptsize$1$};
\slin{2,0}{\scriptsize{$A,\bar A$}}{\scriptsize$2$};
\slin{3,0}{\scriptsize{$A,\bar A$}}{\scriptsize$3$};
\slin{4,0}{\scriptsize{$M,\bar A$}}{\scriptsize$4$};
\slin{5,0}{\scriptsize{$A,\bar A$}}{\scriptsize$5$};
\slin{6,0}{\scriptsize{$A,\bar A$}}{\scriptsize$6$};
\node at (-0.3,0) (n0) {\small$\D_1$};
\end{tikzpicture}
}\\
\centerline{
\begin{tikzpicture}[nd/.style={draw,thick,circle,inner sep=0pt,minimum size=1.5mm,fill=white}]
\draw[thick,gray,-] (0,0) -- (6,0);
\slin{0,0}{}{\scriptsize$0$};
\slin{1,0}{\scriptsize\stackanchor{$M$}{$A,\bar A$}}{\scriptsize$1$};
\slin{2,0}{\scriptsize{$A$}}{\scriptsize$2$};
\slin{3,0}{\scriptsize{$A,\bar A$}}{\scriptsize$3$};
\slin{4,0}{\scriptsize\stackanchor{$M$}{$A,\bar A$}}{\scriptsize$4$};
\slin{5,0}{\scriptsize{$\bar A$}}{\scriptsize$5$};
\slin{6,0}{\scriptsize{$A,\bar A$}}{\scriptsize$6$};
\node at (-0.3,0) (n0) {\small$\D_2$};
\end{tikzpicture}
\qquad
\begin{tikzpicture}[nd/.style={draw,thick,circle,inner sep=0pt,minimum size=1.5mm,fill=white}]
\draw[thick,gray,-] (0,0) -- (6,0);
\slin{0,0}{}{\scriptsize$0$};
\slin{1,0}{\scriptsize\stackanchor{$M$}{$A,\bar A$}}{\scriptsize$1$};
\slin{2,0}{\scriptsize{$A,\bar A$}}{\scriptsize$2$};
\slin{3,0}{\scriptsize{$A$}}{\scriptsize$3$};
\slin{4,0}{\scriptsize\stackanchor{$M$}{$A,\bar A$}}{\scriptsize$4$};
\slin{5,0}{\scriptsize{$A,\bar A$}}{\scriptsize$5$};
\slin{6,0}{\scriptsize{$\bar A$}}{\scriptsize$6$};
\node at (-0.3,0) (n0) {\small$\D_3$};
\end{tikzpicture}
}\\
The negative examples $E^-=\{\D^0,\D_1^1,\ldots,\D_k^1,\D^2,\D^3_1,\dots,\D^3_n\}$ are defined as follows:
\begin{align*}
& \D^0 = \{ M(i),A(i),\bar A(i) \mid 1\leq i \leq n-1\}, \\
& \D_i^1 = \{ M(1) \} \cup \{ \bar A(j) \mid \text{$x_j$ does not occur negatively in $\psi_i$}\} \cup{}\\
& \mbox{} \hspace*{7.8cm} \{ A(j) \mid \text{$x_j$ does not occur positively in $\psi_i$}\},\ i= 1,\dots, k, \\
& \D^2 = \{ A(j),\bar A(j) \mid 1\leq j\leq n\},\\
& \D^3_i = \{ M(1) \} \cup \{A(j),\bar A(j) \mid 1 \le j\neq i \le n\} , \ i= 1,\dots, n.
\end{align*}
For $\varphi = (x_1 \lor \neg x_2) \land (\neg x_1 \lor \neg x_3)$ with $n = 3$ and $k=2$, they are depicted below:\\
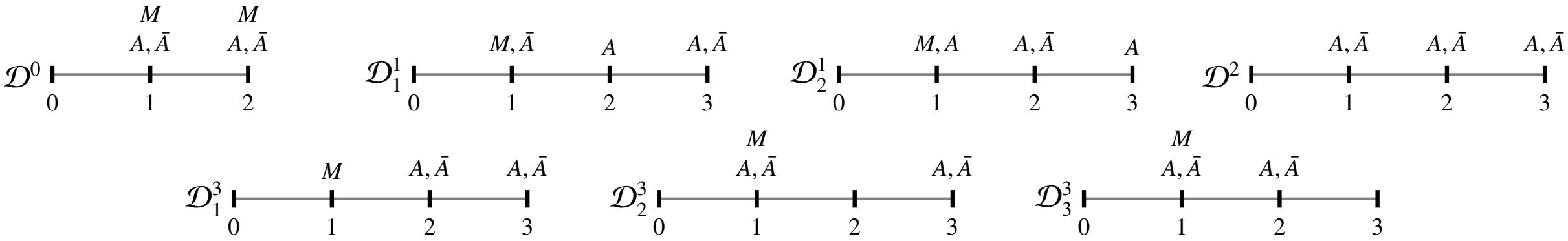
\centerline{
\begin{tikzpicture}[nd/.style={draw,thick,circle,inner sep=0pt,minimum size=1.5mm,fill=white}]
\draw[thick,gray,-] (0,0) -- (2,0);
\slin{0,0}{}{\scriptsize$0$};
\slin{1,0}{\scriptsize\stackanchor{$M$}{$A,\bar A$}}{\scriptsize$1$};
\slin{2,0}{\scriptsize\stackanchor{$M$}{$A,\bar A$}}{\scriptsize$2$};
\node at (-0.3,0) (n0) {\small$\D^0$};
\end{tikzpicture}
\quad
\quad
\begin{tikzpicture}[nd/.style={draw,thick,circle,inner sep=0pt,minimum size=1.5mm,fill=white}]
\draw[thick,gray,-] (0,0) -- (3,0);
\slin{0,0}{}{\scriptsize$0$};
\slin{1,0}{\scriptsize{$M,\bar A$}}{\scriptsize$1$};
\slin{2,0}{\scriptsize{$A$}}{\scriptsize$2$};
\slin{3,0}{\scriptsize{$A,\bar A$}}{\scriptsize$3$};
\node at (-0.3,0) (n0) {\small$\D^1_1$};
\end{tikzpicture}
\quad
\begin{tikzpicture}[nd/.style={draw,thick,circle,inner sep=0pt,minimum size=1.5mm,fill=white}]
\draw[thick,gray,-] (0,0) -- (3,0);
\slin{0,0}{}{\scriptsize$0$};
\slin{1,0}{\scriptsize{$M,A$}}{\scriptsize$1$};
\slin{2,0}{\scriptsize{$A,\bar A$}}{\scriptsize$2$};
\slin{3,0}{\scriptsize{$A$}}{\scriptsize$3$};
\node at (-0.3,0) (n0) {\small$\D^1_2$};
\end{tikzpicture}
\quad
\begin{tikzpicture}[nd/.style={draw,thick,circle,inner sep=0pt,minimum size=1.5mm,fill=white}]
\draw[thick,gray,-] (0,0) -- (3,0);
\slin{0,0}{}{\scriptsize$0$};
\slin{1,0}{\scriptsize{$A,\bar A$}}{\scriptsize$1$};
\slin{2,0}{\scriptsize{$A, \bar A$}}{\scriptsize$2$};
\slin{3,0}{\scriptsize{$A,\bar A$}}{\scriptsize$3$};
\node at (-0.3,0) (n0) {\small$\D^2$};
\end{tikzpicture}
}\\
\centerline{
\begin{tikzpicture}[nd/.style={draw,thick,circle,inner sep=0pt,minimum size=1.5mm,fill=white}]
\draw[thick,gray,-] (0,0) -- (3,0);
\slin{0,0}{}{\scriptsize$0$};
\slin{1,0}{\scriptsize{$M$}}{\scriptsize$1$};
\slin{2,0}{\scriptsize{$A, \bar A$}}{\scriptsize$2$};
\slin{3,0}{\scriptsize{$A,\bar A$}}{\scriptsize$3$};
\node at (-0.3,0) (n0) {\small$\D^3_1$};
\end{tikzpicture}
\quad
\begin{tikzpicture}[nd/.style={draw,thick,circle,inner sep=0pt,minimum size=1.5mm,fill=white}]
\draw[thick,gray,-] (0,0) -- (3,0);
\slin{0,0}{}{\scriptsize$0$};
\slin{1,0}{\scriptsize\stackanchor{$M$}{$A,\bar A$}}{\scriptsize$1$};
\slin{2,0}{}{\scriptsize$2$};
\slin{3,0}{\scriptsize{$A,\bar A$}}{\scriptsize$3$};
\node at (-0.3,0) (n0) {\small$\D^3_2$};
\end{tikzpicture}
\quad
\begin{tikzpicture}[nd/.style={draw,thick,circle,inner sep=0pt,minimum size=1.5mm,fill=white}]
\draw[thick,gray,-] (0,0) -- (3,0);
\slin{0,0}{}{\scriptsize$0$};
\slin{1,0}{\scriptsize\stackanchor{$M$}{$A,\bar A$}}{\scriptsize$1$};
\slin{2,0}{\scriptsize{$A,\bar A$}}{\scriptsize$2$};
\slin{3,0}{}{\scriptsize$3$};
\node at (-0.3,0) (n0) {\small$\D^3_3$};
\end{tikzpicture}
}\\
Set $E_\varphi = (E^+,E^-)$ and, for any assignment $\mathfrak a \colon \{x_1,\dots,x_n\} \to \{0,1\}$, consider the query
\(
\q_\mathfrak a = \Diamond \rho^1_\mathfrak a \nxt
	  \rho^2_\mathfrak a \nxt \rho^3_\mathfrak a \dots
	\nxt\rho_\mathfrak a^n
\)
with
\[
\rho_\mathfrak a^1= \begin{cases}
\{M,A\}, & \text{if $\mathfrak a(x_1)=1$},\\
\{M,\bar A\}, & \text{otherwise};
\end{cases}
\qquad
\rho_\mathfrak a^i= \begin{cases}
\{A\}, & \text{if $\mathfrak a(x_i)=1$},\\
\{\bar A\}, & \text{otherwise};
\end{cases}
\quad \text{for $1 < i \le n$}.
\]
	
\begin{lemma} \label{lem:basic-reduction2}
$(i)$ For every assignment $\mathfrak a$ satisfying $\varphi$, the query $\q_\mathfrak a$ fits $E_\varphi$.
			
$(ii)$ If $\q\in\Qint$ fits $E_\varphi$, then $\q\equiv\q_\mathfrak a$, for some assignment $\mathfrak a$ satisfying $\varphi$.
\end{lemma}
\begin{proof}
Claim $(i)$ is established by a straightforward inspection.

To show $(ii)$, consider any fitting query \(\q = \Diamond \rho^1 \nxt \rho^2 \nxt\rho^3 \dots \nxt\rho^m\) for $E_\varphi$. Since $\D^0$ is a negative example for \q, we have $m\geq n$. Since $\D_0$ is a positive example for $\q$, we have $m\leq n$, and so $m=n$. Observe next that some $\rho^i$ has to contain $M$ as otherwise $\Dmc^2,0\models \q$. By $\D_0$ again, it can only be $\rho^1$.
By the definition of $E^+$, at most one of $A,\bar A$ is contained in $\rho^i$. Since all $\D^3_i$ are negative examples, each $\rho^i$ also contains at least one of $A,\bar A$, for every $i$. Thus, $\q=\q_\mathfrak a$ for some assignment $\mathfrak a$.
It remains to show that $\mathfrak a$ satisfies $\varphi$. Suppose this is not the case and some clause $\psi_i$ is false under $\mathfrak a$. Then $\mathfrak a(x_j)=1$ (and hence $A\in \rho^j$) if $x_j$ occurs negatively in $\psi_i$ and $\mathfrak a(x_j)=0$ (and hence $\bar A\in \rho^j$) if $x_j$ occurs positively. It can now be  readily checked that in this case $\Dmc_i^1,0\models \q_\mathfrak a$, which is a contradiction.
\end{proof}	

It remains to merge the negative examples from $E^-$ into a single one. Recall that, because of $\D_0\in E^+$, the temporal depth of any fitting query for $E_\varphi$ is at most $n$. Based on this observation, it can be verified that Lemma~\ref{lem:basic-reduction2} continues to hold when $E^-$ is replaced by $\{\D^-\}$ with the data instance
\begin{equation*}
\D^-=\emptyset\D^0\emptyset^{n} \D^1_1\emptyset^n\dots\emptyset^n\D^1_k\emptyset^n
	\D^2\emptyset^n\D^3_1\emptyset^n\dots \emptyset^n\D^3_n.
\end{equation*}
This completes the proof of Theorem~\ref{thm:intervalNP}.
\end{proof}

Next, we turn to the \NL-result in Table~\ref{T:sep-existence}, starting with $\Qpd$ in the case when the number of both positive and negative examples is bounded. The idea is to construct, for a given example set $E = (E^+, E^-)$, a directed labelled graph, $\mathfrak P \otimes \mathfrak N$, with a root node and a final node such that the paths from the root to the final node represent $\Qpd$-queries that fit $E$. The graph $\mathfrak P \otimes \mathfrak N$ is a kind of `product' of two graphs $\mathfrak P$ and $\mathfrak N$: the former represents the $\Qpd$-queries that hold on all examples in $E^+$ and the latter those that do not hold on any example from $E^-$. These query representation graphs are polynomial in the size of $E$ (having a bounded number of examples) and can be constructed in logspace. The existence of the required paths can be checked in $\NLogSpace{}$.

Suppose $E = (E^+,E^-)$, $E^+ = \{\D_1^+, \dots, \D_{\cp}^+\}$, $E^- = \{\D_1^-, \dots, \D_{\cm}^-\}$, and $\sigma = \sig(E)$. Let $\tp$ and $\tm$ be the maximum timestamps in $E^+$ and $E^-$, respectively. The nodes of the \emph{query representation graph} $\mathfrak P$ for $\Qpd$ and $E$ are vectors $\avec{n} = (n_1, \dots, n_{\cp})$, for $0 \leq n_i \leq \max \D_i^+$, that are labelled by the sets $\{A \in \sigma \mid A(n_i) \in \D_i^+ \text{ for all $i = 1,\dots,\cp$}\}$. The directed edges of $\mathfrak P$ take the form $(n_1, \dots, n_{\cp}) \to (n_1', \dots, n'_{\cp})$ with $n_i < n_i'$ for all $i$. The \emph{root} of $\mathfrak P$ is $\avec{0} = (0, \dots, 0)$.

The nodes of the second graph, $\mathfrak N$, for $\Qpd$ and $E$ are vectors $\avec{m} = (m_1, \dots, m_{\cm})$, where $m_i \in [0, \max \D_i^-] \cup \{\infty\}$, including $\avec{\infty} = (\infty, \dots, \infty)$. The label of $(m_1, \dots, m_{\cm})$ is $\{A \mid A(m_i) \in \D_i^- \text{ for all } m_i \neq \infty\}$, the label of $\avec{\infty}$ is $\sigma$.
The edges are defined in the same way as for $\mathfrak P$, with $m_i < \infty$ for all $m_i$ (including $\infty < \infty$). The \emph{root} of $\mathfrak{N}$ is $(m_1, \dots, m_{\cm})$, where $m_i = 0$ if $\{A(0) \mid A(0) \in \D, \text{ for all } \D \in E^+\} \subseteq \D_i^-$ and $m_i = \infty$ otherwise.

\begin{example}\label{ex:repgraphs}\em
To illustrate, consider $E = (E^+,E^-)$ with $E^+ = \{\D_1^+, \D_2^+ \}$, $E^- = \{\D_1^-, \D_2^-, \D_3^- \}$, where
\begin{align*}
& \D_1^+ = \{ A(0), C(1), D(1), B(2) \}, \qquad  \D_2^+ = \{ A(0), C(1), B(2), D(2) \},\\
& \D_1^- = \{ A(0), C(1) \}, \qquad \D_2^- = \{ A(0), D(1) \}, \qquad \D_3^-= \{ B(0)\}.
\end{align*}
The graph $\mathfrak P$ is shown on the left-hand side of Fig.~\ref{fig:repr-diamond-graphs}.
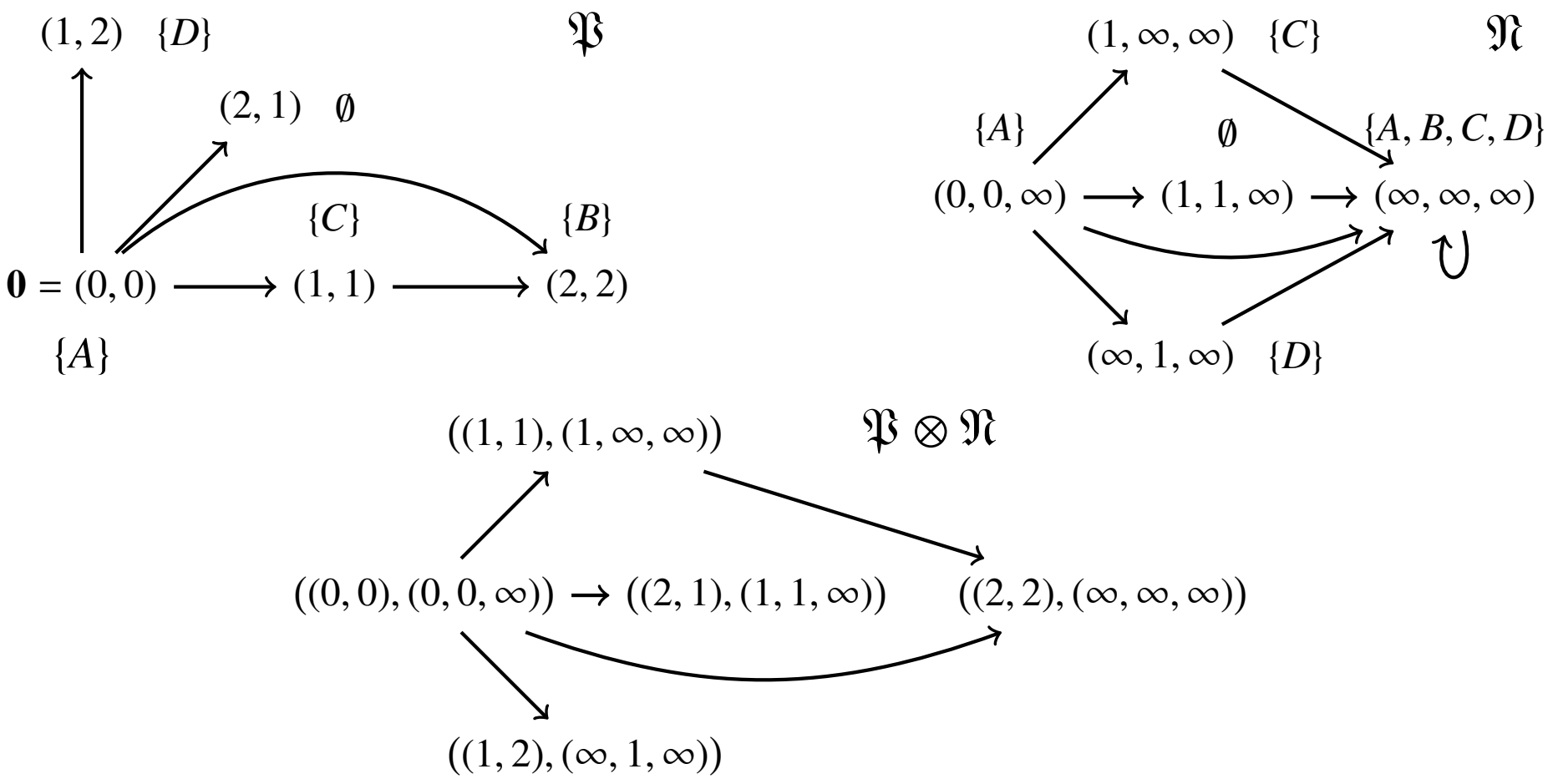
\begin{figure}
\centerline{
\begin{tikzpicture}[->,thick,node distance=2cm, transform shape,scale=1]

\node[rectangle, label=below:{$\{A\}$}] (s00) {\small$\avec{0} = (0,0)$};
\node[rectangle, right of = s00, label=above:{\small$\{C\}$}] (s11) {\small$(1,1)$} edge[above, <-] (s00);
\node[rectangle, above right of = s00, label=right:{\small$\emptyset$}] (s21) {\small$(2,1)$} edge[left, <-] (s00);
\node[rectangle, above of = s00, label=right:{\small$\{D\}$}] (s12) {\small$(1,2)$} edge[left, <-] (s00);
\node[rectangle, right of = s11, label=above:{\small$\{B\}$}] (s22) {\small$(2,2)$} edge[above, <-] (s11) edge[<-, out = 140, in =40] (s00);

\node at (4,2) {\large $\mathfrak P$};
\end{tikzpicture}
\hspace*{2cm}
\begin{tikzpicture}[->,thick,node distance=1.8cm, transform shape,scale=1]
\node[rectangle, label=above:{\small$\{A\}$}] (s00) {\small$(0,0, \infty)$};
\node[rectangle, right of = s00, label=above:{\small$\emptyset$}] (s11) {\small$(1,1, \infty)$} edge[above, <-] (s00);
\node[rectangle, above right of = s00, label=right:{\small$\{C\}$}] (s1i) {\small$(1,\infty, \infty)$} edge[left, <-] (s00);
\node[rectangle, below right of = s00, label=right:{\small$\{D\}$}] (si1) {\small$(\infty,1,\infty)$} edge[left, <-] (s00);
\node[rectangle, right of = s11, label=above:{\small$\{A,B,C,D\}$}] (sii) {\small$(\infty, \infty, \infty)$} edge[<-] (s11) edge[<-, out = 200, in =-20] (s00) edge[<-] (si1) edge[<-] (s1i) edge[loop below] (sii);

\node at (4,1.3) {\large $\mathfrak N$};
\end{tikzpicture}}
\centerline{
\begin{tikzpicture}[->,thick,node distance=1.8cm, transform shape,scale=1]
\node[rectangle] (s00) {\small$\big((0,0),(0,0, \infty)\big)$};
\node[rectangle, right = .3cm of s00] (s11) {\small$\big((2,1),(1,1, \infty)\big)$} edge[above, <-] (s00);
\node[rectangle, above right of = s00] (s1i) {\small$\big((1,1),(1,\infty, \infty)\big)$} edge[left, <-] (s00);
\node[rectangle, below right of = s00] (si1) {\small$\big((1,2),(\infty,1,\infty)\big)$} edge[left, <-] (s00);
\node[rectangle, right = .3cm of s11] (sii) {\small$\big((2,2),(\infty, \infty, \infty)\big)$} edge[<-, out = 200, in =-20] (s00) edge[<-] (s1i);

\node at (4,1.3) {\large $\mathfrak P \otimes \mathfrak N$};
\end{tikzpicture}
}
\caption{Representation graphs $\mathfrak P$, $\mathfrak N$ and $\mathfrak P \otimes \mathfrak N$ for $\Qpd$ and $E$ from Example~\ref{ex:repgraphs}.}
\label{fig:repr-diamond-graphs}
\end{figure}
Each path $\pi$ from $\avec{0}$ with labels $\rho_0,\rho_1,\dots,\rho_n$ gives rise to the $\sQpd$-query $\q_\pi = \rho_0 \Diamond \rho_1 \dots \Diamond\rho_n$, which has all data instances from $E^+$ as its positive examples. For instance, $(0, 0) \to (1, 1) \to (2, 2)$ defines  the query $A \land \Diamond (C \land \Diamond B)$. Moreover, every $\sQpd$-query  with positive examples $E^+$ is entailed by the query defined by some path in $\mathfrak P$.

The nodes of the graph $\mathfrak N$ that are reachable from its root $(0,0,\infty)$ are shown on the right-hand side of Fig.~\ref{fig:repr-diamond-graphs}.
For each $\sQpd$-query $\q = \rho_0 \Diamond \rho_1 \dots \Diamond \rho_n$ with $\rho_0 = \{A \mid A(0) \in \D \text{ for all } \D \in E^+\}$, we have:
\begin{equation}\label{eq:char-N}
 \q \text{ has at least one positive example in } E^- \text{ iff }\q_\pi \models \q, \text{ for some path $\pi$ in $\mathfrak N$ not ending at } \avec{\infty}.
\end{equation}
Thus, $\q_\pi \models A \land \Diamond C$, for $\pi = (0, 0, \infty) \to (1, \infty, \infty)$, and $\D^-_1, 0 \models A \land \Diamond C$. On the other hand, the right-hand side of~\eqref{eq:char-N} does not hold for $A \land \Diamond B$ and $A \land \Diamond (C \land \Diamond B)$, so all instances in $E^-$ are negative examples for these queries. \qed
\end{example}

Finally, we define the graph $\mathfrak P \otimes \mathfrak{N}$ for $\Qpd$ and $E$. Its nodes take the form $(\avec{n}, \avec{m})$, where $\avec{n}$ is a node in $\mathfrak P$ and $\avec{m}$ a node in $\mathfrak N$ with $\avec{l}(\avec{n}) \subseteq \avec{l}(\avec{m})$, for the labels $\avec{l}(\avec{n})$ and $\avec{l}(\avec{m})$ of $\avec{n}$ and $\avec{m}$. We have an edge $(\avec{n}, \avec{m}) \to (\avec{n}', \avec{m}')$ in $\mathfrak P \otimes \mathfrak{N}$ iff $\avec{n} \to \avec{n}'$ in $\mathfrak P$, $\avec{m} \to \avec{m}'$ in $\mathfrak N$, and $\mathfrak P \otimes \mathfrak{N}$ has no $(\avec{n}', \avec{m}'')$ with $\avec{m} \to \avec{m}''$, $\avec{m}''_i < \avec{m}'_i$ and $\avec{m}_i'' \neq \infty$, for some $i$, where $\avec{m}_i$ is the $i$th coordinate of $\avec{m}$. One can see that, for any $(\avec{n}, \avec{m})$ in $\mathfrak P \otimes \mathfrak N$ and $\avec{n}'$ in $\mathfrak P$, there exists at most one edge $(\avec{n}, \avec{m}) \to (\avec{n}', \avec{m}')$. The root of $\mathfrak P \otimes \mathfrak N$ comprises the roots  of $\mathfrak P$ and $\mathfrak N$.
In the context of Example~\ref{ex:repgraphs}, the nodes of $\mathfrak P \otimes \mathfrak{N}$ reachable from the root are shown at the bottom of Fig.~\ref{fig:repr-diamond-graphs}.

Given a path 
\begin{equation}\label{eq:prod-path}
\pi = (\avec{0} =\avec{n}_0, \avec{m}_0),\dots,(\avec{n}_n, \avec{m}_n),
\end{equation}
in $\mathfrak P \otimes \mathfrak N$ starting at the root, define $\q_\pi$ to be the $\Qpd$-query of the form~\eqref{dnpath} with $\rho_i = \avec{l}(\avec{n}_i)$, for $i \le n$. Note that $\q_\pi$ is not necessarily in normal form. We call $\pi$ a \emph{separating path} for $E$ if $\avec{l}(\avec{n}_n) \ne \emptyset$ and $\avec{m}_n = \avec{\infty}$.
In Example~\ref{ex:repgraphs}, $\mathfrak P \otimes \mathfrak N$ has two \emph{separating paths}: $\pi_1 = (\avec{0}, (0,0, \infty)), \, ((2,2), \avec{\infty})$ and
$\pi_2 = (\avec{0}, (0,0, \infty)),$ $((1,1), (1,\infty,\infty)),\, ((2,2), \avec{\infty})$, which give rise to the queries $\q_{\pi_1} = A \land \Diamond B$ and $\q_{\pi_2} = A \land \Diamond (C \land \Diamond B)$ that fit $E$.

\begin{lemma}\label{lem:sep-bounded-diamond-prod}
We have $\sepa(E,\Qpd) \ne \emptyset$ iff $\mathfrak P \otimes \mathfrak N$ contains a separating path $\pi$, in which case $\q_\pi$ fits $E$.
\end{lemma}
\begin{proof} For $\D_j^+ \in E^+$, let $\ell_j^+(i) = \{ A \mid A(i) \in \D_j^+\}$, for $0 \leq i \leq \max \D_j^+$. The sets $\ell_j^-(i)$ for $\D_j^- \in E^-$ are defined analogously. 
When used for larger $i$, we assume $\ell_j^+(i) = \ell_j^-(i) = \emptyset$.

$(\Rightarrow)$ Suppose $\q = \rho_0  \Diamond \rho_1 \Diamond \rho_2  \dots \Diamond \rho_t$ fits $E$. 
If $t = 0$, then $\rho_0 \subseteq \avec{l}(\avec{0})$ and $\rho_0 \not \subseteq \ell_j^-(0)$ for all $1 \leq j \leq \cm$. 
It follows that $\avec{l}(\avec{0}) \neq \emptyset$ and $(\avec{0}, \avec{\infty})$ is in $\mathfrak P \otimes \mathfrak N$, which completes the proof. 
Suppose $t > 0$. 
Further, we assume that $\rho_0 \Diamond \rho_1 \dots \Diamond \rho_{t-1}$ does not fit $E$, which implies $\rho_t \neq \emptyset$. Set $\avec{n}^0 = \avec{0}$. 
If $\avec{n}^i = (n_1, \dots, n_{\cp})$ has already been defined, we set $\avec{n}^{i+1} = (n_1', \dots, n_{\cp}')$, where $n_j' = \min \{ n \mid n > n_j, \rho_{i+1} \subseteq \ell_j^+(n) \}$, for $0 \leq i < t$. 
It follows that $\avec{l}(\avec{n}^t) \neq \emptyset$. 
Then we take $\avec{m}^0$ to be the root of $\mathfrak N$ and set $\avec{m}^{i+1}$ to be $\avec{m}'$ such that $(\avec{n}^i, \avec{m}^i) \to (\avec{n}^{i+1}, \avec{m}')$. 
We claim that the path $(\avec{n}^0, \avec{m}^0), \dots, (\avec{n}^t, \avec{m}^t)$ is such that $\avec{m}^t = \avec{\infty}$. 
To prove the claim, we introduce some notation. 
For a data instance $\D$, $s \geq 0$, and $\q \in \Qpnd$ of the form~\eqref{dnpath} \emph{possibly with} $\rho_n = \top$, we write $\D \leftarrow_s \q$, if there is a containment witness $h$ for $\q_\D$ (see the proof of Lemma~\ref{lem:containment}) and $\q$ such that $h(n) \leq s$. 
Set $d_{i,j} = \min \{ s \mid s \geq i \text{ and }\mathcal D_j^- \leftarrow_s \avec{l}(\avec{n}^0) \Diamond \avec{l}(\avec{n}^1)  \dots \Diamond \avec{l}(\avec{n}^i)\}$ or $d_{i,j} = \infty$ if $s$ as above does not exist, for $1 \leq j \leq \cm$ and $0 \leq i \leq t$. 
Let $\avec{d}^i = (d_{i,1}, \dots, d_{i, \cm})$. It follows that $\avec{d}^t = \avec{\infty}$. It is easily shown by induction on $i$ that $\avec{d}^i = \avec{m}^i$.

$(\Leftarrow)$ Suppose $(\avec{n}^0, \avec{m}^0), \dots, (\avec{n}^t, \avec{m}^t)$ is a path in $\mathfrak P \otimes \mathfrak N$ with $\avec{n}^0 = \avec{0}$, $\avec{l}(\avec{n}^t) \neq \emptyset$ and $\avec{m}^t = \avec{\infty}$. We claim that $\q = \rho_0 \Diamond \rho_1 \dots \Diamond \rho_t$ with $\rho_i = \avec{l}(\avec{n}^i)$, $i \le t$, fits $E$. Indeed, clearly $\D^+_j,0 \models \q$ for each $\D^+_j \in E^+$. By induction on $i$, one can readily show that $\avec{d}^i = \avec{m}^i$. It follows that $\mathcal D^-_j,0 \not \models \q$ for all $\D^-_j \in E^-$.
\end{proof}

We use Lemma~\ref{lem:sep-bounded-diamond-prod} to obtain the upper complexity bound in the following:
\begin{theorem}\label{thm:ptimeproofs1}
Fitting existence for $\Qp[\Diamond]$ is \NLogSpace{}-complete if the number of positive and negative examples is bounded. 
\end{theorem}
\begin{proof}
To establish the upper bound, it suffices to observe that, given $(\avec{n}, \avec{m})$ and $(\avec{n}', \avec{m}')$ in the context of Lemma~\ref{lem:sep-bounded-diamond-prod}, we can check in logspace whether $(\avec{n}, \avec{m})$ is the root of $\mathfrak P \otimes \mathfrak N$ and $(\avec{n}, \avec{m}) \to (\avec{n}', \avec{m}')$, and so the existence of a separating path can be decided in \NL.

The matching lower bound is shown by reduction from the \NL-complete directed graph reachability problem: given a directed graph $G$ with nodes  $A_0, \dots, A_{n-1}$, a source $A_s$ and a target $A_t$, for $0 \le s, t < n$, decide whether there is a path from $A_s$ to $A_t$ in $G$. It will be convenient to assume (without loss of generality) that $G$ contains a loop $A_t \to A_t$, in which case $A_t$ is reachable from $A_s$ iff it is reachable via a path with $n+1$ nodes. Given $G$, $A_s$, $A_t$, our reduction produces an example set $E = (E^+,E^-)$ with $E^+ = \{\D^+_i \mid 1 \leq i \leq 4\}$ and $E^- = \{\D^-\}$; its signature consists of atoms $A^i_j$ for copies of the nodes $A_j$ in $G$ and $B_{j,k}^l$ for copies of the edges $(A_j, A_k)$ in $G$, where $0 \leq i \leq n$ and $0 \leq j,k,l < n$.

We assemble the data instances in $E$ from words of several types. For $0 \leq i < n$, let
\begin{equation}\label{eq:graph-enc}
\blockE_i = \delta_{0,0} \delta_{0,1} \dots \delta_{0,n} \ \delta_{1,0} \delta_{1,1} \dots \delta_{1,n}\ \dots \ \delta_{n-1,0} \delta_{n-1,1} \dots \delta_{n-1,n},
\end{equation}
where $\delta_{j,0} = \{A_j^i\}$, $\delta_{j,k+1} = \{B_{j,k}^i\}$, if $G$ contains an edge $A_j \to A_k$, and $\delta_{j,k+1} = \emptyset$ otherwise, for $0 \leq j < n$ and $0 \leq k < n$. The length of each word $\blockE_i$ is $d = n(n+1)$; we call $\delta_{j,0} \dots \delta_{j,n}$ its $j$th \emph{segment}. Thus, segment $j$ of $\blockE_i$ lists the edges leaving $A_j$, preceded by $A^i_j$.
The words $\blockE_{i}'$ also take the form~\eqref{eq:graph-enc} but encode $G$ in reverse order: $\delta_{j,0} = \{A_{n-1-j}^i\}$, $0 \leq j < n$, and $\delta_{j,k+1} = \{B_{n-1-j,n-1-k}^i\}$, for $0 \leq k < n$, if $G$ contains $A_{n-1-j} \to A_{n-1-k}$, and $\delta_{j,k+1} = \emptyset$ otherwise; that is, $\blockE'_i$ is $\blockE_i$ with the order of nodes reversed.
We also need words $\blockF_{i}$ and $\blockF_{i}'$ of the form~\eqref{eq:graph-enc}. In $\blockF_{i}$, for $0 \leq j < n$, we have $\delta_{j,n} = \{A_j^{i+1}\}$ and, for $0 \leq k < n$, $\delta_{j,k} = \{B_{k,j}^i\}$ if $G$ has $A_k \to A_j$, and $\delta_{j,k} = \emptyset$ otherwise; thus, segment $j$ of $\blockF_i$ lists the edges entering $A_j$, followed by $A^{i+1}_j$. In $\blockF_{i}'$, we have $\delta_{j,n} = \{A_{n-1-j}^{i+1}\}$ and $\delta_{j,k} = \{B_{n-1-k,n-1-j}^i\}$ if $A_{n-1-k} \to A_{n-1-j}$ is in $G$, and $\delta_{j,k} = \emptyset$ otherwise; that is, $\blockF'_i$ is $\blockF_i$ with the order of nodes reversed. These definitions are illustrated in Fig.~\ref{blocks}.

\begin{figure}[hbtp]
\begin{center}
\begin{minipage}[b]{0.6\textwidth}
\begin{tikzpicture}[nd/.style={draw,thick,circle,inner sep=0pt,minimum size=1.5mm,fill=white}, xscale=.8]
\draw[thick,gray,-] (0,0) -- (11,0);
\slin{0,0}{\scriptsize{$A^i_0$}}{\scriptsize$0$};
\slin{1,0}{\scriptsize{}}{\scriptsize$1$};
\slin{2,0}{\scriptsize{$B^i_{0,1}$}}{\scriptsize$2$};
\slin{3,0}{\scriptsize{$B^i_{0,2}$}}{\scriptsize$3$};
\slin{4,0}{\scriptsize{$A^i_1$}}{\scriptsize$4$};
\slin{5,0}{\scriptsize{}}{\scriptsize$5$};
\slin{6,0}{\scriptsize{}}{\scriptsize$6$};
\slin{7,0}{\scriptsize{}}{\scriptsize$7$};
\slin{8,0}{\scriptsize{$A^i_2$}}{\scriptsize$8$};
\slin{9,0}{\scriptsize{$B^i_{2,0}$}}{\scriptsize$9$};
\slin{10,0}{\scriptsize{}}{\scriptsize$10$};
\slin{11,0}{\scriptsize{$B^i_{2,2}$}}{\scriptsize$11$};

\node at (-0.5,0) (n0) {$\blockE_i$};

\draw[thick,gray,-] (0,-1.5) -- (11,-1.5);
\slin{0,-1.5}{\scriptsize{$A^i_2$}}{\scriptsize$0$};
\slin{1,-1.5}{\scriptsize{$B^i_{2,2}$}}{\scriptsize$1$};
\slin{2,-1.5}{\scriptsize{}}{\scriptsize$2$};
\slin{3,-1.5}{\scriptsize{$B^i_{2,0}$}}{\scriptsize$3$};
\slin{4,-1.5}{\scriptsize{$A^i_1$}}{\scriptsize$4$};
\slin{5,-1.5}{\scriptsize{}}{\scriptsize$5$};
\slin{6,-1.5}{\scriptsize{}}{\scriptsize$6$};
\slin{7,-1.5}{\scriptsize{}}{\scriptsize$7$};
\slin{8,-1.5}{\scriptsize{$A^i_0$}}{\scriptsize$8$};
\slin{9,-1.5}{\scriptsize{$B^i_{0,2}$}}{\scriptsize$9$};
\slin{10,-1.5}{\scriptsize{$B^i_{0,1}$}}{\scriptsize$10$};
\slin{11,-1.5}{\scriptsize{}}{\scriptsize$11$};

\node at (-0.5,-1.5) (n0) {$\blockE_i'$};

\draw[thick,gray,-] (0,-3) -- (11,-3);
\slin{0,-3}{\scriptsize{}}{\scriptsize$0$};
\slin{1,-3}{\scriptsize{}}{\scriptsize$1$};
\slin{2,-3}{\scriptsize{$B^i_{2,0}$}}{\scriptsize$2$};
\slin{3,-3}{\scriptsize{$A^{i+1}_0$}}{\scriptsize$3$};
\slin{4,-3}{\scriptsize{$B^i_{0,1}$}}{\scriptsize$4$};
\slin{5,-3}{\scriptsize{}}{\scriptsize$5$};
\slin{6,-3}{\scriptsize{}}{\scriptsize$6$};
\slin{7,-3}{\scriptsize{$A^{i+1}_1$}}{\scriptsize$7$};
\slin{8,-3}{\scriptsize{$B^i_{0,2}$}}{\scriptsize$8$};
\slin{9,-3}{\scriptsize{}}{\scriptsize$9$};
\slin{10,-3}{\scriptsize{$B^i_{2,2}$}}{\scriptsize$10$};
\slin{11,-3}{\scriptsize{$A^{i+1}_2$}}{\scriptsize$11$};

\node at (-0.5,-3) (n0) {$\blockF_i$};

\draw[thick,gray,-] (0,-4.5) -- (11,-4.5);
\slin{0,-4.5}{\scriptsize{$B^i_{2,2}$}}{\scriptsize$0$};
\slin{1,-4.5}{\scriptsize{}}{\scriptsize$1$};
\slin{2,-4.5}{\scriptsize{$B^i_{0,2}$}}{\scriptsize$2$};
\slin{3,-4.5}{\scriptsize{$A^{i+1}_2$}}{\scriptsize$3$};
\slin{4,-4.5}{\scriptsize{}}{\scriptsize$4$};
\slin{5,-4.5}{\scriptsize{}}{\scriptsize$5$};
\slin{6,-4.5}{\scriptsize{$B^i_{0,1}$}}{\scriptsize$6$};
\slin{7,-4.5}{\scriptsize{$A^{i+1}_1$}}{\scriptsize$7$};
\slin{8,-4.5}{\scriptsize{$B^i_{2,0}$}}{\scriptsize$8$};
\slin{9,-4.5}{\scriptsize{}}{\scriptsize$9$};
\slin{10,-4.5}{\scriptsize{}}{\scriptsize$10$};
\slin{11,-4.5}{\scriptsize{$A^{i+1}_0$}}{\scriptsize$11$};

\node at (-0.5,-4.5) (n0) {$\blockF_i'$};

\end{tikzpicture}
\end{minipage}
\mbox{}\hspace*{1cm}
\begin{minipage}[b]{0.2\textwidth}
\begin{tikzpicture}[->,thick,node distance=2cm, transform shape,scale=1]

\node (s00) {\small$A_0$};
\node[right of = s00] (s11) {\small$A_2$} edge[above, <->] (s00) edge[loop right] (s11);
\node[above right of = s00] (s21) {\small$A_1$} edge[left, <-] (s00);

\node at (0,1.2) {\large $G$};
\end{tikzpicture}

\vspace{2cm}
\end{minipage}

\caption{Directed graph $G$ with $n = 3$ and its encodings by the words $\blockE_i$, $\blockE'_i$, $\blockF_i$, $\blockF'_i$, for $0 \le i < 3$.}
\label{blocks}
\end{center}
\end{figure}

The source $A_s$ and target $A_t$ are encoded by the following words $\blockS$, $\blockS'$ and $\blockT$, $\blockT'$. In $\blockS$ of the form~\eqref{eq:graph-enc}, the only non-empty symbol is $\delta_{s, 0} = \{A_s^0\}$; in $\blockS'$ of the form~\eqref{eq:graph-enc}, the only non-empty character is $\delta_{n-1-s, 0} = \{A_s^0\}$. Similarly, the only non-empty character in $\blockT$ is $\delta_{t, 0} = \{A_t^n\}$ and the only non-empty character in $\blockT'$ is $\delta_{n-1-t, 0} = \{A_t^n\}$.

The positive data instances $\D^+_1,\D^+_2,\D^+_3,\D^+_4 \in E^+$ are defined by taking:
\[
\D_1^+ = \emptyset \blockE_{0}\blockE_{1} \dots \blockE_{n-1} \blockT, \quad
\D_2^+ = \emptyset \blockE_{0}'\blockE_{1}' \dots \blockE_{n-1}'  \blockT', \quad
\D_3^+ = \emptyset \blockS \blockF_{0} \dots \blockF_{n-2} \blockF_{n-1},\quad
\D_4^+ = \emptyset \blockS' \blockF_{0}' \dots \blockF_{n-2}' \blockF_{n-1}',
\]
where trailing $\emptyset$s are dropped.
To define the negative data instance $\D^- \in E^-$, we take the words $\blockA_i = \emptyset^{2d} \delta_0 \dots \delta_{n-1}$ with $\delta_j = \{A_j^i\}$, for $0 \leq i \leq n$ and $0 \leq j < n$, and $\blockN_i = \emptyset^{2d} \delta_{0,0} \dots \delta_{0,n-1} \dots \delta_{n-1,0} \dots \delta_{n-1,n-1}$, where $\delta_{j,k} = \{B^i_{j,k}\}$, for $0 \leq i < n$ and $0 \leq j,k < n$, and then set
\begin{multline*}
\D^- = \emptyset \ \underbrace{\blockN_0 \blockA_1 \blockN_1 \blockA_2 \blockN_2\dots \blockA_{n-1} \blockN_{n-1} \blockA_n}_{\blockB_0} \
\underbrace{\blockA_0 \blockA_1 \blockN_1 \blockA_2 \blockN_2\dots \blockA_{n-1} \blockN_{n-1} \blockA_n}_{\blockB_1} \
\underbrace{\blockA_0 \blockN_0 \blockN_1 \blockA_2 \blockN_2\dots \blockA_{n-1} \blockN_{n-1} \blockA_n}_{\blockB_2} \dots \\
\underbrace{\blockA_0 \blockN_0 \dots \blockA_{n-2} \blockN_{n-2} \blockA_{n-1} \blockA_n}_{\blockB_{2n-1}} \ \underbrace{\blockA_0 \blockN_0 \blockA_1 \blockN_1 \dots \blockA_{n-1} \blockN_{n-1}}_{\blockB_{2n}}.
\end{multline*}
More precisely, after the first $\emptyset$, the word $\D^-$ contains blocks $\blockB_i = \blockA_0 \blockN_0 \dots \blockA_{n-1} \blockN_{n-1} \blockA_{n}$, $0 \leq i \le 2n$, with $\blockA_{i/2}$  omitted if $i$ is even, and $\blockN_{(i-1)/2}$ omitted if $i$ is odd. Note that no sequence of the form  $\{A^0_{v_0}\} \{B^0_{v_0, v_1}\} \dots \{A^{n-1}_{v_{n-1}}\} \{B^{n-1}_{v_{n-1}, v_{n}}\} \{A^n_{v_n}\}$, $0 \leq v_j < n$, is a subsequence of $\D^-$. Indeed, if the $k$th symbol of such a sequence, $0 \le k \le 2n$, were matched in $\blockB_{\beta(k)}$, then $\beta$ would be non-decreasing with $\beta(k) \ne k$ (as $\blockB_k$ does not contain the omitted word $\blockA_{k/2}$ or $\blockN_{(k-1)/2}$, which is the only one with the $k$th symbol); by induction on $k$, we would then have $\beta(k) \geq k+1$ for all $k \le 2n$, which is impossible.

It follows from the definition that $E$ can be constructed by a logspace transducer. Thus, to establish $\NL$-hardness, it remains to prove the following:

\begin{lemma}
There exists a path from $A_s$ to $A_t$ in $G$ iff $E= (E^+, E^-)$ has a fitting query in $\Qp[\Diamond]$.
\end{lemma}
\begin{proof}
$(\Rightarrow)$ If $A_t$ is reachable from $A_s$, then, by the definition of $G$, there is a sequence $A_s = A_{v_0}, A_{v_1}, \dots, A_{v_n}= A_t$, $0 \leq v_j < n$, with edges $A_{v_j} \to A_{v_{j+1}}$ in $G$. We claim that the $\Qp[\Diamond]$-query
\[
\q = \Diamond \{A^0_{v_0}\} \Diamond \{B^0_{v_0, v_1}\} \dots \Diamond \{A^{n-1}_{v_{n-1}}\} \Diamond \{B^{n-1}_{v_{n-1}, v_{n}}\} \Diamond \{A^n_{v_n}\}
\]
fits $E$. Indeed, by the observation above, $\D^-, 0 \not \models \q$.
We have $\D^+_1, 0 \models \q$ because the segment $v_j$ of $\blockE_j$ contains the  subsequence $\{A_{v_j}^j\}, \{B_{v_j, v_{j+1}}^j \}$, for $0 \leq j < n$, and $\blockT$ contains $\{A_{v_n}^n\}$. We have $\D^+_3, 0 \models \q$ since $\blockS$ contains $\{A_{v_0}^0\}$ and segment $v_{j+1}$ of $\blockF_j$ contains the subsequence $\{B_{v_j, v_{j+1}}^j \}, \{A_{v_{j+1}}^{j+1}\}$, for $0 \leq j < n$. In the same way (using segments $n-1-v_j$ of $\blockE'_j$ and $n-1-v_{j+1}$ of $\blockF'_j$), one can see that $\D^+_2, 0 \models \q$ and $\D^+_4,0 \models \q$.

$(\Leftarrow)$ Suppose $E=(E^+,E^-)$ has a fitting $\Qp[\Diamond]$-query $\q = \rho_0 \Diamond \rho_1 \Diamond \dots \Diamond \rho_m$. As every letter of each $\D \in E^+$ contains at most one atom and the first letter is empty, $\rho_0 = \top$ and each $\rho_i$ is either $\top$ or $\{X\}$ with an atom $X$ of the form $A_j^u$, $0 \le u \le n$, or $B_{j,k}^u$, $0 \le u < n$. We write $X^u$ for such an atom with superscript $u$. Let $\rho_{i_0}, \dots, \rho_{i_l}$ be the maximal  subsequence of $\q$ with all $\rho_{i_j} \neq \top$ (by the normal form, $i_l = m$). By the definition of $E^+$, whenever $\rho_{i_j} = \{X^u\}$ and $\rho_{i_{j+1}} = \{X^{u'}\}$, then $u' \geq u$ and one of the following conditions holds:
\begin{itemize}
\item[$(a)$] $u' = u$, $X^u = A_{j}^u$, $X^{u'} = B_{j,k}^{u'}$ and   $A_j \to A_k$ is an edge in $G$;

\item[$(b)$] $u' = u+1$, $X^u = B_{k,j}^u$, $X^{u'} = A_j^{u'}$  and   $A_k \to A_j$ is an edge in $G$;

\item[$(c)$] $u' = u+1$, $X^u = A_j^u$; 

\item[$(d)$] $u' = u+1$, $X^u = B_{j,k}^u$, $X^{u'} = B_{j',k'}^{u'}$;

\item[$(e)$] $u' > u+1$.
\end{itemize}
Indeed, the superscripts do not decrease along $\D^+_1$; two distinct atoms with the same superscript occur in the same order in $\D^+_1$ and $\D^+_2$ only if they are $A^u_j$ and $B^u_{j,k}$, in this order; $B^u_{k,j'}$ precedes $A^{u+1}_j$ in both $\D^+_3$ and $\D^+_4$ only if $j' = j$; and $B^u_{j,k}$ occurs in $E^+$ only if $A_j \to A_k$ is in $G$.
The picture below illustrates conditions $(a)$--$(e)$; to avoid clutter, we omitted the subscripts and arrows for case $(e)$:\\
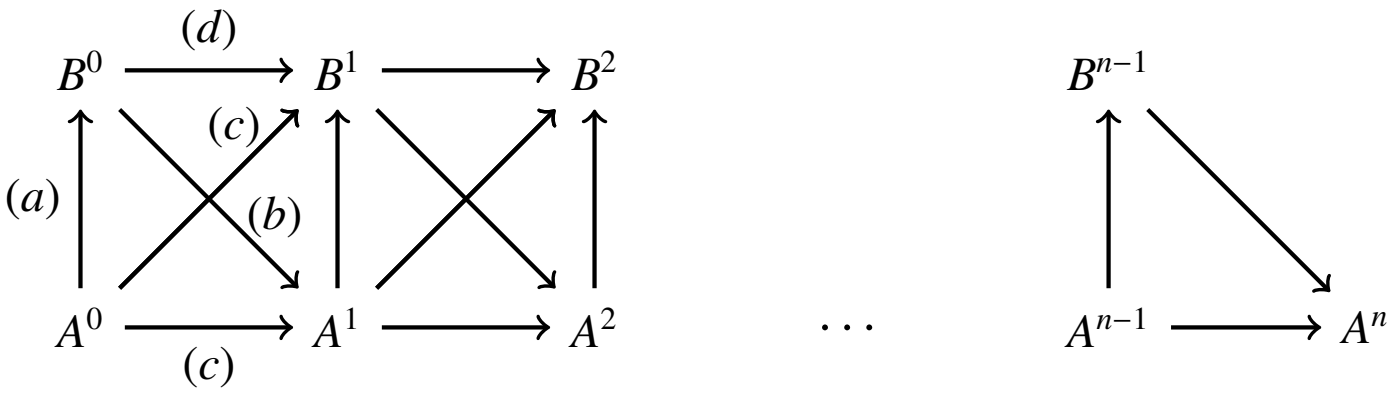
\centerline{
\begin{tikzpicture}[->,thick,node distance=1.7cm, transform shape,scale=1]

\node (a0) {\small$A^0$};
\node[above of = a0] (e0) {\small$B^0$} edge[<-] node [left] {\small$(a)$} (a0);
\node[right of = a0] (a1) {\small$A^1$} edge[<-] node [below] {\small$(c)$} (a0) edge[right, <-] node [pos=0.4] {\small$(b)$}(e0);
\node[above of = a1] (e1) {\small$B^1$} edge[left, <-] node [pos=0.1] {\small$(c)$} (a0) edge[<-] (a0) edge[<-] (a1) edge[<-] node [above] {\small$(d)$} (e0);
\node[right of = a1] (a2) {\small$A^2$} edge[<-] (a1) edge[<-] (e1);
\node[above of = a2] (e2) {\small$B^2$} edge[<-] (a1) edge[<-] (a1) edge[<-] (a2) edge[<-] (e1);

\node[right of = a2] (m) {$\dots$};

\node[right of = m] (an1) {\small$A^{n-1}$};
\node[above of = an1] (en1) {\small$B^{n-1}$} edge[<-] (an1);

\node[right of = an1] (an) {\small$A^n$} edge[<-] (an1) edge[<-] (en1);
\end{tikzpicture}
}\\
We also note three additional properties that follow from the definition of $E^+$:
\begin{itemize}
\item[$(f)$] if $\rho_{i_0} = \{A^0_j\}$, then $j = s$, and if $\rho_{i_l} = \{A^n_j\}$, then $j = t$;

\item[$(g)$] if $\rho_{i_j} = \{X^u\}$ and $\rho_{i_{j+1}} = \{X^{u'}\}$, then $i_{j+1} - i_j < (u' - u + 1)d$;

\item[$(h)$] if $\rho_{i_0} = \{ X^u\}$, then $i_0 \leq (u+1)d$.
\end{itemize}
Property $(f)$ holds because $A^0_s$ is the only atom $A^0_j$ in $\D^+_3$ and $A^n_t$ is the only atom $A^n_j$ in $\D^+_1$; properties $(g)$ and $(h)$ hold because $\D^+_1, 0 \models \q$ and the atoms with superscript $u$ occur in $\D^+_1$ only at timestamps in the interval $[1+ud, (u+1)d]$.

Define the \emph{rank} of $A^u_j$ to be $2u$ and the rank of $B^u_{j,k}$ to be $2u+1$. Thus, $\blockA_u$ lists all atoms of rank $2u$, $\blockN_u$ lists all atoms of rank $2u+1$, and $\blockB_r$ is obtained from $\blockA_0 \blockN_0 \dots \blockA_{n-1} \blockN_{n-1} \blockA_n$ by omitting the word that lists the atoms of rank $r$. By $(a)$--$(e)$, the ranks of the atoms in $\rho_{i_0}, \dots, \rho_{i_l}$ strictly increase. The key observation is the following:
\begin{itemize}
\item[$(\dagger)$] if some $r$ with $0 \le r \le 2n$ is not the rank of an atom in $\rho_{i_0}, \dots, \rho_{i_l}$, then $\emptyset \blockB_r, 0 \models \q$, and so $\D^-, 0 \models \q$.
\end{itemize}
To show $(\dagger)$, we match each $\rho_{i_j} = \{X^u\}$ with the unique occurrence of $X^u$ in $\blockB_r$; as the ranks increase, these occurrences are ordered in the same way as the $\rho_{i_j}$. In $\emptyset \blockB_r$, the occurrence of an atom $X^u$ of rank $\tau \in \{2u, 2u+1\}$ is preceded by the first $\emptyset$, at least $\max\{0, \tau - 1\}$ complete words $\blockA_{u''}$ or $\blockN_{u''}$, each of length $\ge 2d + n$, and the prefix $\emptyset^{2d}$ of its own word. So its timestamp is at least $1 + 2d + \max\{0, 2u - 1\}(2d+n) \geq (u+1)d$, which, by $(h)$, leaves enough room for $\rho_0 \Diamond \dots \Diamond \rho_{i_0-1}$ before the occurrence matching $\rho_{i_0}$. Similarly, if $\rho_{i_j} = \{X^u\}$ and $\rho_{i_{j+1}} = \{X^{u'}\}$, then their ranks differ by at least $\max\{1, 2(u'-u) - 1\}$, and so, between the occurrences of $X^u$ and $X^{u'}$ in $\blockB_r$, there are at least $\max\{0, 2(u'-u) - 3\}$ complete words of length $\ge 2d+n$ and the prefix $\emptyset^{2d}$ of the word containing $X^{u'}$. Thus, the distance between these occurrences is at least $1 + 2d + \max\{0, 2(u'-u) - 3\}(2d+n) \geq (u'-u+1)d$, which, by $(g)$, leaves enough room for the $\top$-conjuncts between $\rho_{i_j}$ and $\rho_{i_{j+1}}$. 
Finally, $\emptyset\blockB_r, 0 \models \q$ implies $\D^-, 0 \models \q$, as can be easily verified by the reader.

Our aim is to show that $\rho_{i_0} = \{A^0_{v_0}\}, \rho_{i_1} = \{B^0_{v_0, v_1}\}, \dots, \rho_{i_{2n-1}} = \{B^{n-1}_{v_{n-1}, v_{n}}\}, \rho_{i_{2n}} = \{A^n_{v_n}\}$, where $0 \leq v_j < n$, $v_0 = s$, $v_n = t$ and $A_{v_j} \to A_{v_{j+1}}$ in $G$, for all $j < n$, which would indicate that there is a path from $A_s$ to $A_t$ in $G$ (with $n+1$ nodes). We first show by induction on $k \le 2n$ that $k \le l$ and the atom in $\rho_{i_k}$ is of rank $k$. Suppose this holds for all $k' < k$ but not for $k$. Since the ranks strictly increase, $k$ is then not the rank of any atom in $\rho_{i_0}, \dots, \rho_{i_l}$, and so $\D^-, 0 \models \q$ by $(\dagger)$, which is impossible. As no rank exceeds $2n$, we also obtain $l = 2n$. Thus, $\rho_{i_{2u}} = \{A^u_{v_u}\}$, for $0 \le u \le n$, and $\rho_{i_{2u+1}} = \{B^u_{j_u,k_u}\}$, for some $v_u, j_u, k_u < n$. Consequently, any two consecutive $\rho_{i_j}$ and $\rho_{i_{j+1}}$ fall under $(a)$ or $(b)$, so $j_u = v_u$, $k_u = v_{u+1}$ and $A_{v_u} \to A_{v_{u+1}}$ is an edge in $G$, for all $u < n$. Finally, $v_0 = s$ and $v_n = t$ follow from $(f)$.
\end{proof}

This completes the proof of Theorem~\ref{thm:ptimeproofs1}.
\end{proof}

Next, we define representation graphs $\mathfrak P$, $\mathfrak N$ and $\mathfrak P \otimes \mathfrak N$ for $\Qpnd$ and $E = (E^+,E^-)$.
The nodes of $\mathfrak P$ are now all pairs $(\avec{n}, t)$, where $\avec{n} = (n_1, \dots, n_{\cp})$ is defined as before, $t$ is such that $0 \leq t \leq \mathsf{dist}(\avec{n}, E^+)$, for  $\mathsf{dist}(\avec{n}, E^+)= \min \{ \max \D_i^+ - n_i \mid 1 \leq i \leq \cp\}$ and either $t=0$, or both $\avec{l}(\avec{n}+t) \neq \emptyset$ and, if $\avec{n} \neq \avec{0}$, $\avec{l}(\avec{n}) \neq \emptyset$.
Intuitively, $t$ indicates that we are interested in the intervals $[n_i, n_i+t]$ (rather than all $n_i \in \mathbb N$ in the case of $\Qpd$-queries) because $\Qpnd$-queries take the form $
\qr_0 \Diamond \qr_1 \Diamond \dots \Diamond \qr_\ell$ with subqueries $\qr_j = \rho_0 \nxt \rho_1 \dots \nxt \rho_{t_j}$, for $0 \leq t_j \leq \mathsf{dist}(\avec{0}, E^+)$,  where either $\qr_j = \rho_0$ or both $\rho_{t_j} \neq \emptyset$ and, for $j > 0$, $\rho_0 \neq \emptyset$.
Let $\avec{n}+t = (n_1+t, \dots, n_{\cp}+t)$. We write $\avec{n} < \avec{n}'$ if $n_i < n_i'$, for all $i$, $1 \leq i \leq \cp$. The edges of $\mathfrak P$ are all $(\avec{n},t) \to (\avec{n}',s)$ with $\avec{n}+t < \avec{n}'$. 
The label $\avec{l}(\avec{n}, t)$ of $(\avec{n},t)$ in $\mathfrak P$ is the vector $\big(\avec{l}(\avec{n}), \avec{l}(\avec{n}+1), \dots, \avec{l}(\avec{n}+t)\big)$, where $\avec{l}(\avec{n}) = \{A \in \sigma \mid A(n_i) \in \D_i^+ \text{ for all $i$}\}$.

The nodes of $\mathfrak N$ are now tuples of the form $(\avec{m},t)$, where $0 \leq t \leq \min \{ \max \D^+ \mid \D^+ \in E^+\}$.
Let $m_j+t = \infty$ if $m_j + t > \max \mathcal D_j^-$ and $\infty + t = \infty$ for $t \geq 0$, and let $\avec{m} + t = (m_1+t, \dots, m_{\cm}+t)$. 
The edges of $\mathfrak N$ are all $(\avec{m},t) \to (\avec{m}',s)$ with  $\avec{m} + t < \avec{m}'$. 
The label $\avec{l}(\avec{m},t)$ of each node $(\avec{m},t)$ is the vector $\big(\avec{l}(\avec{m}), \avec{l}(\avec{m}+1), \dots, \avec{l}(\avec{m}+t)\big)$, where, as before, $\avec{l}(\avec{m}) = \{A \in \sigma \mid A(m_j) \in \D_j^- \text{ for all $j$ such that } m_j \neq \infty\}$.

The graph $\mathfrak P \otimes \mathfrak N$ contains nodes $(\avec{0}, \avec{m}, t)$, for $(\avec{0}, t)$ in $\mathfrak P$, such that $m_j = 0$ if $\D_j^-, 0 \models \avec{l}(\avec{0}, t)$ and $m_j = \infty$ otherwise, for $1 \leq j \leq \cm$, and also nodes $(\avec{n}, \avec{m}, t)$ with $(\avec{n},t) \neq (\avec{0},t)$ from $\mathfrak P$ and $(\avec{m},t)$ from $\mathfrak N$ with $\avec{l}(\avec{n},t) \subseteq \avec{l}(\avec{m},t)$.
The edges of $\mathfrak P \otimes \mathfrak N$ are $(\avec{n}, \avec{m},t) \to (\avec{n}', \avec{m}',s)$ such that $(\avec{n},t) \to (\avec{n}',s)$, $(\avec{m},t) \to (\avec{m}',s)$ and there is no node $(\avec{n}', \avec{m}'', s)$ with $(\avec{m},t) \to (\avec{m}'',s)$, $\avec{m}_j'' < \avec{m}_j'$ and $\avec{m}_j'' \neq \infty$, for some $j$, $1 \leq j \leq \cm$. The latter \emph{minimality} condition on $\avec{m}'$ ensures that, for given $(\avec{n}, \avec{m},t)$ and $(\avec{n}',s) \leftarrow (\avec{n},t)$, there is a unique $(\avec{m}',s)$ such that $(\avec{n}, \avec{m},t) \to (\avec{n}', \avec{m}',s)$.
For a path
\begin{equation}\label{eq:prod-path-nxt}
\pi = (\avec{n}_0, \avec{m}_0, {t_0}), \dots, (\avec{n}_\ell, \avec{m}_\ell,{t_\ell})
\end{equation}
in $\mathfrak P \otimes \mathfrak N$, we define the $\Qpnd$-query $\q_\pi = \avec{l}(\avec{n}_0,{t_0}) \Diamond \avec{l}(\avec{n}_1,{t_1}) \Diamond \dots \Diamond \avec{l}(\avec{n}_\ell,{t_\ell})$.
The path is called \emph{separating} if $\avec{n}_0 = \avec{0}$, $\avec{l}(\avec{n}_\ell+t_\ell) \neq \emptyset$ and $\avec{m}_\ell+t_\ell = \avec{\infty}$.

\begin{lemma}\label{th:reach-with-nxt}
We have $\sepa(E,\Qpnd) \ne \emptyset$ iff $\mathfrak P \otimes \mathfrak N$ for $\Qpnd$ contains a separating path $\pi$, in which case $\q_\pi$ fits $E$.
\end{lemma}
\begin{proof}
In order to compare $\Qp[\nxt]$-queries with the labels $\avec{l}$, it will be convenient to treat queries $\qr = \rho_0 \nxt \rho_1 \nxt \dots \nxt \rho_k$ as vectors $(\rho_0, \rho_1, \dots, \rho_k)$. Given a vector $\qr' = (\rho_0', \rho_1', \dots, \rho_k')$, we write $\qr \subseteq \qr'$ if $\rho_i \subseteq \rho_i'$, for all $i \leq k$.

$(\Rightarrow)$ Suppose $\q = \qr_0 \Diamond \qr_1 \Diamond \dots \Diamond \qr_\ell$ (in normal form) fits $E$ and $\qr_i = (\rho_i^0, \rho_i^1, \dots, \rho_i^{p_i})$, for $i \le \ell$. If $\ell = 0$, we can further assume that $\rho_0^{p_0} \neq \emptyset$. 
It follows that
$\qr_0 \subseteq \avec{l}(\avec{0},{p_0})$ and $\qr_0 \not \subseteq \big(\ell^-_j(0), \dots, \ell^-_j(p_0)\big)$, for all $j$, $1 \leq j \leq \cm$.  Then $\avec{l}(\avec{0}+p_0) \neq \emptyset$, $(\avec 0,{p_0})$ is a node in $\mathfrak P$, and $(\avec{0}, \avec{\infty},{p_0})$ (so $\avec{\infty} + p_0 = \avec{\infty}$) is in $\mathfrak P \otimes \mathfrak N$.

Suppose $\ell > 0$, $\qr_0 \Diamond \qr_1 \Diamond \dots \Diamond \qr_{\ell-1}$ does not fit $E$, and $\rho_\ell^{p_\ell} \neq \emptyset$.
Set $\avec{n}_0 = \avec{0}$. Assuming that $\avec{n}_i = (n_1, \dots, n_{\cp})$ has been defined, we set $\avec{n}_{i+1} = (n_1', \dots, n_{\cp}')$, where $n_j' = \min \{ n \mid n > n_j+p_i, \qr_{i+1} \subseteq \big(\ell^+_j(n), \ell^+_j(n+1), \dots, \ell^+_j(n+p_{i+1})\big) \}$, for $0 \leq i < \ell$. Clearly, we have a path $(\avec{n}_0,{p_0}), \dots, (\avec{n}_\ell,{p_\ell})$ in $\mathfrak P$ and $\avec{l}(\avec{n}_\ell+p_\ell) \neq \emptyset$.
Then we take $\avec{m}_0$ equal to $\avec{m}$ satisfying $m_j = 0$ if $\avec{l}(\avec{0},{p_0}) \subseteq (\ell^-_j(0), \dots, \ell^-_j(p_0))$, and $m_j = \infty$ otherwise, for all $j$, $1 \leq j \leq \cm$. 
We set $\avec{m}_{i+1}$ to be $\avec{m}$ such that $(\avec{n}_i, \avec{m}_i, {p_i}) \to (\avec{n}_{i+1}, \avec{m}, {p_{i+1}})$. 
We claim that the path $(\avec{n}_0, \avec{m}_0, {p_0}), \dots, (\avec{n}_\ell, \avec{m}_\ell, {p_\ell})$ is such that $\avec{m}_\ell + {p_\ell} = \avec{\infty}$. 
Indeed, let $d_{i,j} = \min \{ s \mid \D_j^- \leftarrow_s \avec{l}(\avec{n}_0, {p_0}) \Diamond \dots \Diamond \avec{l}(\avec{n}_i,{p_i})\}$ or $d_{i,j} = \infty$ if such $s$ does not exist, for $0 \leq i \leq \ell$ and $1 \leq j \leq \cm$. 
Let $\avec{d}_i = (d_{i,1}, \dots, d_{i,\cm})$. 
It follows that $\avec{d}_\ell= \avec{\infty}$. 
It is easily shown by induction on $i$ that $\avec{d}_i = \avec{m}_i+p_i$.

$(\Leftarrow)$ Suppose \eqref{eq:prod-path-nxt} is a separating path.
Then the $\Qpnd$-query $\q_\pi$ fits $E$. Indeed, clearly $\D_j^+, 0 \models \q_\pi$, for all $\D_j^+ \in E^+$, and by induction on $i$, we can show that $\avec{d}_i = \avec{m}_i+t_i$, which implies $\D_j^-, 0 \not \models \q_\pi$, for all $\D_j^- \in E^-$.
\end{proof}

Lemma~\ref{th:reach-with-nxt} together with Theorem~\ref{thm:ptimeproofs1} and Lemma~\ref{th:data-reduction} yields the following:
\begin{theorem}\label{thm:ptimeproofs2}
Fitting existence for $\Qpnd$ is \NLogSpace{}-complete if the number of positive and negative examples is bounded.
\end{theorem}

It remains to prove the $\text{AC}^0$-complexity result for $\Qint$:

\begin{theorem}\label{thm:ac0}
Fitting existence for $\Qint$ is in $\text{AC}^0$ if the number of positive examples is bounded.
\end{theorem}
\begin{proof}
Observe first that it is enough to consider example sets with a single negative example.  Indeed, suppose that $E = (E^+, E^-)$, $E^- = \{\D^-_1, \dots, \D^-_m \}$, $N = \min \{\max \D^+ \mid \D^+ \in E^+\}$, and $k = \max \{\max \D^- \mid \D^- \in E^-\}$.
For $\D = \delta_0\delta_1 \dots \delta_\ell$, let $\D^\emptyset = \emptyset \delta_1 \dots \delta_\ell$.
We show that $E$ has a fitting query in $\Qint$ iff 
$$E' = \big( \{\D^\emptyset \mid \D \in E^+\}, \{\emptyset^{k - \max \D^-_1 + N}(\D^-_1)^\emptyset \emptyset^{k - \max \D^-_2 + N}(\D^-_2)^\emptyset \dots \emptyset^{k -\max\D^-_m + N} (\D^-_m)^\emptyset \} \big)$$ 
has one.
$(\Rightarrow)$ Suppose $\q = \Diamond \rho_1 \nxt \rho_2 \nxt \dots \nxt \rho_{t}$ with $\rho_1 \neq \top$ and $\rho_t \neq \top$ fits $E$. Clearly, $\D^\emptyset, 0 \models \q$, for every $\D \in E^+$, and $t \le N$.
Now, if we had the negative data instance of $E'$ satisfying $\q$, then we would also have an $i$, $1 \leq i \leq m$, with $\D^-_i, 0 \models \q$, which is a contradiction. The implication $(\Leftarrow)$ is obvious.
It is not hard to see that $E'$ can be computed in $\text{AC}^0$: first convert $E$ to $E'' = \big(E^+, \{\emptyset^{k - \max \D^-_1 + N}(\D^-_1)^\emptyset, \dots, \emptyset^{k-\max\D^-_m + N} (\D^-_m)^\emptyset\}\big)$, and then, since all the negative data instances have the same $\max = N+k$, transform $E''$ to $E'$ using addition and multiplication in uniform $\text{AC}^0$.  

Now, similarly to the proof of Theorem~\ref{th:cont-ac0}, we construct an FO-sentence that is true over the structure representing $E = (\{\D_1, \dots, \D_n\}, \{\D\})$ iff $E$ has a fitting query in $\Qint$. Suppose first that the signature $\sigma$ of $E$ is fixed.  Given any $t_1 \leq \max \D_1, \dots, t_n \leq \max \D_n$, the formula
\[
\psi(t_1, \dots, t_n) = \bigvee_{A \in \sigma} \big( A(t_1) \in \D_1 \land \dots \land A(t_n) \in \D_n \big)
\]
checks whether the set $\rho = \{ A \mid A(t_i) \in \D_i \text{ for all $i$, }1 \leq i \leq n \}$ is not empty, and the formula
\begin{multline*}
\varphi(t_1, \dots, t_n, s) ~=~  \psi(t_1, \dots, t_n) \land{} \\
\mbox{}\qquad \exists x \, \big( \bigwedge_{1 \leq i \leq n} (x \leq  \max \D_i - t_i) \land \psi(t_1+x, \dots, t_n+x) \land \neg \exists x' \ \big( (x' > x) \land \psi(t_1+x', \dots, t_n+x') \big) \land {} \\
\neg \forall y \, \big[ (0 \leq y \leq x) \to \bigwedge_{A \in \sigma}(A(t_1+y) \in \D_1 \land \dots \land A(t_n+y) \in \D_n \to A(s+y) \in \D)\big] \big)
\end{multline*}
checks, given timestamps $t_i$ as above and $s \leq \max \D$, whether there exists $x \geq 0$ such that the sequence $\rho_0, \dots, \rho_x$ with $\rho_j = \{ A \mid A(t_i+j) \in \D_i \text{ for all $i$, }1 \leq i \leq n \}$ satisfies the following conditions:
\begin{itemize}
\item[--] $\rho_0 \neq \emptyset$, $\rho_x \neq \emptyset$;

\item[--] $\rho_0, \dots, \rho_x$ cannot be extended to $\rho_0, \dots, \rho_x, \dots, \rho_{x'}$ with $\rho_{x'} \neq \emptyset$;

\item[--] it is not the case that $\rho_j \subseteq \{A \mid A(s+j) \in \D\}$, for all $0 \leq j \leq x$.
\end{itemize}
Then $E$ has a fitting query in $\Qint$ iff there exist $t_1 \geq 1, \dots, t_n \geq 1$ such that, for each $s \geq 1$, the formula $\varphi(t_1, \dots, t_n, s)$ holds in $E$, with $\Diamond \rho_0 \nxt \rho_1 \dots \nxt \rho_x$ being a fitting query; cf.\ the proof of Lemma~\ref{th:reach-with-nxt}. Thus, the FO-sentence
\[
\exists t_1 \dots \exists t_n \, \big(\bigwedge_{1 \leq i \leq n} (1 \leq t_i \leq \max \D_i) \land \forall s \, \big[(1 \leq s \leq \max \D) \to \varphi(t_1, \dots, t_n, s)\big]\big)
\]
is true in $E$ iff $E$ has a fitting query in $\Qint$.

If $\sigma$ is not fixed, we can use the same encoding of the input data instances as in the proof of Theorem~\ref{th:cont-ac0}.
\end{proof}


\section{Strengthening and Weakening Frontiers}
\label{sec:frontiers}

A key to the fitting verification and counting problems formulated in Section~\ref{sec:example} is the following notion of strengthening and weakening frontiers.
Let $\sigma$ be a signature, $\Q$ a class of queries and $\q \in \Q^\sigma$.
A set $\frs \subseteq \Q^\sigma$ is called a \emph{strengthening frontier} for $\q$ in $\Q^\sigma$ if the following conditions hold:
\begin{itemize}
\item[--] for any $\q'\in \frs$, we have $\q'\models \q$ and $\q'\not\equiv \q$;

\item[--] for any $\q'' \in \Q^\sigma$, if $\q''\models \q$ and $\q''\not\equiv \q$, then there is $\q'\in \frs$ such that $\q''\models \q'$.
\end{itemize}
A set $\frw \subseteq \Q^\sigma$ is called a \emph{weakening frontier} for $\q$ in $\Q^\sigma$ if
\begin{itemize}
\item[--] for any $\q'\in \frw$, we have $\q\models \q'$ and $\q'\not\equiv \q$;

\item[--] for any $\q'' \in \Q^\sigma$, if $\q\models \q''$ and $\q''\not\equiv \q$, then there is $\q'\in \frw$ such that $\q'\models \q''$.
\end{itemize}
Trivial strengthening and weakening frontiers for $\q$ comprise all queries in $\Q^\sigma$ that are properly stronger and, respectively, weaker than $\q$.
Our concern, however, is finding \emph{small} frontiers (when they exist), as these would reduce the most specific and general fitting verification problems to fitting verification. 
Let $E$ be an example set, $\sigma=\sig(E)$, $\q\in\sepa(E,\Q)$, and let $\frs$ and $\frw$ be a strengthening
and a weakening frontier for $\q$ in $\Q^\sigma$, respectively. Then
\begin{description}
\item[(s-frontier)] $\q\in\sepms(E,\Q)$ iff $\q'\notin\sepa(E,\Q)$ for all $\q'\in \frs$;
\item[(w-frontier)] $\q\in\sepmg(E,\Q)$ iff $\q'\notin\sepa(E,\Q)$ for all $\q'\in \frw$.
\end{description}
Indeed, ($\Rightarrow$) holds because every $\q'\in \frs$ is strictly stronger than $\q$
(and every $\q'\in \frw$ strictly weaker), so $\q'\in\sepa(E,\Q)$ would contradict the
extremality of $\q$. For ($\Leftarrow$), suppose $\q$ is not most specific, so there is
$\q''\in\sepa(E,\Q)$ with $\q''\models\q$ and $\q\not\models\q''$. Then $\q''\in\Q^\sigma$, so there
is $\q'\in \frs$ with $\q''\models\q'\models\q$. This $\q'$ fits $E$ as it holds in every positive
example because $\q''\models\q'$, and in no negative example because $\q'\models\q$. The case of weakening frontiers is symmetric.

It follows, in particular, that if $\frs$ or $\frw$ can be computed in logspace (or polynomial time), then most specific or, respectively, general fitting verification is decidable in \LogSpace{} (or $\PTime$). Note that without restricting queries in $\Q$ to a finite signature $\sigma$ we would obtain infinite strengthening frontiers, which are useless for our purposes.

In the remainder of this section, we investigate the complexity of computing frontiers for our classes of queries.

Given a $\q=\rho_0 \op_1 \rho_1 \dots  \op_n \rho_n \in \sQpnd$ in normal form, call $[a,b]\subseteq[1,n]$ a \emph{block} of $\q$ if $\rho_a=\dots=\rho_{b-1}=\top$, $\rho_b\ne\top$, and $a=1$ or $\rho_{a-1}\ne\top$. Every index in $[1,n]$ lies in exactly one block, and by the normal form, 
$\op_a = \dots = \op_b$, for every block $[a,b]$. 
For example, in $\q = A\,\Diamond^{2}B\,\nxt^{2}C\,\Diamond D$, we have $\rho_0=A$, $\rho_1=\top$, $\rho_2=B$, $\rho_3=\top$, $\rho_4=C$, $\rho_5=D$,  
so the blocks of $\q$ are $[1,2]$, $[3,4]$ and $[5,5]$.

\begin{theorem}\label{thm:firstfrontier}
Let $\sigma$ be a signature and let $\q=\rho_0 \op_1\rho_1\dots \op_n \rho_n\in\sQpnd$ be in normal form. 
A strengthening frontier for $\q$ in $\sQpnd$ is the set $\fr$ of all queries obtained by a single 
application of one of the following operations to $\q$\textup{;} it can be computed in logspace\textup{:}
\begin{enumerate}
\item extend some $\rho_i$, $i\in[0,n]$, by some $A\in\sigma\setminus\rho_i$\textup{;}

\item for some $i\in[1,n]$ with $\op_i=\Diamond$, replace $\Diamond\,\rho_i$ by $\Diamond^2\rho_i$\textup{;}
           
\item for some block $[a,b]$ with $\op_a=\dots=\op_b=\Diamond$, replace all of $\op_a,\dots,\op_b$ by $\nxt$\textup{;}

\item add $\op_{n+1}\rho_{n+1}$ at the end of $\q$, where $\op_{n+1}=\Diamond$ and $\rho_{n+1}=\{A\}$, for some $A\in\sigma$.
\end{enumerate}
If $\q\in\sQpd$, a strengthening frontier for $\q$ in $\sQpd$ is obtained using operations 1, 2 and 4.
\end{theorem}

\begin{proof}
Every query in $\fr$ is clearly in normal form, $\fr \subseteq\sQpnd$, and $\fr \subseteq\sQpd$ for operations 1, 2, 4 if $\q\in\sQpd$.
Every $\q'\in \fr$ satisfies $\q'\models\q$ and $\q'\not\equiv\q$. Indeed, for operations~1, 3, 4, the identity is a containment witness for $\q'$ and $\q$. For operation~2, take $h(j)=j$ for $j<i$ and $h(j)=j+1$ for $j\ge i$. 
As $\q'\ne\q$ are both in normal form, $\q'\not\equiv\q$.

Suppose $\q''=\rho''_0 \op''_1\rho''_1\dots \op''_m\rho''_m\in\sQpnd$ with $\q''\models\q$ and $\q''\not\equiv\q$. By Lemma~\ref{lem:containment}, there is a containment witness
$h\colon[0,n]\to[0,m]$. We find $\q'\in \fr$ with $\q''\models\q'$.
If $h$ is surjective, then $m=n$ and $h$ is the identity, so $\rho_i\subseteq\rho''_i$ and
$\op_i=\nxt$ implies $\op''_i=\nxt$.
If $\rho_i\subsetneq\rho''_i$, for some $i$, pick $A\in\rho''_i\setminus\rho_i$ and apply operation~1. 
      The identity witnesses $\q''\models\q'$.
Otherwise, $\rho_i=\rho''_i$ for all $i$. As $\q\not\equiv\q''$ and both are in normal form, $\q\ne\q''$,
      so $\op_i=\Diamond$ and $\op''_i=\nxt$, for some $i$.  Let $[a,b]$ be the block of $\q$ containing $i$, so 
      $\op_a=\dots=\op_b=\Diamond$. For $a\le k<b$, we have $\rho''_k=\rho_k=\top$ and $0<k<n$, so
      $\op''_k=\op''_{k+1}$ by normal form. Hence $\op''_a=\dots=\op''_b=\nxt$, and applying operation~3 to
      $[a,b]$ gives $\q'$ with $\q''\models\q'$.

If $h$ is not surjective, then either $h(i+1)-h(i)\ge2$ for some $i<n$, or $h(n)<m$. 
In the former case, $\op_{i+1}=\Diamond$ (otherwise $h(i+1)=h(i)+1$). Apply operation~2
      at $i+1$ and let $h'(j)=h(j)$ for $j\le i$, $h'(i+1)=h(i)+1$, and $h'(j+1)=h(j)$ for $j>i$.
      This monotone map is a witness for $\q''\models\q'$. If $h(n)<m$, then $m>0$, so $\rho''_m\ne\top$ by normal form. Pick $A\in\rho''_m$ and apply operation~4.
      Then $h'(j)=h(j)$ for $j\le n$ and $h'(n+1)=m$ is a witness for $\q''\models\q'$. 

Clearly, $|\fr|\le(n+1)|\sigma|+n+n+|\sigma|$. Each query of $\fr$ differs
from $\q$ in one local place, and the block boundaries can be found by scanning $\q$ with a constant
number of pointers. So $\fr$ is enumerable by a logspace transducer.
\end{proof}

\begin{example}\label{ex:frontier}\em 
Let $\sigma=\{A\}$ and $\q=\Diamond\top\Diamond A$ with $n=2$,
$\rho_0=\rho_1=\top$, $\rho_2=A$ and $\op_1=\op_2=\Diamond$, so $[1,2]$ is the only block of $\q$.
Operations~1--4 give the following five queries that comprise a strengthening frontier for $\q$ in $\sQpnd$:
\begin{itemize}
\item[1.] $A\land\Diamond^2A$ \ and \ $\Diamond(A\land\Diamond A)$ (extending $\rho_0$ and $\rho_1$);
\item[2.] $\Diamond^3A$ (inserting $\Diamond\top$ at $i=1$ or at $i=2$ gives the same query);
\item[3.] $\nxt^2A$ (replacing both operators of the block $[1,2]$ by $\nxt$);
\item[4.] $\Diamond^2(A\land\Diamond A)$ (appending $\Diamond A$).
\end{itemize}
Note that replacing just one operator of the block does not work: $\nxt\Diamond A\equiv\Diamond\nxt A\equiv\Diamond^2A$ by~\eqref{equiv1},
so the result is not strictly stronger than $\q$. Operation~3 is therefore applied to the whole block.
Note also that the constructed frontier is not minimal: $\Diamond^2(A\land\Diamond A)\models\Diamond(A\land\Diamond A)$, so the last query could be dropped.
\end{example}

In contrast, our next example shows that interval queries may only have infinite-size strengthening frontiers in $\Qint^{\sigma}$, which is a subclass of $\sQpnd$.

\begin{example}\em
Consider the query $\q=\Diamond A$ in $\Qint^{\sigma}$ with $\sigma=\{A\}$. Clearly, each interval query $\q_n = \Diamond (A \wedge \nxt^{n}A)$, for any $n > 0$, is properly stronger than $\q$. Moreover, for any $\q' \in \Qint^{\sigma}$, if $\q_n \models \q' \models \q$, then either $\q' \equiv \q_n$ or $\q' \equiv \q$. It follows that all $\q_n$ with  $n > 0$ belong to every strengthening frontier for $\q$ in $\Qint^{\sigma}$. Observe that $\{A\land\Diamond A,\ \nxt A,\ \Diamond^2A\}$ is a  strengthening frontier for $\q$ in $\sQpnd$ (Theorem~\ref{thm:firstfrontier} also gives $\Diamond (A \land \Diamond A)$, which entails $\Diamond^2 A$ and is redundant). 
\end{example}

Thus, strengthening frontiers for queries in $\Qint^{\sigma}$ seem to be useless for deciding the most specific fitting verification problem. Observe, however, that in criterion {\bf (s-frontier)} for $\q \in \sepms(E,\mathcal{Q})$, we only need to check if $\q' \notin \sepa(E,\Q)$ for those $\q' \in \frs$ whose temporal depth does not exceed $N_E = \min \{\max \D \mid \D \in E^+\}$ because if $\dep(\q') > N_E$, then not all $\D \in E^+$ are positive examples for $\q'$, which implies $\q' \notin \sepa(E,\Q)$. The same, of course, is true of criterion {\bf (w-frontier)}.  We formalise this observation using the following definition and lemma.

Let $N\geq \dep(\q)$ be given in unary. We call a set $\fr \subseteq \Q^\sigma$ an \emph{$N$-bounded weakening\,/\,strengthen\-ing frontier} for $\q$ in $\Q^\sigma$ if $\fr$ is a weakening\,/\,strengthen\-ing frontier for $\q$ in the class $\{\q'\in \Q^\sigma \mid \dep(\q')\leq N\}$.

\begin{lemma}\label{lem:cons}
If an $N$-bounded strengthening\,/\,weakening frontier for $\q$ in $\Q^\sigma$ is logspace computable in $|\q|$ and $N \in \mathbb N$ \textup{(}coded in unary\textup{)}, then the most specific\,/\,general fitting verification problem for $\Q$ is in \LogSpace.
\end{lemma}

We now modify Theorem~\ref{thm:firstfrontier} to construct in logspace an $N$-bounded strengthening frontier for any $\q$ in $\Qint^{\sigma}$.

\begin{theorem}\label{thm:ninterval}
Let $\sigma$ be a signature, $\q = \Diamond \rho_1 \nxt \rho_2 \dots  \nxt \rho_n \in \Qint^{\sigma}$, and let $N \ge \dep(\q)$ be coded in unary.
An $N$-bounded strengthening frontier for $\q$ in $\Qint^{\sigma}$ can be computed in logspace by a single application of one of the following operations to $\q$\textup{:}
\begin{enumerate}
\item extend some $\rho_{i}$ in $\q$ by some $A\in\sigma\setminus
  \rho_{i}$\textup{;}

\item replace $\q$ by $\Diamond (A \land \nxt^m \rho_1 \nxt \rho_2 \dots  \nxt \rho_n)$, where $A \in \sigma$, $m \ge 1$, $n + m \le N$\textup{;}

\item replace $\rho_n$ in $\q$ by $\rho_n \land \nxt^m A$, where $A \in \sigma$, $m \ge 1$, $n + m \le N$.
\end{enumerate}
\end{theorem}
\begin{proof}
Let $\fr$ be the set of all queries constructed as specified above. By Lemma~\ref{lem:containment}, we have $\q'\models \q$ and $\q\not\equiv \q'$ for all $\q'\in \fr$. Let $\q'\models \q$ and $\q\not\equiv \q'$, for some $\q'\in \Qint^{\sigma}$ with $\dep(\q') = k \leq N$.
Take a containment witness $h \colon [1,n] \rightarrow [1,k]$ for $\q'= \Diamond \rho_{1}' \nxt \rho_2' \dots \nxt  \rho_k'$ in normal form and $\q$. If $h$ is surjective, then $n=k$ and $h(i)=i$ for all $i\in [1,n]$. Therefore, $\rho_{i}\subseteq \rho_{i}'$ for all  $i\in [1,n]$ with $\rho_{i}\subsetneq \rho_{i}'$ for some $i\in [1,n]$ because $\q\not\equiv \q'$. Then operation 1 gives us $\q''\in \fr$ such that $\q'\models \q''$.
Suppose $h$ is not surjective. If $h(1) = 1$, then $h(i) = i$, for all $i \in [1,n]$. As $\rho_k' \ne \top$, we obtain some $\q''\in \fr$ with $\q'\models \q''$ by operation 3. And if $h(1) > 1$, we take $m = h(1)-1$, $A \in \rho'_1$, and obtain such a $\q''$ by operation 2.
\end{proof}

Polynomial-size weakening frontiers for queries in $\sQpnd$ can be constructed in logspace by reversing operations 1--3 in  Theorem~\ref{thm:firstfrontier}:

\begin{theorem}\label{thm:secondfrontier}
Let $\sigma$ be a signature and $\q = \rho_0 \op_1 \rho_1 \dots  \op_n \rho_n \in \sQpnd$. A weakening frontier for $\q$ in $\sQpnd$ can be computed in logspace by a single application of one of the following operations to $\q$ and then normalising the result\textup{:}
\begin{enumerate}
\item drop some atom from some $\rho_{i}$\textup{;}

\item replace some $\Diamond(\top \wedge \Diamond \q_{i})$ in $\q$ by $\Diamond \q_{i}$, where $\q_i = \rho_i \land \op_{i+1}(\rho_{i+1} \land \dots \land \op_n \rho_n)$, for $i \in [2,n]$\textup{;}

\item replace some $\op_{i}=\nxt$ by $\Diamond$.
\end{enumerate}
If $\q \in \sQpd$, a weakening frontier for $\q$ in $\sQpd$ can be computed in logspace using operations 1 and 2.
\end{theorem}
\begin{proof}
Let $\fr$ be the set of queries obtained by a single application of one of operations 1--3 to $\q$. It is easy to see using Lemma~\ref{lem:containment} that $\q\models \q'$ and $\q\not\equiv \q'$ for all $\q'\in \mathcal{F}$.
Suppose now that $\q\models \q'$ and $\q\not\equiv \q'$, for some $\q'\in \sQpnd$. We show that there is a query $\q''\in \mathcal{F}$ with $\q''\models \q'$. Let
\(\q'= \rho_{0}' \op_{1}' \rho_{1}' \dots \op_{m}' \rho_{m}'\)
and let $g\colon[0,m] \rightarrow [0,n]$ be a containment witness for $\q$ and $\q'$. If $g$ is surjective, then $n=m$ and $g(i)=i$ for all $i\in [0,m]$. Hence $\rho_{i}'\subseteq \rho_{i}$ for all $i\in [0,m]$. Since $\q\not\equiv \q'$, we have either $\op_{i}=\nxt$ and $\op_{i}'=\Diamond$, for some $i\in [1,m]$, or $\rho_{i}'\subsetneq \rho_{i}$, for some $i\in [0,m]$. In the former case, $\q''\models \q'$ for a $\q''\in \mathcal{F}$ obtained by operation~3 and, in the latter case, $\q''\models \q'$ for a $\q''\in \mathcal{F}$ obtained by operation~1.
	
If $g$ is not onto $[0,n]$, take some $j\in[1,n]$ that is not in the range of $g$.
If $\rho_j\ne\top$ (this includes $j=n$), drop an atom from $\rho_j$ (operation~1).
Otherwise $0<j<n$, $\rho_j=\top$ and $\op_j=\op_{j+1}$ by  normal form.
If both are $\Diamond$, apply operation~2 to $\Diamond(\top\land\Diamond\q_{j+1})$;
if both are $\nxt$, apply operation~3 to $\op_j$.
In each case $\q''\models\q'$ because $\rho_j$ and $\op_j$ are not used by $g$, so $g$
(re-indexed past $j$ for operation~2) is still a containment witness for $\q''$ and $\q'$.
\end{proof}

\begin{example}\label{ex:ufq}\em
For $\sigma= \{A, B\}$ and $\q = \Diamond (A \land \nxt B)$, operations 1-3 from Theorem~\ref{thm:secondfrontier} give the following weakening frontier for $\q$ in $\sQpnd$: 
$\Diamond (\top \land \Diamond B)$, $\Diamond A$, $\Diamond(A \land \Diamond B)$.
Note that the computed weakening frontier can be made smaller by omitting $\Diamond A$, which is weaker than $\Diamond(A \land \Diamond B)$.
\end{example}

Unlike strengthening frontiers, weakening ones for queries in $ \Qint^{\sigma}$ can also be constructed in logspace using operation 1 from Theorem~\ref{thm:secondfrontier}:

\begin{theorem}\label{thm:appendixintsecondfrontier}
Let $\sigma$ be a signature and $\q=\Diamond\rho_1\nxt\rho_2\dots\nxt\rho_n\in\Qint^{\sigma}$
\textup{(}so $\rho_1\ne\top\ne\rho_n$\textup{)}. Let $\fr$ be the set of all queries obtained from $\q$ by dropping one atom
$A$ from some $\rho_i$, $i\in[1,n]$, and then normalising as follows\textup{:}
\begin{itemize}
\item[--] if $n=1$ and $\rho_1=\{A\}$, nothing is added to $\fr$ \textup{(}as $\top \notin \Qint^\sigma$\textup{)}\textup{;}

\item[--] if $n>1$, $i=1$ and $\rho_1=\{A\}$, delete $\rho_1,\dots,\rho_{j-1}$, where $j>1$ is minimal with $\rho_j\ne\top$\textup{;}

\item[--] if $n>1$, $i=n$ and $\rho_n=\{A\}$, delete $\rho_{k+1},\dots,\rho_n$, where $k<n$ is maximal with $\rho_k\ne\top$.
\end{itemize}
Then $\fr$ is a weakening frontier for $\q$ in $\Qint^{\sigma}$ and can be computed in logspace. 
\end{theorem}

\begin{proof}
For $n>1$, $j$ and $k$ exist because $\rho_n\ne\top$ and $\rho_1\ne\top$, respectively, and both cases cannot
occur at once. Every $\q'\in \fr$ satisfies $\q\models\q'$ and $\q\not\equiv\q'$. Indeed, a containment witness $g\colon[1,m]\to[1,n]$ for $\q$ and $\q'$ is $g(i)=i$ (if no conjunct is deleted),
$g(i)=i+j-1$ (if the initial conjuncts are deleted), or $g(i)=i$ for $i\le k$ (if the final ones are deleted),
as the deleted conjuncts are $\top$. As $\q'\ne\q$ are both in normal form,
$\q\not\equiv\q'$.

Let $\q''=\Diamond\rho''_1\nxt\rho''_2\dots\nxt\rho''_m\in\Qint^{\sigma}$ with $\q\models\q''$ and $\q\not\equiv\q''$, and let
$g\colon[1,m]\to[1,n]$ be a containment witness for $\q$ and $\q''$. Since $\op''_2=\dots=\op''_m=\nxt$, we have
$g(i)=g(1)+i-1$ for all $i$, and $\rho''_i\subseteq\rho_{g(i)}$. Also $\rho''_1\ne\top\ne\rho''_m$.
We find $\q'\in \fr$ with $\q'\models\q''$. 
If $g$ is surjective, then $m=n$ and $g(i)=i$. As $\q\not\equiv\q''$ and both are in normal form,
$\rho''_i\subsetneq\rho_i$ for some $i$; pick $A\in\rho_i\setminus\rho''_i$. For $i\in\{1,n\}$, $\rho''_i\ne\top$
forces $|\rho_i|\ge2$, so dropping $A$ requires no normalisation (also for $n=1$). Let $\q'$ be the result;
the identity witnesses $\q'\models\q''$.
If $g$ is not surjective, then $n>1$ and either $g(1)>1$ or $g(m)<n$. In the former case, if $|\rho_1|\ge2$, drop an atom from $\rho_1$ ($g$ never uses position~1, so it still witnesses
      $\q'\models\q''$); if $\rho_1=\{A\}$, let $\q'$ be obtained by dropping $A$ and deleting $\rho_1,\dots,\rho_{j-1}$. 
      Since $\rho_{g(1)}\supseteq\rho''_1\ne\top$ and $g(1)>1$, we have $g(1)\ge j$, so $g'(i)=g(i)-j+1$ is a
      witness for $\q'$ and $\q''$.
In the latter case, if $|\rho_n|\ge2$, drop an atom from $\rho_n$ ($g$ never uses position~$n$, so it still
      witnesses $\q'\models\q''$); if $\rho_n=\{A\}$, drop $A$ and delete $\rho_{k+1},\dots,\rho_n$. As
      $\rho_{g(m)}\supseteq\rho''_m\ne\top$ and $g(m)<n$, we have $g(m)\le k$, so $g$ is a witness for $\q'$ and $\q''$.

Clearly, $|\fr|\le\sum_i|\rho_i|$. Each $\q'$ is obtained by deleting one atom and, possibly,
a maximal run of $\top$-conjuncts at one end, which a logspace transducer finds by scanning $\q$ with a constant number of pointers.
\end{proof}

\begin{example}\em
For $\sigma= \{A, B\}$ and $\q = \Diamond (A \land \nxt B)$, Theorem~\ref{thm:appendixintsecondfrontier} gives $\{\Diamond B, \Diamond A\}$ as a weakening frontier for $\q$ in $\Qint^{\sigma}$.
For $\sigma= \{A\}$ and $\q = \Diamond A$, the weakening frontier in $\Qint^{\sigma}$ is empty.
\end{example}

We are now in a position to establish the complexity bounds for the decision and counting problems from   Section~\ref{sec:example}.


\section{Most Specific/General and Shortest/Longest Fitting  Verification}
\label{sec:complexity}

We begin with verification and prove the complexity bounds collected in Table~\ref{T:verification}.
The tractability results in the table are based on Lemma~\ref{lem:cons}, according to which logspace computable $N$-bounded strengthening and weakening frontiers imply logspace verification of most specific and general fitting queries. So, as an immediate consequence of Theorems~\ref{thm:firstfrontier}, \ref{thm:secondfrontier},  \ref{thm:ninterval} and \ref{thm:appendixintsecondfrontier} we obtain:

\begin{theorem}\label{cor:most}
Most specific\,/\,general fitting verification is in \LogSpace{} for the query classes $\Qpd$, $\Qpnd$, and $\Qint$.
\end{theorem}

Checking whether most specific\,/\,general fitting queries are  unique turns out to be harder:

\begin{theorem}\label{thm:uniqueveri}
Unique most specific\,/\,general fitting verification for $\Qpnd$, $\Qpd$, $\Qint$ is \coNP-complete.
\end{theorem}
\begin{proof}
First, we show an \NP{} upper bound for the complement of the problem in question. As $\sepa(E,\Q)$ is finite, $\q$ is the unique most specific (respectively, general) fitting query for $E$ in $\Q$ iff $\q$ fits $E$ and $\q \models \q'$ ($\q' \models \q$), for every $\q' \in \sepa(E,\Q)$. So, given $\q$ and $E$, we check whether $\q$ does not fit $E$ (which can be done in \LogSpace{}) or there exists a fitting query $\q'$ for $E$ such that $\q \not\models \q'$ ($\q' \not\models \q$) (which can be done in \NP{} by guessing $\q'$ of polynomial size and then doing the checks in \LogSpace{} using Theorems~\ref{thm:containment} and~\ref{thm:queryanswering}).
	
To establish the matching \NP{} lower bound for the complement of our problem, we use the well-known fact that, given a satisfiable propositional formula $\varphi$ and a satisfying assignment $\mathfrak a$, it is \NP{}-complete to decide whether there is a satisfying assignment for $\varphi$ different from $\mathfrak a$.
Let $\varphi=\psi_1\wedge \dots \wedge \psi_k$ be a Boolean formula in CNF  over variables $x_1,\dots,x_n$, $n \ge 2$, with no variable occurring both positively and negatively in any clause $\psi_i$. Let $\mathfrak a_{0}$ be an assignment satisfying $\varphi$.  Using the atoms $A_1,\bar A_1,\dots,A_n,\bar A_n$, we define positive examples $E^+=\{\D_0,\D_0',\D_1,\dots,\D_n\}$ by taking
\begin{multline*}
\D_0=\{A_i(1),\bar A_i(1)\mid 1\leq i\leq n\}, \quad
\D_0'=\{A_i(2),\bar A_i(2)\mid 1\leq i\leq n\}, \\
\D_i = \{A_i(1), \bar A_i(2)\} \cup \{ A_j(1), \bar A_j(1), A_j(2), \bar A_j(2) \mid j\neq i\}, \ \ i = 1,\dots,n ,
\end{multline*}
as illustrated in the picture below for $n=2$:
\\
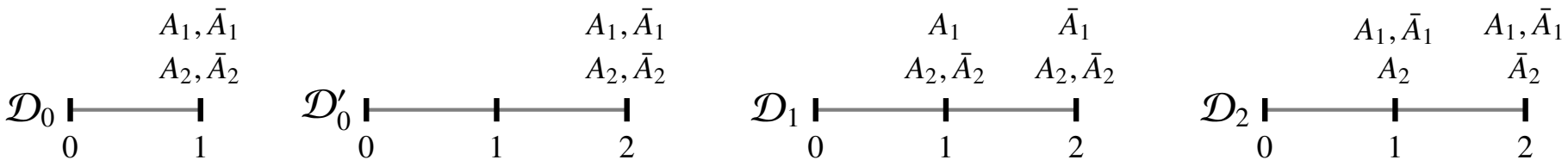
\centerline{
\begin{tikzpicture}[nd/.style={draw,thick,circle,inner sep=0pt,minimum size=1.5mm,fill=white}]
\draw[thick,gray,-] (0,0) -- (1,0);
\slin{0,0}{}{\scriptsize$0$};
\slin{1,0}{\scriptsize\stackanchor{$A_1,\bar A_1$}{$A_2,\bar A_2$}}{\scriptsize$1$};
\node at (-0.3,0) (n0) {\small$\D_0$};
\end{tikzpicture}
\ \
\begin{tikzpicture}[nd/.style={draw,thick,circle,inner sep=0pt,minimum size=1.5mm,fill=white}]
\draw[thick,gray,-] (0,0) -- (2,0);
\slin{0,0}{}{\scriptsize$0$};
\slin{1,0}{}{\scriptsize$1$};
\slin{2,0}{\scriptsize\stackanchor{$A_1,\bar A_1$}{$A_2,\bar A_2$}}{\scriptsize$2$};
\node at (-0.3,0) (n0) {\small$\D'_0$};
\end{tikzpicture}
\quad
\begin{tikzpicture}[nd/.style={draw,thick,circle,inner sep=0pt,minimum size=1.5mm,fill=white}]
\draw[thick,gray,-] (0,0) -- (2,0);
\slin{0,0}{}{\scriptsize$0$};
\slin{1,0}{\scriptsize\stackanchor{$A_1$}{$A_2,\bar A_2$}}{\scriptsize$1$};
\slin{2,0}{\scriptsize\stackanchor{$\bar A_1$}{$A_2,\bar A_2$}}{\scriptsize$2$};
\node at (-0.3,0) (n0) {\small$\D_1$};
\end{tikzpicture}
\quad
\begin{tikzpicture}[nd/.style={draw,thick,circle,inner sep=0pt,minimum size=1.5mm,fill=white}]
\draw[thick,gray,-] (0,0) -- (2,0);
\slin{0,0}{}{\scriptsize$0$};
\slin{1,0}{\scriptsize\stackanchor{$A_1,\bar A_1$}{$A_2$}}{\scriptsize$1$};
\slin{2,0}{\scriptsize\stackanchor{$A_1,\bar A_1$}{$\bar A_2$}}{\scriptsize$2$};
\node at (-0.3,0) (n0) {\small$\D_2$};
\end{tikzpicture}
}\\
We next define $E^-=\{\D_1^1,\dots,\D_k^1,\D^2_1,\dots,\D^2_n\}$ by taking
\begin{align*}
& \D_i^1 = \{\bar A_j(1) \mid \text{$x_j$ does not occur negatively in $\psi_i$} \} \cup \{A_j(1) \mid \text{$x_j$ does not occur positively in $\psi_i$} \}, \ 1\leq i\leq k;\\
& \D_i^2 = \{A_j(1),\bar A_j(1) \mid j\neq i\}, \ 1\leq i\leq n.
\end{align*}
For $\varphi = (x_1 \lor \neg x_2) \land (\neg x_1 \lor \neg x_2)$, the negative examples in $E^-$ are shown below:
\\
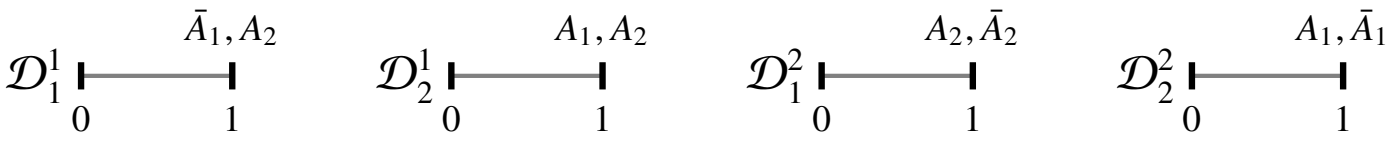
\centerline{
\begin{tikzpicture}[nd/.style={draw,thick,circle,inner sep=0pt,minimum size=1.5mm,fill=white}]
\draw[thick,gray,-] (0,0) -- (1,0);
\slin{0,0}{}{\scriptsize$0$};
\slin{1,0}{\scriptsize$\bar A_1,A_2$}{\scriptsize$1$};
\node at (-0.3,0) (n0) {\small$\D_1^1$};
\end{tikzpicture}
\quad
\begin{tikzpicture}[nd/.style={draw,thick,circle,inner sep=0pt,minimum size=1.5mm,fill=white}]
\draw[thick,gray,-] (0,0) -- (1,0);
\slin{0,0}{}{\scriptsize$0$};
\slin{1,0}{\scriptsize$A_1,A_2$}{\scriptsize$1$};
\node at (-0.3,0) (n0) {\small$\D_2^1$};
\end{tikzpicture}
\quad
\begin{tikzpicture}[nd/.style={draw,thick,circle,inner sep=0pt,minimum size=1.5mm,fill=white}]
\draw[thick,gray,-] (0,0) -- (1,0);
\slin{0,0}{}{\scriptsize$0$};
\slin{1,0}{\scriptsize $A_2,\bar A_2$}{\scriptsize$1$};
\node at (-0.3,0) (n0) {\small$\D^2_1$};
\end{tikzpicture}
\quad
\begin{tikzpicture}[nd/.style={draw,thick,circle,inner sep=0pt,minimum size=1.5mm,fill=white}]
\draw[thick,gray,-] (0,0) -- (1,0);
\slin{0,0}{}{\scriptsize$0$};
\slin{1,0}{\scriptsize $A_1,\bar A_1$}{\scriptsize$1$};
\node at (-0.3,0) (n0) {\small$\D^2_2$};
\end{tikzpicture}
}\\
Let $E_\varphi = (E^+,E^-)$. Given an assignment $\mathfrak a$, denote by $\rho_\mathfrak a$ the set that contains $A_i$ if $\mathfrak a(x_i)=1$ and $\bar A_i$, otherwise.
It is straightforward to see that the query $\Diamond \rho_\mathfrak a$ fits $E_\varphi$, for every assignment $\mathfrak a$ satisfying $\varphi$.

Conversely, we show that if $\q\in\Qpnd$ fits $E_\varphi$, then $\q\equiv\Diamond\rho_\mathfrak a$, for some $\mathfrak a$ satisfying $\varphi$. Since $\max \D_0 = 1$ and $\q$ fits $E_\varphi$, the temporal depth of \q is at most 1, and so
$\q = \op \rho$, for some $\rho\subseteq \{A_1,\bar A_1, \dots,A_n,\bar A_n\}$ and $\op\in\{\Diamond,\nxt\}$. Since~$\D_0'$ is a positive example, $\op$ cannot be $\nxt$. Hence  $\q = \Diamond\rho$. By the construction of the positive examples $\D_i$, $1\leq i\leq n$, at most one of $A_i,\bar A_i$ is contained in $\rho$, for every $i$. Since the $\D^2_i$ are negative examples, at least one of $A_i,\bar A_i$ is contained in $\rho$. Thus, there is an assignment $\mathfrak a$ such that $\rho=\rho_\mathfrak a$. It remains to show that $\mathfrak a$ satisfies $\varphi$. Let $\psi_i$ be a clause of $\varphi$ and $\mathfrak a\not\models\psi_i$. Then $\mathfrak a(x_j)=1$ (and hence $A_j\in \rho$) if $x_j$ occurs negatively in $\psi_i$ and $\mathfrak a(x_j)=0$ (and so $\bar A_j\in \rho$) if $x_j$ occurs positively. It is now readily checked that $\Dmc_i^1,0\models \Diamond\rho$, which is a contradiction.
	
Observe that the queries $\Diamond\rho_{\mathfrak a}$ are pairwise incomparable with respect to containment. It follows that $\Diamond\rho_{\mathfrak a_0}$ is not a unique most specific\,/\,general fitting query for $E_\varphi$ in $\Qpnd$ (equivalently, $\Qpd$ or $\Qint$) iff there is an assignment  satisfying $\varphi$ and different from $\mathfrak a_0$.
\end{proof}

A similar result holds for shortest/longest fitting query  verification:

\begin{theorem}\label{thm:vercount}
Shortest and longest fitting verification for $\Qpd$, $\Qpnd$, and $\Qint$ is \coNP-complete.
\end{theorem}
\begin{proof}
The proof of the upper bound is similar to that in  Theorem~\ref{thm:uniqueveri}: check in \LogSpace{} that the given $\q$ fits the given $E$, then check in \coNP{} that no fitting $\q' \not \equiv \q$ is strictly shorter/longer than $\q$.

To establish the lower bound, we require the following:

\begin{lemma}\label{th:disj-sep}
Let $\Q\in\{\Qpd,\Qpnd,\Qint\}$. Suppose example sets $E_{1}=(E_{1}^{+},E_{1}^{-})$ and $E_{2}=(E_{2}^{+},E_{2}^{-})$ are such that all queries in $\sepa(E_{1},\Q)$ and $\sepa(E_{2},\Q)$ start with $\Diamond$, no atom of $\sig(E_1)$ occurs in $E_{2}^{-}$, and no atom of $\sig(E_2)$ occurs in $E_{1}^{-}$.
Construct a new example set $E = (E^+, E^-)$ by taking $E^{+} = \{\D_{1}\D_{2}, \D_{2}\D_{1} \mid \D_{1}\in E_{1}^{+}, \D_{2}\in E_{2}^{+}\}$ and $E^{-} = E_{1}^{-} \cup E_{2}^{-}$. Then $\sepa(E,\Q)= \sepa(E_{1},\Q) \cup \sepa(E_{2},\Q)$.
\end{lemma}
\begin{proof}
We have $\sepa(E,\Q)\supseteq \sepa(E_{1},\Q) \cup \sepa(E_{2},\Q)$ because queries in $\sepa(E_{1},\Q)$ and $\sepa(E_{2},\Q)$ start with $\Diamond$. To show the converse inclusion, it suffices to observe that, by the definition of $E^{+}$, every query in $\sepa(E,\Q)$ uses either only symbols from $E_{1}$ or only symbols from $E_{2}$.
\end{proof}

Returning to the proof of \coNP-hardness, consider first $\Qint$. For shortest fitting queries, we give a proof by reduction from the complement of SAT. 
Let $\varphi=\psi_1\wedge\dots\wedge \psi_k$ be a CNF with clauses $\psi_i$ over variables $x_1,\dots,x_{n}$, $n > 1$. 
Let $E_\varphi$ be the example set defined in the proof of Theorem~\ref{thm:intervalNP}. 
Let $E_2 = (E_{2}^{+}, E_{2}^{-})$, where $E_2^+$ contains a single data instance $\emptyset \{B\}^{n+1}$ and $E_2^-$ contains a single data instance $\emptyset \{B\}^{n}$, for $B$ not occurring in $E_\varphi$. 
Consider $E$ constructed from $E_\varphi$ and $E_2$ as in Lemma~\ref{th:disj-sep}. 
We claim that $\q = \Diamond B \nxt B \nxt B \dots \nxt B \in \Qint$ with $\dep(\q) = n+1$ is a shortest fitting query for $E$ iff $E_\varphi$ does not have a fitting query in $\Qint$ iff $\varphi$ is not satisfiable.
Indeed, notice that $\sepa(E_2,\Qint)$ only contains queries $\Diamond \q'$ with $\dep(\Diamond \q') = n+1$.
At the same time, by Lemma~\ref{lem:basic-reduction2}, $\sepa(E_\varphi,\Qint)$ only contains queries $\Diamond \q'$ with $\dep(\Diamond \q') = n$, and $\sepa(E_\varphi,\Qint) \neq \emptyset$ iff $\varphi$ is satisfiable. 
The claim now follows from these observations and Lemma~\ref{th:disj-sep}.

The proof for longest fitting verification is also by reduction from non-satisfiability of $\varphi$. Take $E_\varphi$ as before, $E_2 = (E_{2}^{+}, E_{2}^{-})$, where $E_2^+$ contains a single data instance $\emptyset \{B\}$ and $E_2^-$ a single data instance $\{Z\}$, for a fresh atom $Z$, and construct $E$  as in Lemma~\ref{th:disj-sep}. 
We claim that $\q = \Diamond B \in \Qint$ with $\dep(\q) = 1$ is a longest fitting query for $E$ iff $E_\varphi$ has no fitting query in $\Qint$ iff $\varphi$ is not satisfiable. 
Indeed, by Lemma~\ref{lem:basic-reduction2}, $\sepa(E_\varphi,\Qint)$ only contains queries $\q'$ with $\dep(\q') > 1$ (recall that $n > 1$).

It remains to consider $\Q \in \{\Qpd,\Qpnd\}$.
For shortest fitting queries, we provide a proof by reduction from non-satisfiability of $\varphi$.
Let $E_\varphi$ be the example set defined in the proof of Theorem~\ref{thm:uniqueveri} and let $E_2 = (E_{2}^{+}, E_{2}^{-})$, where $E_2^+ = \{\emptyset \{B\} \{B\}, \emptyset^3 \{B\} \{B\}\}$ and $E_2^- = \{\emptyset \{B\}\}$.
We claim that $\q = \Diamond (B \land \Diamond B) \in \Q$ with $\dep(\q) = 2$ is a shortest fitting query for $E$ iff $E_\varphi$ has no fitting queries in $\Q$ iff $\varphi$ is not satisfiable. 
Indeed, $\sepa(E_\varphi,\Q)$ only contains queries $\Diamond \q'$ with $\dep(\Diamond \q') = 1$, and $\sepa(E_\varphi,\Q) \neq \emptyset$ iff $\varphi$ is satisfiable (see the proof of Theorem~\ref{thm:uniqueveri}). 
Finally, we show the lower bound for longest fitting $\Q$ queries by reduction from non-satisfiability of $\varphi$. 
First, we modify $E_\varphi$ above by inserting $\{C\}$, for a fresh atom $C$, at time $1$, for every example in the original $E_\varphi$; e.g., $\D_0$ becomes $\{C(1), A_i(2),\bar A_i(2)\mid 1\leq i\leq n\}$. 
Then we add an additional positive example $\D_0'' = \{C(2), A_i(4),\bar A_i(4)\mid 1\leq i\leq n\}$ and an additional negative example $\{ A_i(1), A_i(2), \bar A_i(1), \bar A_i(2)\mid 1\leq i\leq n\}$ to $E_\varphi$.
Let $E_1$ be the result of these modifications.
It follows that $\sepa(E_1,\Q) = \{\Diamond C \Diamond \rho_\mathfrak a \mid \mathfrak a \text{ is a satisfying assignment to }\varphi\}$. 
Now, let $E_2 = (E_{2}^{+}, E_{2}^{-})$, where $E_2^+ = \{\emptyset \{B\}, \emptyset \emptyset \{B\} \}$ and $E_2^- = \{\{Z\}\}$. 
Construct $E$ from $E_1$ and $E_2$ as in Lemma~\ref{th:disj-sep}.
It follows that $\q = \Diamond B \in \Q$ with $\dep(\q) = 1$ is a longest fitting query for $E$ iff $E_1$ has no fitting queries in $\Q$ iff $\varphi$ is not satisfiable.
\end{proof}	

It is of interest to note that a shortest (longest) fitting query can always be found among the set of most general (respectively, specific) fitting queries, as shown by the following:

\begin{proposition}\label{th:intesect}
For any $\Q\in\{\Qpd,\Qpnd,\Qint\}$, whenever $\sepa(E,\Q) \neq \emptyset$, then $\short(E,\Q) \cap \sepmg(E, \Q) \neq \emptyset$ and $\lng(E,\Q) \cap \sepms(E, \Q) \neq \emptyset$.
\end{proposition}
\begin{proof}
Consider first $\Q = \Qpnd$. Suppose $\q \in \short(E,\Q)$. We apply operations 1 and 3 of Theorem~\ref{thm:secondfrontier} to $\q$ repeatedly until the moment when any further application gives a query that does not fit $E$. The resulting query $\q'$ is in $\short(E,\Q)$ because operations 1 and 3 do not increase the temporal depth of $\q$. To see that $\q' \in \sepmg(E,\Q)$, it suffices to observe that $\q'' \notin \sepa(E,\Q)$ for all $\q'' \in \fr$, where $\fr$ is the weakening frontier for $\q'$ in $\Q$ computed by Theorem~\ref{thm:secondfrontier}. Indeed, each $\q'' \in \fr$ is either obtained by operation 1 or 3, in which case it does not fit $E$, or by operation 2, in which case it is strictly shorter than $\q'$, and so cannot fit $E$ as $\q' \in \short(E,\Q)$.

The proof of $\lng(E,\Q) \cap \sepms(E, \Q) \neq \emptyset$ is similar: we take any $\q \in \lng(E,\Q)$ and apply operations 1 and 3 of Theorem~\ref{thm:firstfrontier} until the moment when any further application results in a query that does not fit $E$. The remaining argument is the same as the one above with $\lng$ in place of $\short$, $\sepms$ in place of $\sepmg$, and the strengthening frontier computed by Theorem~\ref{thm:firstfrontier} instead of the weakening one.
Similar frontier-based proofs show that $\sepa(E,\Q) \neq \emptyset$ implies $\short(E,\Q) \cap \sepmg(E, \Q) \neq \emptyset$, for $\Q\in\{\Qpd,\Qint\}$, and $\lng(E,\Q) \cap \sepms(E, \Q) \neq \emptyset$, for $\Q = \Qpd$.

It remains to show $\lng(E,\Qint) \cap \sepms(E, \Qint) \neq \emptyset$, in which case finite strengthening frontiers need not exist. Given some $\q \in \lng(E,\Qint)$, we apply operation 1 of Theorem~\ref{thm:ninterval} until any further application results in a query not fitting $E$ and denote the result by $\q'$. We show that $\q'' \not \in \sepa(E, \Qint)$, for all $\q'' \in \Qint$ that are properly stronger than $\q'$. Take such a $\q''$ and suppose first that $\dep(\q'') > \dep(\q')$. Then $\q'' \not \in \sepa(E, \Qint)$ because $\q' \in \lng(E,\Qint)$. If $\dep(\q'') \leq \dep(\q')$, suppose to the contrary that $\q'' \in \sepa(E, \Qint)$. We have $\q'' \models \q'''$, for some $\q'''$ in the $\dep(\q')$-bounded frontier for $\q'$ constructed by Theorem~\ref{thm:ninterval}. Then $\dep(\q''') \leq \dep(\q'') \leq \dep(\q')$, and so $\q'''$ was obtained from $\q'$ by operation 1, in which case $\q''' \not \in \sepa(E, \Qint)$ by the construction of $\q'$. 
However, as $\q', \q'' \in \sepa(E, \Qint)$ and $\q'' \models \q''' \models \q'$, we also have $\q''' \in \sepa(E, \Qint)$, which is a contradiction.
\end{proof}


\section{Counting Fitting Queries}
\label{sec:counting}

We now turn to the problems of counting the number of pairwise distinct (and so non-equivalent) queries in normal form in each of the sets $\sepa(E, \Q)$, $\sepms(E,\Q)$, $\sepmg(E,\Q)$, $\short(E, \Q)$, $\lng(E, \Q)$ and establish the complexity results in Table~\ref{count-T}. We begin by recalling a few basic definitions and facts from complexity theory for \emph{counting problems}, which ask about the number of solutions to a problem rather than whether a solution exists; see, e.g.,~\cite{DBLP:books/daglib/0023084} for more details and further references.

Assuming a binary encoding of the inputs to our counting problems, each of them can be thought of as a function $f \colon \{0,1\}^* \to \mathbb N$. The complexity class FP comprises those $f$ that are computable by a deterministic polynomial-time Turing machine. A function $f$ is in the class $\sharp \PTime$ if there is a non-deterministic polynomial-time Turing machine $M$ such that, for every $x \in \{0,1\}^*$, the number of accepting paths of $M$ on $x$ is $f(x)$. A standard example of a $\sharp \PTime$-complete problem (under polynomial-time parsimonious  reduction) is $\sharp$SAT, counting the number of satisfying assignments for a Boolean formula. The problem \textsc{UniqueSAT} of deciding whether a given Boolean formula has exactly one satisfying assignment is complete for the class US of decision problems solvable by a non-deterministic polynomial-time Turing machine that accepts iff it has exactly one accepting path~\cite{DBLP:journals/iandc/BlassG82}. Note that $\coNP \subseteq \text{US} \subseteq \text{BH}_2 \subseteq \Theta^p_2 \subseteq \Delta_{2}^{p}$, where $\text{BH}_2$ is the second level of the Boolean hierarchy~\cite{doi:10.1137/S0097539790178069} and $\Theta^p_2$ (aka $\Delta^p_2[\log n]$) comprises the decision problems that can be solved by a polynomial-time deterministic Turing machine using $O(\log n)$-many queries to an $\NP$ oracle; a typical $\Theta^p_2$-complete problem is to decide whether the optimum solution to an $\NP$ problem is unique~\cite{DBLP:journals/jcss/Kadin89}. 
Finally, we require the counting complexity class $\OptP$ introduced in~\cite{10.1016/j.tcs.2009.05.025}. Its non-counting counterpart $\textsc{OptP}[\log n]$ contains optimisation decision problems where the underlying optimum is representable in $O(\log n)$ bits, such as \textsc{Max-Card-Sat}: given a Boolean formula with variables $\avec{x}$ and a subset $\avec{x}' \subseteq \avec{x}$, decide whether there is a cardinality-maximal (making as many variables true as possible) satisfying assignment under which all variables in $\avec{x}'$ are true. $\textsc{OptP}[\log n]$ contains $\NP\,\cup\,\coNP$ and is contained in $\Delta_2^p$.
A function $f$ is in $\OptP$ if there is a non-deterministic polynomial-time Turing machine $M$ whose accepting paths on input $x$ write a polynomial-size binary number on the output tape, and $f(x)$ coincides with the number of accepting paths of $M$ on $x$ with the minimum (alternatively, maximum) output among all output numbers for $x$.
It is known that $\text{FP} \subseteq \sharp \PTime \subseteq \OptP$.

In the remainder of this section, we mostly focus on the lower bounds in Table~\ref{count-T}, leaving the non-trivial polynomial-time algorithms to the next one. Theorems~\ref{thm:main11}--\ref{Optc-nxt} below establish the $\sharp \PTime$- and US-completeness results in the table.

\begin{theorem}\label{thm:main11}
Let $\Q \in \big\{\Qpnd, \Qpd, \Qint\big\}$. 
Counting the elements of $\sepa(E,\Q)$ or $\sepmg(E,\mathcal{Q})$, given an example set $E = (E^+, E^-)$, is $\sharp \PTime$-complete regardless of whether $|E^{+}|$ and $|E^{-}|$ are bounded or unbounded. 
Counting $\sepms(E,\mathcal{Q})$ is $\sharp \PTime$-complete when $|E^{+}|$ is unbounded. 
	
Deciding the existence of a unique fitting query for $E$ in $\Q$, unique most specific fitting query, or unique most general fitting query  is \textup{US}-complete when $|E^{+}|$ is unbounded.
\end{theorem}
\begin{proof}
The upper $\sharp \PTime$- and US-bounds are straightforward for any $E = (E^+, E^-)$: we construct a Turing machine $M$ that guesses a query $\q\in \Q$ of temporal depth $\dep(\q) \leq N = \min \{\max \D \mid \D \in E^+\}$ in the signature of $E^+$ and accepts if
\begin{itemize}
\item[--] $\q$ fits $E$ in the case when we count $\sepa(E,\Q)$, or

\item[--] $\q$ fits $E$ and no $\q'$ in the corresponding (weakening or strengthening) $N$-bounded frontier for $\q$ in $\Q$ fits $E$ when counting $\sepmg(E,\mathcal{Q})$ or $\sepms(E,\mathcal{Q})$.
\end{itemize}
As shown in Section~\ref{sec:frontiers}, the required checks can be done in \PTime{} and the number of accepting paths of $M$ on $E$ coincides with the number of queries we are counting. 
	
To establish the matching lower bounds, we recall the proof of Theorem~\ref{thm:uniqueveri}, which constructs, given any CNF $\varphi=\psi_1\wedge \dots \wedge \psi_k$ over variables $x_1, \dots, x_n$ ($n\geq 2$), an example set $E_\varphi = (E^{+},E^{-})$ such that $(a)$ $\Diamond \rho_\mathfrak a$ fits $E_\varphi$, for every assignment $\mathfrak a$ satisfying $\varphi$, and $(b)$ if $\q\in\Qpnd$ fits $E_\varphi$, then $\q\equiv\Diamond\rho_\mathfrak a$, for some $\mathfrak a$ making $\varphi$ true. Hence $|\sepa(E_{\varphi},\Q)|=|\sepmg(E_{\varphi},\mathcal{Q})|=|\sepms(E_{\varphi},\mathcal{Q})|$ coincides with the number of satisfying assignments for $\varphi$, for all $\Q \in \big\{\Qpnd, \Qpd, \Qint\big\}$. Recall also that both $|E^+|$ and $|E^-|$ in this parsimonious reduction are unbounded.  
It is readily seen that the negative examples in $E^-$ can be merged into a single one because any fitting query for $E_\varphi$ has temporal depth at most~$1$. Indeed, $(a)$ and $(b)$ continue to hold when $E^-$ is replaced by $\{\D^-\}$ with
\[
\D^-=\emptyset\D^1_1\emptyset\emptyset \D^1_2 \dots \D^1_{k-1} \emptyset\emptyset \D^1_k\emptyset\emptyset
\D^2_1\emptyset\emptyset\D^2_2 \dots \D^2_{n-1}\emptyset\emptyset\D^2_n,
\]
where $\D^1_{i}$ and $\D^2_{i}$ are defined in the proof of Theorem~\ref{thm:uniqueveri}. Using $\sharp$SAT and \textsc{UniqueSAT} mentioned at the beginning of the section, we obtain the required lower $\sharp \PTime$- and US-bounds for the case of unbounded $E^+$. 

We modify this construction to show the $\sharp \PTime$-hardness of counting $\sepa(E,\Q)$ and $\sepmg(E,\mathcal{Q})$ with bounded $|E^{+}|$ and $|E^{-}|$.
This time we use the $\sharp \PTime$-complete problem of counting the number of satisfying assignments
for a \emph{monotone} CNF (without negation). Given a monotone CNF $\varphi=\psi_1\wedge \dots \wedge \psi_k$ over variables $x_1, \dots, x_n$, we construct $E_{\varphi}=(E^{+},E^{-})$ such that there is a bijection between the satisfying assignments for $\varphi$ and the most general fitting queries for $E_{\varphi}$ in $\Qpnd$. Let $E^+ = \{\D_0, \D_{1}\}$, where $\D_0 = \{A_i(1),\bar A_i(1)\mid 1\leq i\leq n\}$ and
$\D_1 = \{A_i(2), \bar A_i(2)\mid 1\leq i\leq n\}$, and let $E^{-}=\{\D^{-}\}$ with $\D^{-}$ defined above.
Similarly to the proof of Theorem~\ref{thm:uniqueveri} one can readily show that $(a')$ $\Diamond \rho_\mathfrak a$ fits $E_{\varphi}$, for every assignment $\mathfrak a$ satisfying $\varphi$, and $(b')$ if $\q\in\Qpnd$ fits $E_{\varphi}$, then $\q\equiv\Diamond(\rho_\mathfrak a \cup \rho)$, for some assignment $\mathfrak a$ satisfying $\varphi$ and some set $\rho$ of atoms of the form $\bar A_{i}$. This establishes the lower bound for $\sepmg(E,\mathcal{Q})$.

For $\sepa(E_{\varphi},\Q)$, we construct the example set $F_{\varphi}=(F^{+},F^{-})$ by essentially dropping all atoms of the form $\bar A_{i}$ from $E_{\varphi}$. Let $F^{+} = \{\D_{0}',\D_{1}'\}$, where $\D_{0}' = \{A_i(1) \mid 1\leq i\leq n\}$ and $\D_{1}' = \{A_i(2)\mid 1\leq i\leq n\}$, and let $F^{-}=\{\D'\}$ with
$\D'=\emptyset\D^{1\prime}_{1}\emptyset\emptyset \D^{1\prime}_{2} \dots \D^{1\prime}_{k-1} \emptyset\emptyset \D^{1\prime}_{k}$, where
$\D^{1\prime}_{i} = \{A_j(1) \mid \text{$x_j$ does not occur in $\psi_i$} \}$, $1\leq i\leq k$.
It should be clear that $\Diamond \rho_\mathfrak a$ fits $F_{\varphi}$, for every assignment $\mathfrak a$ satisfying $\varphi$, and if $\q\in\Qpnd$ fits $F_{\varphi}$, then $\q\equiv\Diamond\rho_\mathfrak a$
for	some assignment $\mathfrak a$ satisfying $\varphi$.
It follows that $F_{\varphi}$ is as required.
\end{proof}

\begin{theorem}\label{thm:main11b}
Let $\Q \in \big\{\Qpnd, \Qpd\big\}$. Counting the elements of $\sepms(E,\Q)$ for a given $E = (E^+, E^-)$ is $\sharp \PTime$-complete when $|E^{+}|$ is bounded and $|E^{-}|$ is unbounded.
	
Deciding the existence of a unique fitting query for $E$ in $\Q$, a unique most specific fitting query,
or a unique most general fitting query is \textup{US}-complete when $|E^{+}|$ is bounded and $|E^{-}|$ is unbounded.
\end{theorem}
\begin{proof}
We only need to show the lower bounds. We use the \NP-hardness proof for CSSP given in~\cite{DBLP:journals/tcs/Fraser96} that was already employed in the proof of Theorem~\ref{thm:NPforthree}.
By~\cite[Theorem 2.1]{DBLP:journals/tcs/Fraser96}, CSSP is \NP{}-hard even if $|E^{+}|= 2$, which is shown by constructing in polynomial time, given a 3CNF $\varphi=\psi_1\wedge\dots\wedge \psi_k$ over $n$ variables, an example set $E_{\varphi}=(E^{+},E^{-})$ such that $|E^{+}|=2$, $E^{+}$ and $E^{-}$ are sequences of the form $\emptyset\rho_{1}\dots\rho_{\ell}$ with $|\rho_{i}|=1$ and $\rho_{i}\subseteq \sigma=\{\#,0,1\}$, for $1\leq i \leq \ell$, and 
\begin{itemize}
\item[--] there is a polynomial-time computable bijection between the set of sequence queries in $\Qpd$ that fit $E_{\varphi}$ and the set of assignments satisfying $\varphi$;
	
\item[--] any sequence query in $\Qpd$ that fits $E_{\varphi}$ has length exactly $6k$.
\end{itemize}
It follows from the second statement that the sequence queries in $\Qpd$ that fit $E_{\varphi}$ are mutually incomparable in the sense that $\q\not\models \q'$ if $\q\not=\q'$. Hence we have shown that counting sequence queries in $\sepms(E,\Qpd)$, for a given $E$, is $\sharp \PTime$-complete, even if $|E^{+}|=2$. To lift this reduction to $\Qpnd$ and $\Qpd$, define a new example set $F_{\varphi}=(F^{+},F^{-})$, where $F^{+}$ is obtained from $E^{+}$ by adding
the data instances
$\D_{1}^{+}=\emptyset\{0,1,\#\}^{6k}$ and
$\D_{2}^{+}=\emptyset(\emptyset^{6k}\{0,1,\#\})^{6k}$,
and $F^{-}$ is obtained from $E^{-}$ by adding the data instances
$\D_{1}^{-}=\emptyset\{0,1,\#\}^{6k-1}$ and
$\D_{2}^{-}=\emptyset(\emptyset^{6k}\{0,1,\#\})^{6k-1}$.
Clearly, every sequence query in $\Qpd$ that fits $E_{\varphi}$ also fits $F_{\varphi}$.
Assume now that a set $\mathcal{Q}$ with
$\mathcal Q_p[\Diamond]\subseteq \mathcal Q\subseteq \mathcal
Q_p[\nxt\Diamond]$ is given. It is sufficient to show that any query $\q\in \mathcal{Q}$
that fits $F_{\varphi}$ is a sequence query in $\Qpd$.

Suppose $\q\in\mathcal{Q}$ of the form $\q = \rho_0 \op_{1} \rho_1 \dots \op_{\ell}\rho_{\ell}$ fits $F_{\varphi}$. By the definition of $F^{+}$, it is clear that $\rho_{0}=\top$ and $|\rho_{i}|\leq 1$. It follows from $\D_{1}^{+}\in F^{+}$ that $\ell\leq 6k$ and from $\D_{1}^{-}\in F^{-}$ that $\ell\geq 6k$, so $\ell=6k$. As $\D_2^-\in F^-$, we also have $\rho_i\neq\emptyset$, for all $i\geq 1$, and so $\q$ is a sequence query in $\Qpnd$.
Since $\D_{2}^{+}\in F^{+}$ and $\ell=6k$, we have $\op_{i}=\Diamond$ for all $i\leq \ell$. Thus, $\q$ is a sequence query in $\Qpd$ of length $6k$.

%
	%

The same construction with \textsc{UniqueSAT} gives the required US-lower bound.
\end{proof}

In the proof above, we have adapted a reduction originally designed in the literature on string algorithms. It is to be noted, however, that re-using such techniques does not always work in our context. For instance, in sharp contrast to arbitrary example sets, counting most general/specific fitting $\Qint$-queries  for example sets $E = (E^+, E^-)$ consisting of sequences is trivially in $\PTime$ even if $|E^+|$ and $|E^-|$ are unbounded.
%

Next, we turn to counting the shortest and longest fitting queries.

\begin{theorem}\label{Optc}
Let $\Q \in \{\Qpnd, \Qpd\}$. Counting $\lng(E, \Q)$ and $\short(E, \Q)$ is $\OptP$-complete when $|E^{+}|$ or $|E^{-}|$ is unbounded. It is $\sharp \PTime$-complete when both $|E^{+}|$ and $|E^{-}|$ are bounded.

Deciding the existence of a unique shortest or a unique longest fitting query for $E$ in $\Q$ is \textup{US}-hard and in $\Theta_2^p$ when $|E^{+}|$ or $|E^{-}|$ is unbounded. 
\end{theorem}
\begin{proof}
To see that these problems are in $\OptP$, take a Turing machine $M$ that, given a binary encoding $x$ of the input example set $E$, guesses a query $\q$ in normal form with $\dep(\q) \leq N = \min \{\max \D \mid \D \in E^+\}$ in the signature of $E^+$ and accepts if $\q$ fits $E$, writing $\dep(\q)$ on the output tape. Then the number of accepting paths of $M$ on $x$ with minimum (maximum) output coincides with the number of shortest (respectively, longest) fitting queries in $\sepa(E,\Q)$.


The lower bound for $\lng(E, \Q)$ and $\Q \in \{\Qpd, \Qpnd\}$ is established by a parsimonious reduction from the $\OptP$-complete problem $\sharp \textsc{Max-Card-Sat}$~\cite{10.1016/j.tcs.2009.05.025}: given a CNF $\varphi$ with variables $X_0, \dots, X_n$, count the cardinality-maximal assignments satisfying $\varphi$.
Let $\avec{w}_i = (\emptyset^{(n+2)^2}\{X_i\})^{n+2}\{\bar X_i\}$,  $\avec{w}_i' = \{X_i\}^{n+2} \{\bar X_i\}$, and $\avec{w}_i'' = \{\bar X_i\} \{X_i\}^{n+2}$. Set
\begin{align*}
\D_1^+ & = \emptyset \avec{w}_0 \avec{w}_1 \dots \avec{w}_n,\quad
\D_2^+ = \emptyset \avec{w}_0' \avec{w}_1' \dots \avec{w}_n',\quad
\D_3^+ = \emptyset \avec{w}_0'' \avec{w}_1'' \dots \avec{w}_n'',\\
\D_4^+ & =  \emptyset \avec{w}_0' \avec{w}_1'' \avec{w}_2' \avec{w}_3''\dots \avec{u}_n,\quad \text{where } \avec{u}_n = \avec{w}'_n \text{ if $n$ is even and $\avec{u}_n = \avec{w}''_n$ otherwise},\\
\D_5^+ & = \emptyset \avec{w}_0'' \avec{w}_1' \avec{w}_2'' \avec{w}_3'\dots \avec{u}_n, \quad \text{where } \avec{u}_n = \avec{w}''_n \text{ if $n$ is even and $\avec{u}_n = \avec{w}'_n$ otherwise},\\
E_0^+ & = \{ \D_1^+, \D_2^+, \D_3^+, \D_4^+, \D_5^+\}.
\end{align*}
Observe that each most specific query fitting $E^+_0$ and having no $\top$ in the scope of a temporal operator takes the form $\Diamond \q_0 \Diamond \q_1 \dots \Diamond \q_n$, where each $\q_i$ is either $\{\bar X_i\}$ or $\{X_i\} \Diamond \{X_i\}  \dots \Diamond \{X_i\}$ with $(n+2)$-many $\{X_i\}$. We denote the query $\Diamond \q_0 \Diamond \q_1 \dots \Diamond \q_n$ by $\q_{\mathfrak a}$, where $\mathfrak a$ is the assignment defined by taking $\mathfrak a (X_i) = 1$ iff $X_i$ occurs in $\q_i$, $i \le n$. For $n = 2$, each such query corresponds to a path in the graph depicted below.
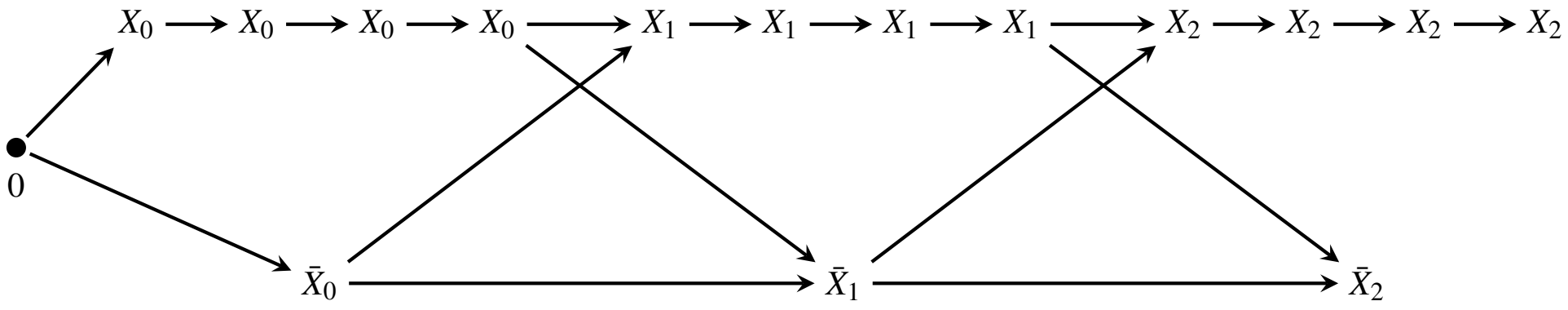
\begin{center}
\begin{tikzpicture}[>=stealth, xscale=0.85,
    ch/.style={inner sep=1.2pt, font=\footnotesize},
    arr/.style={->, thick, shorten >=1pt, shorten <=1pt}]
  \node[circle, fill, inner sep=1.6pt, label=below:{\footnotesize $0$}] (s) at (0,0) {};
  \foreach \i in {0,1,2} {
    \foreach \j in {1,...,4}
      \node[ch] (x\i\j) at ({\i*5.0 + \j*1.15},1.0) {$X_\i$};
    \node[ch] (n\i) at ({\i*5.0 + 2.9},-1.1) {$\bar X_\i$};
  }
  \foreach \i in {0,1,2}
    \foreach \j/\k in {1/2,2/3,3/4}
      \draw[arr] (x\i\j) -- (x\i\k);
  \draw[arr] (s) -- (x01);
  \draw[arr] (s) -- (n0);
  \foreach \i/\k in {0/1,1/2} {
    \draw[arr] (x\i4) -- (x\k1);
    \draw[arr] (x\i4) -- (n\k);
    \draw[arr] (n\i) -- (x\k1);
    \draw[arr] (n\i) -- (n\k);
  }
\end{tikzpicture}
\end{center}
%
Note that
\begin{itemize}
\item[$(a)$] for any assignments $\mathfrak a, \mathfrak a'$, the cardinality of $\mathfrak a$ is greater than the cardinality of $\mathfrak a'$ iff $\dep(\q_{\mathfrak a}) > \dep(\q_{\mathfrak a'})$.
\end{itemize}
In the case when the number of positive examples is unbounded, we expand $E_0^+$ to make sure that only $\q_{\mathfrak a}$ with $\mathfrak a$ satisfying $\varphi$ fits the resulting $E^+$.
Suppose $\varphi$ has $m+1$ clauses and the $c$th clause is $\ell_{i_0} \lor \ell_{i_1} \lor \dots \lor \ell_{i_{k}}$, where $\ell_{i_j} \in \{ X_{i_j}, \bar X_{i_j}\}$, $j \leq k$, and $i_0 < i_1 < \dots < i_{k}$.
Given $\ell_{j} \in \{ X_j, \bar X_j\}$, let $\bar \ell_j = {X_j}$ if $\ell_j = \bar X_j$ and $\bar \ell_j = {\bar X_j}$ if $\ell_j = X_j$. Further, we let $\qr_{\ell_j} = \{\bar X_j\}$ if $\ell_{j} = \bar X_j$ and $\qr_{\ell_j} = \{ X_j\}^{n+2}$ if $\ell_{j} = X_j$; and $\qr_j = \{\bar X_j\} \{X_j\}^{n+2}$. We use
\begin{multline*}
\avec{v}_{c,i_0} = \qr_0 \dots \qr_{i_0-1} \qr_{\ell_{i_0}} \qr_{i_0+1} \dots \qr_{n}, \qquad \avec{v}_{c,i_1} = \qr_0 \dots \qr_{i_0-1} \qr_{\bar \ell_{i_0}} \qr_{i_0+1} \dots \qr_{i_1-1} \qr_{\ell_{i_1}} \qr_{i_1+1} \dots \qr_{n}, \quad \dots ,\\
\avec{v}_{c,i_k} = \qr_0 \dots \qr_{i_0-1} \qr_{\bar \ell_{i_0}} \qr_{i_0+1} \dots \qr_{i_1-1} \qr_{\bar \ell_{i_1}} \qr_{i_1+1} \qr_{i_1+2} \dots \qr_{i_{k-1}-1} \qr_{\bar \ell_{i_{k-1}}} \qr_{i_{k-1}+1} \dots \qr_{i_{k}-1} \qr_{\ell_{i_{k}}} \qr_{i_{k}+1} \dots \qr_{n}
\end{multline*}
to define $\D^+_c = \emptyset \avec{v}_{c,i_0} \avec{v}_{c,i_1} \dots \avec{v}_{c,i_k}$ and $E^+ = E_0^+ \cup \{\D_c^+ \mid 0 \leq c \leq m\}$.
To illustrate, suppose $n = 2$ and the $c$th clause is $\bar X_0 \lor X_2$, so $k=1$, $i_0 = 0$ and $i_1 = 2$. Then $\avec{v}_{c,i_0} = \{\bar X_0\} \{\bar X_1\}\{X_1\}^4 \{\bar X_2\}\{X_2\}^4$, $\avec{v}_{c,i_1} = \{X_0\}^4 \{\bar X_1\}\{X_1\}^4 \{X_2\}^4$ and $\D^+_c = \emptyset \avec{v}_{c,i_0} \avec{v}_{c,i_1}$. It follows from the definition of $\D^+_c$ that
\begin{itemize}
\item[$(b)$] $\mathfrak a$ satisfies the $c$th clause of $\varphi$ iff $\D^+_c, 0 \models \q_{\mathfrak a}$.
\end{itemize}
In our example, an assignment $\mathfrak a$ making $X_0, X_1, X_2$ true satisfies the $c$th clause and $\D^+_c \models \q_{\mathfrak a}$; however, $\mathfrak a$ making $X_0, X_1$ true does not satisfy that clause and  $\D^+_c \not \models \q_{\mathfrak a}$.

We define $E^-$ to ensure that any $\q$ strictly weaker than $\q_{\mathfrak a}$, for some $\mathfrak a$, does not fit $E$. To this end, we set
\[
\D^- = \emptyset \avec{v}_0 \avec{v}_1 \dots \avec{v}_n, \quad \text{where }\avec{v}_i = \{\bar X_0\}\{X_0\}^{n+2} \dots \{\bar X_{i-1}\}\{X_{i-1}\}^{n+2}  (\emptyset^{n+3}\{X_i\})^{n+1}\emptyset^{n+3} \{\bar X_{i+1}\}\{X_{i+1}\}^{n+2} \dots \{\bar X_n\}\{X_n\}^{n+2}, \ i \le n,
\]
omitting the trailing $\emptyset$s in $\avec{v}_n$. It is readily seen that
\begin{itemize}
  \item[$(c)$] $\D^-, 0 \not \models \q_{\mathfrak a}$, for any assignment $\mathfrak a$,

  \item[$(d)$] $\D^-, 0 \models \q$, for any $\q$ such that $\q$ fits $E^+_0$ and $\q \neq \q_{\mathfrak a}$, for any assignment $\mathfrak a$.    
\end{itemize}

\noindent
Let $E = (E^+, \{\D^-\})$. It follows from $(b)$--$(d)$ that $\q \in \sepa(E, \Q)$ iff $\q = \q_{\mathfrak a}$, for some satisfying assignment ${\mathfrak a}$ for $\varphi$. Moreover, by $(a)$, we have $|\lng(E, \Q)| = |\{ \mathfrak a \mid \mathfrak a \models \varphi \text{ of maximal cardinality}\}|$.

In the case when the number of negative examples is unbounded, our positive examples are those in $E_0^+$. For the $c$th clause $\ell_{i_0} \lor \ell_{i_1} \lor \dots \lor \ell_{i_{k}}$ of $\varphi$, let
\[
\D_c^- = \emptyset \qr_0 \dots \qr_{i_0-1} \qr_{\bar \ell_{i_0}} \qr_{i_0+1} \dots \qr_{i_1-1} \qr_{\bar \ell_{i_1}} \qr_{i_1+1} \qr_{i_1+2} \dots \qr_{i_{k-1}-1} \qr_{\bar \ell_{i_{k-1}}} \qr_{i_{k-1}+1} \dots \qr_{i_{k}-1} \qr_{\bar \ell_{i_{k}}} \qr_{i_{k}+1} \dots \qr_{n}.
\]
To illustrate, for the clause $\bar X_0 \lor X_2$, we have $\D_c^- = \emptyset\{X_0\}^4 \{\bar X_1\}\{X_1\}^4 \{\bar X_2\}$. It follows that
\begin{itemize}
\item[$(b')$] $\mathfrak a$ satisfies the $c$th clause of $\varphi$  iff $\D^-_c, 0 \not \models \q_{\mathfrak a}$.
\end{itemize}
Take $E^- = \{ \D^-, \D_0^-, \dots, \D_m^- \}$ and $E = (E_0^+, E^-)$. It follows from $(b')$, $(c)$, $(d)$ that $\q \in \sepa(E, \Q)$ iff $\q = \q_{\mathfrak a}$, for some assignment ${\mathfrak a}$ satisfying $\varphi$. It only remains to use $(a)$.

The lower bound for $\short(E, \Q)$ is shown by a similar reduction from $\sharp \textsc{Min-Card-Sat}$ known to be $\OptP$-complete~\cite{10.1016/j.tcs.2009.05.025}, as it follows from $(a)$ that $|\short(E, \Q)|$, for $E$ constructed above, coincides with the number of cardinality-minimal assignments satisfying $\varphi$.  

Suppose now that both $|E^{+}|$ and $|E^{-}|$ are bounded. By Theorem~\ref{th:algs-1} to be proved in the next section, we can compute in polytime the depth $M = \dep(\q)$ of some shortest (longest) query $\q \in \sepa(E,\Q)$, for $\Q \in \big\{\Qpnd, \Qpd \big\}$. 
Thus, it suffices to modify the Turing machine from the proof of Theorem~\ref{thm:main11} so that it guesses queries of temporal depth $M$. To show the matching lower bound, we use the same reduction from counting the number of satisfying assignments for a monotone CNF $\varphi$ as in the case of counting $|\sepa(E,\Q)|$ in the proof of  Theorem~\ref{thm:main11}.
In this reduction, $\dep(\q) = 1$ for each $\q \in \sepa(E_\varphi,\Q)$, and so $|\sepa(E_\varphi,\Q)| = |\short(E_\varphi,\Q)| = |\lng(E_\varphi,\Q)|$.

Next, we prove  \textup{US}-hardness and $\Theta_2^p$ membership of deciding the existence of a unique shortest (longest) fitting query for $E$ in $\Q$ when $|E^{+}|$ or $|E^{-}|$ is unbounded. 
For the upper bound, consider a deterministic Turing machine $\textit{TM}$ with two \NP{}-oracles $\mathcal O_1$ and $\mathcal O_2$ such that, given $E$ and a number $n$ in unary,
\begin{itemize}
\item[--] $\mathcal O_1$ responds `yes' iff there exists $\q \in \Q$ with $\dep(\q) \leq n$ that fits $E$ (for $n \ge d$, where $d = \min\{\max\D \mid \D\in E^+\}$, this is equivalent to $\sepa(E, \Q) \neq \emptyset$);

\item[--] $\mathcal O_2$ responds `yes' iff there exist two different queries $\q, \q' \in \Q$ of temporal depth $n$ that fit $E$.
\end{itemize}
For $\short(E,\Q)$, $\textit{TM}$ uses $\mathcal O_1$ to check whether there is a fitting $\Q$-query. If the answer is positive, $\textit{TM}$ proceeds to compute the minimal temporal depth $M$ of fitting $\Q$-queries, which can be done via $O(\log d)$ calls to $\mathcal O_1$. Finally, it remains to use $\mathcal O_2$ with $n = M$ to determine uniqueness.
For $\lng(E,\Q)$, the proof requires an oracle $\mathcal O_1$ responding `yes' iff there exists $\q \in \Q$ with $n \leq \dep(\q) \leq d$ that fits $E$.  

The lower bound is shown by the same reduction from \textsc{UniqueSAT} as  in the proof of Theorem~\ref{thm:main11} (see also Theorem~\ref{thm:uniqueveri}) if $E^+$ is unbounded (recall that all the fitting queries $\q$ in that reduction are of $\dep(\q) =1$). 
In the case of unbounded $E^-$, the lower bound is shown by the  reduction from the proof of Theorem~\ref{thm:main11b} (where all the fitting queries $\q$ are $\Qpd$-queries of the same $\dep(\q)$).
It is of interest to observe that one cannot adopt the reduction used to show $\sharp \PTime$-hardness of $|\sepa(E,\Q)|$ in the proof of Theorem~\ref{thm:main11}.
Indeed, it can be decided in \PTime{} whether there is a unique satisfying assignment for a monotone CNF, and we shall see in the next section that the existence of a unique shortest (longest) fitting query can be decided in \PTime{} when both $|E^+|$ and $|E^-|$ are bounded. 
\end{proof}
 
The proof above leaves a complexity gap between \textup{US} and $\Theta_2^p$. We conjecture that the problem of checking whether $|\short(E,\Q)| = 1$ is complete for the class---call it $\textsc{U}{\cdot}\textsc{OptP}[\log n]$---of decision problems solvable by the same type of Turing machine as for $\OptP$ except that input $x$ is accepted iff there exists exactly one accepting path on $x$ with the minimum output (membership is trivial).
$\textsc{U}{\cdot}\textsc{OptP}[\log n]$ is a `uniqueness counterpart' of $\OptP$ similarly to \textup{US} being such a counterpart of $\sharp \PTime$.
It is readily seen that $\textup{US} \subseteq \textsc{U}{\cdot}\textsc{OptP}[\log n] \subseteq \Theta_2^p$.
Indeed, for the former inclusion, the Turing machine for the \textup{US} problem (without numeric outputs) can be converted to a Turing machine writing the same number, say $0$, for all accepting paths. In the latter case, observe that the Turing machine for the $\textsc{U}{\cdot}\textsc{OptP}[\log n]$ problem writing a number $t \leq \textit{poly}(|x|)$, for every accepting computation on input $x$, can be converted to a pair of $\NP{}$-oracles: one for checking if there is an accepting path on $x$ with output $\leq t$, and another for checking if there are two accepting paths on $x$ with output $t$. 
These oracles are then used by a deterministic Turing machine making $O(\log |x|)$ calls to check whether there is exactly one accepting path on $x$ with the minimum output.

As far as we know, $\textsc{U}{\cdot}\textsc{OptP}[\log n]$ has not been considered in the literature, although the complexity of checking uniqueness of optimal solutions has been investigated  (e.g.,~\cite{10.1145/62.322435} shows that checking the existence of a unique optimal tour in the Travelling Salesman Problem is $\Delta_2^p$-complete).
In~\cite{DBLP:journals/jcss/Kadin89}, the problem $\textsc{UOASAT}$ checking if a given CNF has exactly one assignment that satisfies the maximal number of clauses was shown to be in $\Theta_2^p$, but $\Theta_2^p$-hardness remained open.
It is easily seen that $\textsc{UOASAT} \in \textsc{U}{\cdot}\textsc{OptP}[\log n]$.
Another natural problem in $\textsc{U}{\cdot}\textsc{OptP}[\log n]$ is \textsc{UniqueMinCardSat} (\textsc{UniqueMaxCardSat}) checking whether there is a unique assignment of minimal (maximal) cardinality satisfying a given CNF.
We conjecture that $\textsc{UOASAT}$ and \textsc{UniqueMinCardSat}  (\textsc{UniqueMaxCardSat}) are both complete for $\textsc{U}{\cdot}\textsc{OptP}[\log n]$.
Assuming it is true, the question if $\textsc{U}{\cdot}\textsc{OptP}[\log n] = \Theta_2^p$ appears to be as difficult as $\Theta_2^p$-hardness of $\textsc{UOASAT}$ described as `very difficult' in~\cite{DBLP:journals/jcss/Kadin89}.  
All this might suggest that $\textsc{U}{\cdot}\textsc{OptP}[\log n]$ deserves identification as a new complexity class worthy of further investigation. 
Another interesting question about $\textsc{U}{\cdot}\textsc{OptP}[\log n]$ is its relationship with $\text{BH}_2$ (both classes lie between $\textup{US}$ and $\Theta_2^p$).

\begin{theorem}\label{Optc-nxt}
$(a)$ Counting $\lng(E, \Qint)$ or $\short(E, \Qint)$ is $\OptP$-complete when $|E^{+}|$ is unbounded. 

$(b)$ Counting $\lng(E, \Qint)$ or $\short(E, \Qint)$ is $\sharp \PTime$-complete when $|E^{+}|$ is bounded. 

$(c)$ Deciding the existence of a unique shortest or a unique longest fitting query for $E$ in $\Qint$ is \textup{US}-hard and in $\Theta_2^p$ when $|E^{+}|$ is unbounded. 
\end{theorem}
The lengthy proof of $(a)$, with the lower bound shown by a parsimonious reduction from $\sharp \textsc{Max-Card-Sat}$, is given in \ref{app:optc}. The results $(b)$ and $(c)$ follow from the proof of Theorem~\ref{Optc} and the observation that $\q \in \Qint$ is a (unique) shortest (respectively, longest) fitting query for $(E^+, \{\D_0^-, \D_1^-, \dots, \D_m^-\})$ iff it is such a query for $(E^+, \{\D^-\})$, where $\D^- = \D_0^- \emptyset^n \D_1^- \dots \emptyset^n \D_m^-$ and $n = \max(\D)$, for the longest $\D \in E^+$.


\section{Algorithms}\label{algs}

In this section, we focus on effective deterministic algorithms for computing fitting queries. We provide techniques that, on the one hand, establish the $\PTime$-results in Table~\ref{count-T}. On the other hand, these techniques also provide (exponential) algorithms for the intractable cases in the table. 

Our techniques are based on the representation graphs $\mathfrak P$, $\mathfrak N$ and $\mathfrak P \otimes \mathfrak N$ for $E = (E^+,E^-)$ and $\Q \in \{\Qpd, \Qpnd\}$ defined in Section~\ref{sec:sep-existence}. We also define representation graphs for $\Qint$, which are variants of the corresponding graphs for $\Qpnd$ in the following sense.
The nodes of $\mathfrak P$ are of the form $(\avec{0},0)$ or $(\avec{n},t)$, where $\avec{n} = (n_1, \dots, n_{\cp})$.
For the second type of nodes, we now additionally require $n_i > 0$ and $\avec{l}(\avec{n}) \neq \emptyset$ (the latter is to reflect $\rho_1 \neq \top$ in the definition of $\Qint$).
Similarly, the nodes of $\mathfrak N$ are now either of the form $(\avec{0},0)$ or $(\avec{m},t)$, where $\avec{m} = (m_1, \dots, m_{\cm})$, and for the second type of nodes, we now require $m_j > 0$.
For both $\mathfrak P$ and $\mathfrak N$, the label $\avec{l}(\avec{0},0)$ is now $(\emptyset)$, while $\avec{l}(\avec{n},t)$ and $\avec{l}(\avec{m},t)$ are defined as before.
The edges are now of the form $(\avec{0},0) \to (\avec{n},t)$ and $(\avec{0},0) \to (\avec{m},t)$.
It follows that the graph $\mathfrak P \otimes \mathfrak N$ contains nodes of the form $(\avec{0}, \avec{0}, 0)$ or $(\avec{n}, \avec{m}, t)$, where $(\avec{n},t)$ is from $\mathfrak P$ and $(\avec{m},t)$ is from $\mathfrak N$.
It has only the edges of the form $(\avec{0}, \avec{0}, 0) \to (\avec{n}, \avec{m}, t)$ and it is immediate to verify that Lemma~\ref{lem:sep-bounded-diamond-prod}/\ref{th:reach-with-nxt} holds for $\Qint$ in place of $\Qpd/\Qpnd$ (note that a separating path $\pi$ and $\q_\pi$ for $\Qint$ are special cases of $\pi$ and $\q_\pi$ for $\Qpnd$). 
We can formulate the following straightforward result (see the proof of Theorem~\ref{thm:ptimeproofs1} for details).

\begin{proposition}\label{thm:rep-graph-size}
Let $E = (E^+,E^-)$, $\sigma = \sig(E)$, $\tp$/$\tm$ be the maximum timestamp in $E^+$/$E^-$, $\cp = |E^+|$, $\cm = |E^-|$, and $\Q \in\{\Qpd, \Qpnd, \Qint\}$. 
Then the representation graph $\mathfrak P \otimes \mathfrak N$ for $E$ and $\Q$ can be constructed in time $\textit{poly}(|\sigma|\tpcp \tmcm)$.
\end{proposition}


\begin{theorem}\label{th:algs-1}
Let $E$, $\Q$, $\sigma$, $\tp$, $\tm$, $\cp$, and $\cm$ be as in Proposition~\ref{thm:rep-graph-size}.
The following can be computed in time $\textit{poly}(|\sigma|\tpcp \tmcm)$\textup{:}
\begin{itemize}\itemsep=0pt
\item[$(a)$] a fitting $\Q$-query for $E$, 

\item[$(b)$] a most general/specific fitting $\Q$-query for $E$,
\item[$(c)$] a shortest/longest fitting $\Q$-query for $E$. 
\end{itemize}
\end{theorem}
\begin{proof}
To show $(c)$, which implies $(a)$, we reduce the problem to finding a minimum-weight (respectively, maximum-weight) path between two given nodes in an edge-weighted directed acyclic graph (DAG), which can be done in time linear in the size of the graph~\cite[Section~4.4, Propositions~S and~T]{sedgewick2011algorithms}. We consider $\Q = \Qpnd$; the cases of $\Qpd$ and $\Qint$ are analogous. By Proposition~\ref{thm:rep-graph-size}, the graph $\mathfrak P \otimes \mathfrak N$ for $E$ and $\Q$ can be constructed in time $\textit{poly}(|\sigma|\tpcp \tmcm)$; it is acyclic because $(\avec{n},\avec{m},t) \to (\avec{n}',\avec{m}',s)$ implies $\avec{n} < \avec{n}'$. For a path $\pi$ of the form~\eqref{eq:prod-path-nxt}, the query $\q_\pi$ contains $\ell$ operators $\Diamond$ and $t_0 + \dots + t_\ell$ operators $\nxt$, and so $\dep(\q_\pi) = \ell + t_0 + \dots + t_\ell$. Accordingly, we assign the weight $s+1$ to each edge $(\avec{n},\avec{m},t) \to (\avec{n}',\avec{m}',s)$, add a fresh source node $\avec{-1}$ with an edge of weight $t$ to each node $(\avec{0},\avec{m},t)$, and add a fresh target node $\avec{f}$ with an edge of weight $0$ from each node $(\avec{n},\avec{m},t)$ such that $\avec{l}(\avec{n}+t) \neq \emptyset$ and $\avec{m}+t = \avec{\infty}$. The resulting graph is still a DAG, its paths from $\avec{-1}$ to $\avec{f}$ are in one-to-one correspondence with the separating paths $\pi$ in $\mathfrak P \otimes \mathfrak N$, and the weight of such a path is $\dep(\q_\pi)$. 
Thus, if $\avec{f}$ is not reachable from $\avec{-1}$, then $\sepa(E,\Q) = \emptyset$; otherwise, for the separating path $\pi$ underlying a minimum-weight (maximum-weight) path from $\avec{-1}$ to $\avec{f}$, the query $\q_\pi$ is a shortest (respectively, longest) fitting $\Q$-query for $E$.

$(b)$ Let $N_E=\min\{\max\D\mid\D\in E^+\}$. Recall that, for every $\q\in\sepa(E,\Q)$, we have 
$\sig(\q)\subseteq\sigma$ and $\dep(\q)\le N_E$. For
$\q=\rho_0\op_1\rho_1\dots\op_n\rho_n$ in normal form, let
$\Phi(\q)=\dep(\q)+\sum_{i=0}^n|\rho_i|+|\{i\in[1,n]\mid\op_i=\nxt\}|$.
One can easily check that $\q\models\q'$ and $\q\not\equiv\q'$ imply $\Phi(\q)>\Phi(\q')$.
Suppose $\q_0\in\sepa(E,\Q)$ (in normal form) is provided by $(a)$. Then, given $\q_k$, compute a
strengthening frontier $\fr_k$ for $\q_k$ in $\Q^\sigma$ using  Theorem~\ref{thm:firstfrontier}
for $\Qpnd$ and $\Qpd$, or an $N_E$-bounded one using 
Theorem~\ref{thm:ninterval} for $\Qint$.
If some $\q'\in\fr_k$ fits $E$, set $\q_{k+1}=\q'$; otherwise, return $\q_k$. Each $\q_k$ fits
$E$ and $\q_{k+1}\models\q_k$, $\q_{k+1}\not\equiv\q_k$, so the procedure stops after at most
$(N_E+1)(|\sigma|+2)$ iterations, each of which takes polynomial time as $\fr_k$ is of polynomial
size and fitting can be checked in polytime (Theorem~\ref{thm:queryanswering}). By the
criterion {\bf (s-frontier)}---which also holds for $N_E$-bounded frontiers since all fitting queries
have depth $\le N_E$---the returned query is in $\sepms(E,\Q)$. A most general fitting query is
computed using the weakening frontiers of Theorems~\ref{thm:secondfrontier}
and~\ref{thm:appendixintsecondfrontier}; now $\Phi$ strictly
decreases, so at most $\Phi(\q_0)$ iterations are needed. Given a fitting query,
this procedure runs in time polynomial in $|E|$.
\end{proof}

Note that if it is known that a fitting query (most general/specific or shortest/longest fitting query) is unique, then the algorithms of Theorem~\ref{th:algs-1} can be used to compute it. However, those algorithms and the underlying representation graphs are not suitable for counting the number of fitting queries and checking uniqueness because $\mathfrak P \otimes \mathfrak N$ for $E$ and $\Q$ gives us only a partial characterisation of fitting queries:
\(
\{\q_\pi \mid \pi \text{ is a separating path in }\mathfrak P \otimes \mathfrak N\} \subseteq \sepa(E,\Q).
\)
For example, for $E^+ = \{ \{A(1), B(1)\} \}$ and $E^- = \{ \{C(0)\} \}$, the graph $\mathfrak P \otimes \mathfrak N$ for $\Qpd$ looks as follows:\\[3pt]
\centerline{
\begin{tikzpicture}[->,thick,node distance=1.8cm, transform shape]
\node[rectangle, label=left:{$\emptyset$}] (s00) {\scriptsize$((0), (0))$};
\node[rectangle, right of = s00, label=right:{\scriptsize$\{A,B\}$}] (s11) {\scriptsize$((1),\avec{\infty})$} edge[above, <-] (s00);

\end{tikzpicture}
}
\\[3pt]
where the unique separating path $\pi$ gives $\q_\pi = \Diamond (A \land B)$. On the other hand, both $\Diamond A$ and $\Diamond B$ are in $\sepa(E,\Qpd )$.

Our aim now is to define a graph that completely characterises the space $\sepa(E,\Q)$ and---similarly to the representations of the maximal common subsequences of a pair of strings from~\cite{conte_et_al:LIPIcs.ISAAC.2023.21}---admits counting as well as some other operations such as random access to the $i$th fitting query with respect to a ranking.

Given $E = (E^+,E^-)$ and $\Q = \Qpnd$, the edge-labelled \emph{representation multigraph} 
$\mathfrak G$ for $E$ and $\Q$ is defined as follows. Its nodes are $(\avec{n}, \avec{m}, t)$, where $\avec{n}$ is from $\mathfrak P$, $\avec{m}$ from $\mathfrak N$, and $0 \leq t \leq \mathsf{dist}(\avec{0}, E^+)$, as well as the new node $\avec{-1}$. 
The edges of $\mathfrak G$ are labelled by a query of the form $\qr = \rho_0 \nxt \rho_1 \dots \nxt \rho_{t}$. 
First, $\mathfrak G$ contains the edge $\avec{-1} \to_{\qr} (\avec{0}, (m_1, \dots, m_{\cm}), t)$ if $\D_j^+, 0 \models \qr$, for all $j \in [1,\cp]$, and either $\rho_t \neq \emptyset$ or $t = 0$; and, for all $j \in [1,\cm]$,  
$$m_j = 
\begin{cases}
0, & \text{ if } \D_j^-, 0 \models \qr,\\
\infty, & \text{ otherwise}.
\end{cases}
$$
%
Then we set $((n_1, \dots, n_{\cp}),(m_1, \dots, m_{\cm}), t) \to_{\qr'} ((n_1', \dots, n_{\cp}'),(m_1', \dots, m_{\cm}'), t')$, for $\qr' = \rho_0 \nxt \rho_1 \dots \nxt \rho_{t'}$, if 
\begin{itemize}
\item[--] either $t' = 0$ or both $\rho_0 \neq \emptyset$ and $\rho_{t'} \neq \emptyset$;

\item[--] $n_j' = \min \{ s > n_j + t \mid \D_j^+, s \models \qr'\}$;
 
\item[--] $m_j' = \min \{ \max \D_j^- \geq s > m_j + t \mid \D_j^-, s \models \qr'\}$ (with $\min \emptyset = \infty$).
\end{itemize} 
In the case $\Q = \Qpd$, both $t$ and $t'$ in the definition above are $0$. We drop them from nodes, writing simply $(\avec{n},\avec{m})$ and $(\avec{n},\avec{m}) \to_{\rho} (\avec{n}',\avec{m}')$. For $\Q = \Qint$, the multigraph $\mathfrak G$ only contains the edges of the form $\avec{-1} \to_{\emptyset} (\avec{0}, \avec{0}, 0)$ and $(\avec{0}, \avec{0}, 0) \to_{\qr'} (\avec{n}', \avec{m}', t')$.  
Finally, to make sure that all separating paths end in a single node, we add to $\mathfrak G$  a fresh \emph{final node} $\avec{f}$ and also, for every edge $\avec{s} \to_{\qr'} (\avec{n}', \avec{\infty}, t')$ with $\qr' \neq \top$, an edge $\avec{s} \to_{\qr'} \avec{f}$.

\begin{example}\label{ex:repr-graph-edge}\em
The multigraph $\mathfrak G$ representing $\Qpd$-queries for $E = (E^+, E^-)$ with $E^+ = \{\D_1^+, \D_2^+\}, E^- = \{\D_1^-, \D_2^-\}$, $\D_1^+ = \{A(0), B(0), A(1), A(2), B(2), C(2)\}$, $\D_2^+ = \{ B(0), C(0), A(1), B(1), C(1)\}$, $\D_1^- = \{B(0)\}$, $\D_2^- = \{A(0), C(1) \}$ is shown below, where $S$ ranges over subsets of $\sigma = \{A,B,C\}$.

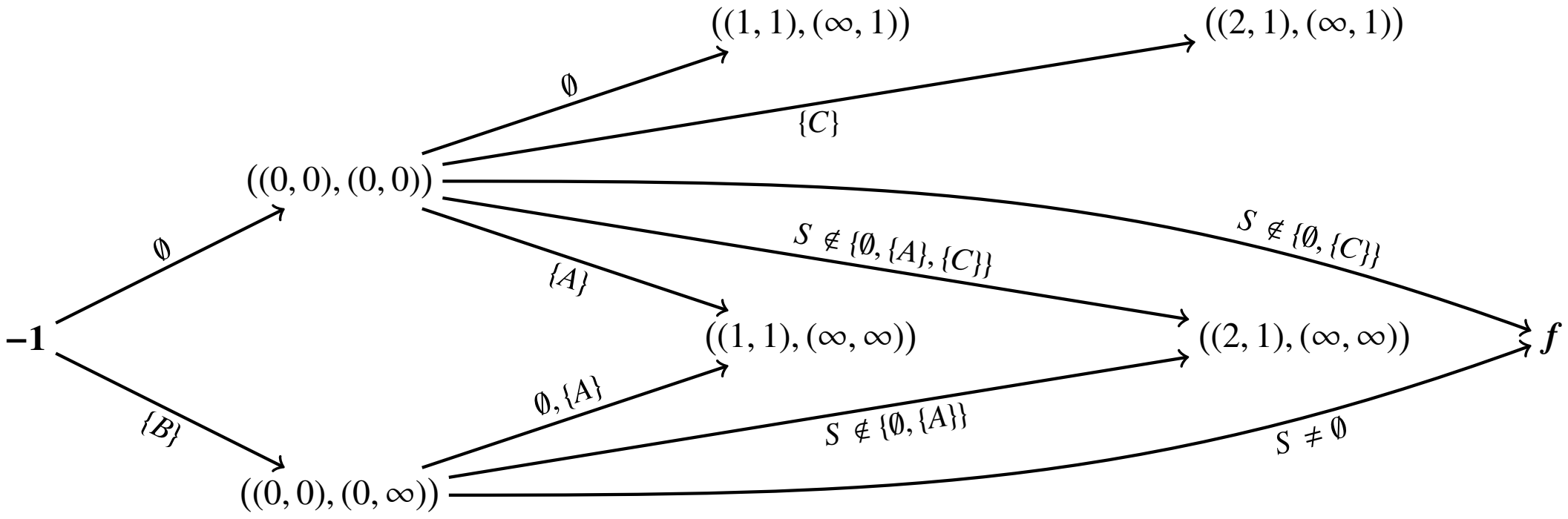
\centerline{
\begin{tikzpicture}[->,thick,
    every node/.style={rectangle, inner sep=2pt},
    lab/.style={font=\footnotesize, inner sep=1.5pt}]
\node (m1) at (0,0) {\small$\avec{-1}$};
\node (a) at (2.8,1.4)  {\small$\big((0,0),(0,0)\big)$};
\node (b) at (2.8,-1.4) {\small$\big((0,0),(0,\infty)\big)$};
\node (c) at (7,2.8)    {\small$\big((1,1),(\infty,1)\big)$};
\node (d) at (7,0)      {\small$\big((1,1),(\infty,\infty)\big)$};
\node (e) at (11.4,2.8) {\small$\big((2,1),(\infty,1)\big)$};
\node (f) at (11.4,0)   {\small$\big((2,1),(\infty,\infty)\big)$};
\node (fin) at (13.6,0) {\small$\avec{f}$};
\draw (m1) -- node[lab, sloped, above] {$\emptyset$} (a);
\draw (m1) -- node[lab, sloped, below] {$\{B\}$} (b);
\draw (a) -- node[lab, sloped, above] {$\emptyset$} (c);
\draw (a) to node[lab, below] {$\{C\}$} (e);
\draw (a) -- node[lab, sloped, below] {$\{A\}$} (d);
\draw (a) -- node[lab, sloped, above, pos=.6] {$S \notin \{\emptyset, \{A\}, \{C\}\}$} (f);
\draw (a) to[out=0, in=160] node[lab, sloped, above, pos=.8] {$S \notin \{\emptyset, \{C\}\}$} (fin);
\draw (b) -- node[lab, sloped, above] {$\emptyset, \{A\}$} (d);
\draw (b) -- node[lab, sloped, below, pos=.6] {$S \notin \{\emptyset, \{A\}\}$} (f);
\draw (b) to[out = 0, in=-160] node[lab, sloped, below, pos=.8] {$S \neq \emptyset$} (fin);
\end{tikzpicture}
}
\textcolor{red}{\qed}
\end{example}

Observe that $\mathfrak G$ has $\textit{poly}(\tpcp\tmcm)$-many nodes, and each node has at most one outgoing edge for each of the at most $(\tp+1)2^{|\sigma|(\tp+1)}$-many labels, each checked in polynomial time, so $\mathfrak G$ can be constructed in time $\textit{poly}(2^{|\sigma|(\tp+1)}\tpcp\tmcm)$.
For a path 
$\pi = \avec{-1} \to_{\qr_0} (\avec{n}_0, \avec{m}_0, t_0) \to_{\qr_1} \dots \to_{\qr_{\ell-1}} (\avec{n}_{\ell-1}, \avec{m}_{\ell-1}, t_{\ell-1}) \to_{\qr_{\ell}} \avec{s}$ in $\mathfrak G$,
where $\avec{s}$ is either $(\avec{n}_{\ell}, \avec{m}_{\ell}, t_{\ell})$ or $\avec{f}$, we take the query $\q_\pi = \qr_0 \Diamond \qr_1 \Diamond \dots \Diamond \qr_\ell$, which is not necessarily in normal form. 
We call a path \emph{separating} if it ends with $\avec{f}$.

In the remainder of this section, we assume that $E = (E^+, E^-)$, $E^+ = \{\D_1^+, \dots, \D_\cp^+\}$, and $E^- = \{\D_1^-, \dots, \D_\cm^-\}$. Also, unless specified otherwise, we assume that $\Q$ is any of $\{ \Qpd, \Qpnd, \Qint \}$. 

\begin{theorem}\label{th:repr-graph}
Let $\mathfrak G$ be the representation multigraph for $E$ and  $\Q$. Then
\begin{itemize}
\item[$(a)$] $\{\q_\pi \mid \pi \text{ is a separating path in }\mathfrak G\} = \sepa(E,\Q)$,

\item[$(b)$] counting $|\sepa(E,\Qpd)|$ can be done in time $\textit{poly}(2^{|\sigma|}\tpcp \tmcm)$\textup{;} for $\Q \in \{\Qint, \Qpnd\}$, counting $|\sepa(E,\Q)|$ can be done in time $\textit{poly}(2^{|\sigma|(\tp+1)}\tpcp\tmcm)$.
\end{itemize}
\end{theorem}
\begin{proof}
For a data instance $\D$ and a query $\q' = \qr_0 \Diamond \qr_1 \dots \Diamond \qr_i$, where each $\qr_k = \rho^k_0 \nxt \rho^k_1 \dots \nxt \rho^k_{t_k}$ contains no $\Diamond$, let $e_\D(\q') = \min \{ s \mid \D \leftarrow_s \q' \} - t_i$, that is, $e_\D(\q')$ is the least point to which a containment witness for $\q_\D$ and $\q'$ maps $\rho^i_0$ (with $e_\D(\q') = \infty$ if there is no such witness).
Clearly, $e_\D(\qr_0)$ is $0$ if $\D, 0 \models \qr_0$ and $\infty$ otherwise. Moreover,
\[
e_\D(\q' \Diamond \qr) = \min \{ s \mid e_\D(\q') + t_i < s \leq \max \D \text{ and } \D, s \models \qr \}
\]
since a containment witness for $\q_\D$ and $\q' \Diamond \qr$ maps $\rho^i_{t_i}$ to a point $\geq e_\D(\q') + t_i$ and the first conjunct of $\qr$ to a later point, and, conversely, a containment witness for $\q_\D$ and $\q'$ mapping $\rho^i_0$ to $e_\D(\q')$ can be extended by mapping $\qr$ to any such $s$.
This is exactly how the nodes along a path of $\mathfrak G$ are defined. So, by induction on $i$, for every path $\avec{-1} \to_{\qr_0} (\avec{n}_0, \avec{m}_0, t_0) \to_{\qr_1} \dots \to_{\qr_i} (\avec{n}_i, \avec{m}_i, t_i)$ in $\mathfrak G$ and every $j$, we have
\begin{equation}
  \label{eq:sat-maps}
  n_{i,j} = e_{\D_j^+}(\qr_0 \Diamond \dots \Diamond \qr_i) \quad \text{and} \quad m_{i,j} = e_{\D_j^-}(\qr_0 \Diamond \dots \Diamond \qr_i), 
\end{equation}
and, conversely, every query $\qr_0 \Diamond \qr_1 \dots \Diamond \qr_i$ whose blocks satisfy the conditions on labels in the definition of $\mathfrak G$ and that holds in every $\D_j^+$ gives rise to such a path.

$(a)$ Let $\pi$ be a separating path whose last edge $\avec{s} \to_{\qr_\ell} \avec{f}$ comes from an edge $\avec{s} \to_{\qr_\ell} (\avec{n}_\ell, \avec{\infty}, t_\ell)$.
By~\eqref{eq:sat-maps}, $\q_\pi$ holds in every $\D_j^+$, as $n_{\ell,j} \neq \infty$, and in no $\D_j^-$, as $m_{\ell,j} = \infty$. It follows from the conditions on labels in the definition of $\mathfrak G$, together with $\qr_\ell \neq \top$, that $\q_\pi \in \sepa(E,\Q)$.
Conversely, let $\q = \qr_0 \Diamond \qr_1 \dots \Diamond \qr_\ell \in \sepa(E,\Q)$, where the blocks $\qr_k$ contain no $\Diamond$.
As $\q$ is in normal form, its blocks satisfy the conditions on labels, and $\qr_\ell \neq \top$, as $\top$ does not fit $E$.
By~\eqref{eq:sat-maps}, we obtain a path ending with an edge $\avec{s} \to_{\qr_\ell} (\avec{n}_\ell, \avec{m}_\ell, t_\ell)$, where $\avec{m}_\ell = \avec{\infty}$ as $\q$ holds in no $\D_j^-$. So $\mathfrak G$ has a separating path $\pi$ ending with $\avec{s} \to_{\qr_\ell} \avec{f}$, and $\q_\pi = \q$.

$(b)$ As the target of an edge of $\mathfrak G$ is determined by its source and label, a separating path $\pi$ is determined by $\q_\pi$.
Together with $(a)$ and the fact that equivalent queries in normal form are equal, this means that $|\sepa(E,\Q)|$ is the number of separating paths in $\mathfrak G$.
As $\mathfrak G$ is acyclic ($\avec{n}$ strictly increases along its edges), this number can be computed by dynamic programming over a topological order~\cite[Section~6.1]{DBLP:books/daglib/0017733}: we process the nodes in an order in which every edge leads from an earlier node to a later one, and set the number of paths from $\avec{-1}$ to a node $\avec{s}$ to be the sum of the numbers of paths from $\avec{-1}$ to $\avec{s}'$ over all edges $\avec{s}' \to_{\qr} \avec{s}$. This uses numbers with polynomially many bits and takes time polynomial in $|\mathfrak G|$.
This gives the bounds in $(b)$, since $\mathfrak G$ can be constructed in time $\textit{poly}(2^{|\sigma|(\tp+1)}\tpcp\tmcm)$, and in time $\textit{poly}(2^{|\sigma|}\tpcp\tmcm)$ for $\Qpd$, where all labels are subsets of $\sigma$.
\end{proof}

Note that, for bounded $|E^+|$ and $|E^-|$, the counting algorithm is still exponential in $|\sigma|$, which is unavoidable unless $\text{FP} = \sharp \PTime$, in view of the $\sharp \PTime$-hardness result of Theorem~\ref{thm:main11}. 
It is also interesting that, for $\Q \in \{\Qint, \Qpnd\}$, counting $|\sepa(E,\Q)|$ remains exponential even for a bounded alphabet $|\sigma|$. We do not know whether this is avoidable.

We now turn to checking $|\sepms(E,\Q)|=1?$ and $|\sepmg(E,\Q)|=1?$. 
Note in passing that $\mathfrak G$ does not represent $\sepms(E,\Q)$ in the same way as it represents $\sepa(E, \Q)$: in Example~\ref{ex:repr-graph-edge}, the separating path $\pi_1 = \avec{-1} \to_{\emptyset} (\avec{0}, \avec{0}) \to_{\{B\}} \avec{f}$ gives rise to $\q_{\pi_1} \not \in \sepms(E,\Qpd)$ because we have $\pi_2 = \avec{-1} \to_{\{B\}} (\avec{0}, (0, \infty)) \to_{\{B\}} \avec{f}$ and $\q_{\pi_2} \models \q_{\pi_1}$. 
Similarly, $\mathfrak G$ does not represent $\sepmg(E,\Q)$.
However, we can still use $\mathfrak G$ to produce the necessary algorithms.
As a straightforward consequence of Theorem~\ref{th:repr-graph} $(a)$ we obtain:

\begin{proposition}\label{th:sepms-unique-crit} 
There exists a unique $\q \in \sepa(E,\Q)$ iff there exists a unique separating path $\pi$ in $\mathfrak G$.
There exists a unique $\q \in \sepms(E,\Q)$ $($or $\q \in \sepmg(E,\Q)$$)$ iff there exists a unique separating path $\pi$ in $\mathfrak G$ such that $\q_\pi \models \q_{\pi'}$ $($respectively, $\q_{\pi'} \models \q_{\pi}$$)$, for any separating path $\pi'$ in $\mathfrak G$, in which case $\q = \q_\pi$.
\end{proposition}
We use this observation to prove the following:
\begin{lemma}\label{th:marking-alg}
Computing a unique $\q \in \sepms(E,\Q)$, or deciding that one does not exist, can be done in time $\textit{poly}(|\mathfrak G|)$. The same holds for $\sepa(E,\Q)$ and $\sepmg(E,\Q)$.
\end{lemma}
\begin{proof}
We show that the condition of Proposition~\ref{th:sepms-unique-crit} can be checked in time $\textit{poly}(|\mathfrak G|)$.
We only consider the case of $\q \in \sepms(E,\Q)$, leaving an easy modification for $\q \in \sepa(E,\Q)$ and $\q \in \sepmg(E,\Q)$ to the reader. 
For an edge $\avec{e} = \avec{s} \to_{\qr} \avec{s}'$ in $\mathfrak G$, let $\sepa^{\avec{e}}(E,\Q) = \{\q_\pi \mid \pi \text{ is a path in $\mathfrak G$ ending with }\avec{e} \}$, and let $\sepms^{\avec{e}}(E,\Q)$ be the set of queries $\q_\pi$ in $\sepa^{\avec{e}}(E,\Q)$ such that there exists no different $\q_{\pi'} \in \sepa^{\avec{e}}(E,\Q)$ with a containment witness for $\q_{\pi'}$ and $\q_\pi$. 
Our algorithm marks recursively every edge $\avec{e}$ of $\mathfrak G$ with $\q \in \sepms^{\avec{e}}(E,\Q)$, if $|\sepms^{\avec{e}}(E,\Q)| = 1$, and with $\mathsf{na}$, otherwise.
For each edge $\avec{e} = \avec{-1} \to_{\qr} \avec{s}$, we mark it by $\qr$. 
Take an edge $\avec{e}' = \avec{s} \to_{\qr'} \avec{s}'$, assuming that all the edges $\avec{e} = \avec{s}'' \to_{\qr} \avec{s}$ have already been marked.
Suppose there exists $\avec{e}^*$ among the $\avec{e}$ marked with $\qr_0^* \Diamond \qr_1^* \dots \Diamond \qr_{\ell^*}^*$ satisfying the following condition:
\begin{itemize}
\item[--] for every path $\pi$ in $\mathfrak G$ ending with $\avec{e}'$, there is a containment witness for $\qr_0^* \Diamond \qr_1^* \dots \Diamond \qr_{\ell^*}^* \Diamond \qr'$ and $\q_\pi$.
\end{itemize}  
Then we mark $\avec{e}'$ with $\qr_0^* \Diamond \dots \Diamond \qr_{\ell^*}^* \Diamond \qr'$. We mark $\avec{e}'$ with $\mathsf{na}$ if such an $\avec{e}^*$ does not exist.
The complement of this condition can be checked by an \NL{}-algorithm: guess a path ending with $\avec{e}'$ edge by edge, while running the procedure from the proof of Theorem~\ref{thm:containment} against the fixed query $\qr_0^* \Diamond \qr_1^* \dots \Diamond \qr_{\ell^*}^* \Diamond \qr'$.
As \NL{} is closed under complement, the condition can be checked in time polynomial in $|\mathfrak G|$.
Also, it is readily verified by induction that the mark assigned to each $\avec{e}$ is $\q$ if $\sepms^{\avec{e}}(E,\Q) = \{\q\}$, and $\mathsf{na}$, otherwise.
Finally, if some edge into $\avec{f}$ is marked with $\q^* \neq \mathsf{na}$ such that there is a containment witness for $\q^*$ and $\q_\pi$, for every separating path $\pi$, then $\q^*$ is the unique element of $\sepms(E,\Q)$ by Proposition~\ref{th:sepms-unique-crit} and Lemma~\ref{lem:containment}. 
Otherwise, there is no unique $\q \in \sepms(E,\Q)$ (indeed, if $\pi$ were the separating path given by Proposition~\ref{th:sepms-unique-crit}, ending with $\avec{e}$, then $\sepms^{\avec{e}}(E,\Q) = \{\q_\pi\}$ by Lemma~\ref{lem:containment}, so $\avec{e}$ would be marked with $\q_\pi$).
\end{proof}
%
%
\begin{theorem}\label{th:unique-count-main}
\begin{itemize}
\item[$(a)$] Computing a unique $\q \in \sepmg(E,\Q)$, or deciding that one does not exist, can be done in time $\textit{poly}(2^{|\sigma|(\tp+1)}\tpcp\tmcm)$.
  
\item[$(b)$] Computing a unique $\q \in \sepms(E,\Q)$, or deciding that one does not exist, can be done in time $\textit{poly}(|\sigma|\tpcp\tmcm)$.

\item[$(c)$]  Computing a unique $\q \in \sepa(E,\Q)$ $($$\q \in \short(E,\Q)$,  or $\q \in \lng(E,\Q)$$)$, or deciding that one does not exist, can be done in time $\textit{poly}(|\sigma|\tpcp\tmcm)$.

\item[$(d)$] $|\sepms(E, \Qint)| \leq \textit{poly}(|\sigma|\tpcp\tmcm)$ and counting $|\sepms(E, \Qint)|$ can be done in time $\textit{poly}(|\sigma|\tpcp\tmcm)$.  
\end{itemize}
\end{theorem}
\begin{proof}
The proof of $(a)$ follows immediately from the definition of  $\mathfrak G$ and Lemma~\ref{th:marking-alg}.

$(b)$ Observe that the condition of Proposition~\ref{th:sepms-unique-crit} for $\sepms$ can be simplified as $\avec{s} \to_{\qr} (\avec{n}, \avec{m}, t)$ and $\avec{s} \to_{\qr'} (\avec{n}, \avec{m}, t)$ imply $\avec{s} \to_{\qr \cup \qr'} (\avec{n}, \avec{m}, t)$, where $\qr \cup \qr' = (\rho_0 \cup \rho_0') \nxt (\rho_1 \cup \rho_1') \dots \nxt (\rho_t \cup \rho_t')$, for $\qr = \rho_0 \nxt \rho_1 \dots \nxt \rho_t$ and $\qr' = \rho_0' \nxt \rho_1' \dots \nxt \rho_t'$.
Thus, Proposition~\ref{th:sepms-unique-crit} for $\sepms$ holds with $\mathfrak G^\cup$ in place of $\mathfrak G$, where
\begin{itemize}
\item[--] for each pair of nodes $\avec{s}, (\avec{n}, \avec{m}, t)$ such that $\avec{s} \to_{\qr} (\avec{n}, \avec{m}, t)$, the graph $\mathfrak G^\cup$ contains exactly one edge labelled by the union of all $\qr$ with $\avec{s} \to_{\qr} (\avec{n}, \avec{m}, t)$;

\item[--] for each edge $\avec{s} \to_{\qr} (\avec{n}, \avec{\infty}, t)$ added to $\mathfrak G^\cup$ above, with $\qr \neq \top$, we also add $\avec{s} \to_{\qr} \avec{f}$ to $\mathfrak G^\cup$. 
\end{itemize}
Indeed, by the observation above, every edge of $\mathfrak G^{\cup}$ is an edge of $\mathfrak G$.
Moreover, replacing the labels on a separating path $\pi$ of $\mathfrak G$ by these unions keeps its
nodes, and so yields a separating path $\pi^*$ of $\mathfrak G^{\cup}$ with $\q_{\pi^*} \models \q_\pi$.
Note that $\mathfrak G^{\cup}$ can be constructed in time $\textit{poly}(|\sigma|\tpcp\tmcm)$, so more efficiently than $\mathfrak G$. To explain, let $\avec{s}' = (\avec{n}', \avec{m}', t')$ and let
$\qr_{\avec{s}'} = \avec{l}(\avec{n}', t') \cap \avec{l}(\avec{m}', t')$, with $\cap$ taken componentwise
(see the definition of $\mathfrak P$ and $\mathfrak N$ in Section~\ref{sec:sep-existence}). We claim that $\mathfrak G^{\cup}$ has an edge from
$\avec{s}$ to $\avec{s}'$ iff $\avec{s} \to_{\qr_{\avec{s}'}} \avec{s}'$ in $\mathfrak G$, and this edge is labelled
by $\qr_{\avec{s}'}$. 
Indeed, suppose $\avec{s} \to_{\qr} \avec{s}'$ in $\mathfrak G$ with $\qr = \rho_0 \nxt \rho_1 \dots \nxt \rho_{t'}$. 
Then $\qr$ holds at $n_j'$ in $\D_j^+$, for all $j$, and at $m_j'$ in $\D_j^-$, for all $j$ with $m_j' \neq \infty$, where
$m_j' + t' \leq \max \D_j^-$ because $t' = 0$ or $\rho_{t'} \neq \emptyset$. Hence, $\qr$ is contained componentwise in $\qr_{\avec{s}'}$, and $\qr_{\avec{s}'}$ holds at the same time points. As $\qr_{\avec{s}'}$
holds only where $\qr$ holds, and the conditions on non-empty components carry over, we obtain
$\avec{s} \to_{\qr_{\avec{s}'}} \avec{s}'$ in $\mathfrak G$. 
For given $\avec{s}, \avec{s}'$, $\avec{s} \to_{\qr} \avec{s}'$  is checked in polynomial time. 
(For $\Qint$, the only edge from $\avec{-1}$ remains $\avec{-1} \to_{\emptyset} (\avec{0}, \avec{0}, 0)$.)
Finally, observe that the algorithm of Lemma~\ref{th:marking-alg} can be applied to $\mathfrak G^\cup$ in the same way as to $\mathfrak G$.

$(c)$ It will be convenient to call a path in $\mathfrak G$ \emph{separating} if its last edge is of the form $\avec{s} \to_{\qr} (\avec{n}', \avec{\infty}, t')$ with $\qr \neq \top$; Proposition~\ref{th:sepms-unique-crit} holds with this definition, too.
Thus, there is a unique $\q \in \sepa(E,\Q)$ ($\q \in \short(E,\Q)$ or $\q \in \lng(E,\Q)$) iff $\mathfrak G$ has exactly one separating path (exactly one separating path $\pi$ with $\dep(\q_\pi) = N$, where $N$ is the smallest or, respectively, largest value of $\dep(\q_\pi)$ over all separating paths $\pi$).
Note that $\dep(\q_\pi)$ depends only on the nodes of $\pi$: if they are $\avec{-1}, (\avec{n}_0, \avec{m}_0, t_0), \dots, (\avec{n}_\ell, \avec{m}_\ell, t_\ell)$, then $\dep(\q_\pi) = t_0 + \sum_{i=1}^{\ell} (t_i + 1)$ (cf.\  Theorem~\ref{th:algs-1}(c)).
For $\avec{s}$ and $\avec{s}'$, the labels $\qr$ with $\avec{s} \to_{\qr} \avec{s}'$ form a convex set: if $\qr_1 \subseteq \qr \subseteq \qr_2$ componentwise and $\avec{s} \to_{\qr_i} \avec{s}'$, for $i = 1, 2$, then $\avec{s} \to_{\qr} \avec{s}'$, as the time points where $\qr$ holds lie between those where $\qr_2$ and $\qr_1$ hold.
The greatest element of this set is the label $\qr_{\avec{s}'}$ of the edge from $\avec{s}$ to $\avec{s}'$ in $\mathfrak G^{\cup}$.
Hence, $\qr_{\avec{s}'}$ is the only such label iff $\avec{s} \not\to_{\qr'} \avec{s}'$, for every $\qr'$ obtained from $\qr_{\avec{s}'}$ by dropping an atom, and it is the only such label different from $\top$ iff the same holds for every such $\qr' \neq \top$; both conditions can be checked in time $\textit{poly}(|\sigma|\tpcp\tmcm)$.
Now, for every node $\avec{s}$ and every $d \leq \tp$, we compute, in a topological order~\cite[Section~6.1]{DBLP:books/daglib/0017733}, the number $c(\avec{s}, d)$, capped at $2$, of paths from $\avec{-1}$ to $\avec{s}$ giving a query of depth $d$, where each edge counts with multiplicity $1$ if it has only one label and $2$ otherwise.
By combining these numbers with the last edges of separating paths, where only labels different from $\top$ are counted, we obtain, for each $d$, the number $C(d)$, capped at $2$, of separating paths $\pi$ with $\dep(\q_\pi) = d$.
Then there is a unique $\q \in \sepa(E,\Q)$ iff $C(d) = 1$ for exactly one $d$ and $C(d) = 0$ for all other $d$, and there is a unique $\q \in \short(E,\Q)$ (respectively, $\q \in \lng(E,\Q)$) iff $C(N) = 1$ for the smallest (respectively, largest) $N$ with $C(N) > 0$.
If the answer is positive, the unique query is obtained by following the corresponding path, all of whose edges have only one label.

$(d)$ It follows from the construction above that 
\[
\sepms(E, \Qint) \subseteq \{ \q_\pi \mid \pi = \avec{-1} \to_\emptyset (\avec{0}, \avec{0}, 0) \to_{\qr} \avec{f} \text{ is a separating path in }\mathfrak G^{\cup}\},
\]
and the latter set can be computed in the required time.
It remains to eliminate from this set $\q_\pi \not \in \sepms(E, \Qint)$.
For such elements, there is a different $\q$ in the set with $\q \models \q_\pi$. 
This can be checked in polytime in the size of the set.
\end{proof}
Note that, for $\Qint$, we may assume $\cm = 1$: as shown in the proof of Theorem~\ref{thm:ac0}, the negative examples can be merged into a single one without changing the set of fitting $\Qint$-queries. Hence, the bounds of Theorem~\ref{th:unique-count-main} are polynomial for $\Qint$ whenever $\cp$ is bounded.

It follows from the theorem above that, for bounded $\cp\cm$, computing a unique $\q \in \sepmg(E,\Q)$ still takes exponential time in $|E|$, while for $\sepms(E,\Q)$ it takes polynomial time.
It is open whether the former can be improved in general.
However, we can show that this is indeed the case for $\Qpd$ using a more sophisticated construction.

\begin{theorem}\label{th:qpd-sepmg-unique}
  Computing a unique $\q \in \sepmg(E,\Qpd)$, or deciding that one does not exist, can be done in time $\textit{poly}(|\sigma|\tpcp\tmcm)$.
\end{theorem}

The proof of this result is similar to that for $\sepms(E, \Qpd)$: first, we construct a suitable modification of the  multigraph $\mathfrak G$ in time $\textit{poly}(|\sigma|\tpcp\tmcm)$, and then apply the marking algorithm.
Let graph $\mathfrak G^\cap$ contain the same nodes as $\mathfrak G$ and two types of labelled edges from $\avec{s}$ to $(\avec{n}, \avec{m})$ denoted $\hookrightarrow_\rho$ and $\leadsto_\rho$.
Let $\rho_{\avec{s}, (\avec{n}, \avec{m})} = \bigcap \{\rho \mid \avec{s} \to_{\rho} (\avec{n}, \avec{m})\}$. 
Clearly, for any $\rho' \subseteq \sigma$,
\begin{align}
 \label{eq:intersection1}\rho_{\avec{s}, (\avec{n}, \avec{m})} \models \rho' &\text{ iff }\rho \models \rho', \text{ for each }\avec{s} \to_{\rho} (\avec{n}, \avec{m}).
\end{align}
Set $\avec s\hookrightarrow_{\rho_{\avec s,(\avec n,\avec m)}}(\avec n,\avec m)$ if $\avec{s} \to_{\rho_{\avec{s}, (\avec{n}, \avec{m})}} (\avec{n}, \avec{m})$, and set $\avec{s} \leadsto_{\rho_{\avec s,(\avec n,\avec m)}} (\avec{n}, \avec{m})$ if $\avec{s} \to_\rho (\avec{n}, \avec{m})$, for some $\rho$, and $\avec{s} \not \to_{\rho_{\avec{s}, (\avec{n}, \avec{m})}} (\avec{n}, \avec{m})$.
Note that there cannot be both $\hookrightarrow$- and $\leadsto$-edges from $\avec{s}$ to $(\avec{n}, \avec{m})$. 
To illustrate, let $E = (E^+, E^-)$ with $E^+ = \{\D_1^+\}$ and $E^- = \{ \mathcal D_1^-, \mathcal D_2^-\}$ be as in the picture below. Then we have $((0), (0, 0)) \hookrightarrow_\emptyset ((1), (1, 1))$ and $((0), (0, 0)) \leadsto_{\emptyset} ((1), (2, 1))$. \\
\centerline{
\begin{tikzpicture}[nd/.style={draw,thick,circle,inner sep=0pt,minimum size=1.5mm,fill=white},xscale=1]
\draw[thick,gray,-] (0,0) -- (1,0);

\node at (-.5,0) {$\mathcal D_1^+$};

\slin{0,0}{}{\scriptsize$0$};
\slin{1,0}{\scriptsize$\quad \quad A,B,C, D$}{\scriptsize$1$};
\end{tikzpicture}
\begin{tikzpicture}[nd/.style={draw,thick,circle,inner sep=0pt,minimum size=1.5mm,fill=white},xscale=1]
\draw[thick,gray,-] (0,0) -- (2,0);

\node at (-.5,0) {$\mathcal D_1^-$};
\slin{0,0}{}{\scriptsize$0$};
\slin{1,0}{\scriptsize$A$}{\scriptsize$1$};
\slin{2,0}{\quad\scriptsize$A, B, C$}{\scriptsize$2$};
\end{tikzpicture}
\
\begin{tikzpicture}[nd/.style={draw,thick,circle,inner sep=0pt,minimum size=1.5mm,fill=white},xscale=1]
\draw[thick,gray,-] (0,0) -- (1,0);

\node at (-.5,0) {$\mathcal D_2^-$};

\slin{0,0}{}{\scriptsize$0$};
\slin{1,0}{\scriptsize$A,B,C$}{\scriptsize$1$};
\end{tikzpicture}
}\\
Observe that if $C$ were removed from $\mathcal D_1^-$ and $\D_2^-$, then we would have $((0), (0, 0)) \hookrightarrow_{\{ B \}} ((1), (2, 1))$.

A \emph{path} in $\mathfrak G^\cap$ is a sequence of the form 
\begin{equation}\label{eq:sep-pi-cap}
  \pi = \avec{-1} \Rightarrow_{\rho_0} (\avec{n}_0, \avec{m}_0) \Rightarrow_{\rho_1} \dots \Rightarrow_{\rho_{\ell-1}} (\avec{n}_{\ell-1}, \avec{m}_{\ell-1}) \Rightarrow_{\rho_{\ell}} (\avec{n}_{\ell}, \avec{m}_{\ell}),
\end{equation}

\noindent with $\Rightarrow_{\rho_i} \in \{ \hookrightarrow_{\rho_i}, \leadsto_{\rho_i}\}$. 
Such a path $\pi$ is \emph{separating} if $\avec{m}_\ell= \avec{\infty}$ and $\avec{l}(\avec{n}_\ell) \ne \emptyset$.
For a path in $\mathfrak G^{\cap}$, we define the query $\q_\pi = \rho_0 \Diamond \dots \Diamond \rho_{\ell-1} \Diamond \tau_\ell$ (not necessarily in normal form), where $\tau_\ell = \avec{l}(\avec{n}_\ell)$ if $\Rightarrow_{\rho_\ell} = \hookrightarrow_{\emptyset}$, and $|\avec{l}(\avec{n}_\ell)| =1$, and $\tau_\ell = \rho_\ell$, otherwise. 
The following is proved in \ref{app:most-gen}:
\begin{lemma}\label{th:most-gen-poly}
A query $\q \in \Qpd$ is the unique element of $\sepmg(E,\Qpd)$ iff $\q = \q_{\pi}$, for a separating path $\pi$ of the form~\eqref{eq:sep-pi-cap} in $\mathfrak G^{\cap}$ containing only $\hookrightarrow$-edges, such that $\rho_\ell = \emptyset$ implies $|\avec{l}(\avec{n}_\ell)| =1$, and there is a containment witness for $\q_{\pi'}$ and  $\q_{\pi}$, for each separating path $\pi'$ in $\mathfrak G^{\cap}$.
\end{lemma}

We now explain how, given $\avec{s}$ and $\avec{s}' = (\avec{n}', \avec{m}')$, to compute $\rho_{\avec{s}, \avec{s}'}$ and the type of edge between them. For a data instance $\D$ and $x \leq \max \D$, let $\D(x) = \{A \mid A(x) \in \D\}$.
Unfolding the definition of the edges of $\mathfrak G$, we have $\avec{s} \to_\rho \avec{s}'$ iff $\rho \subseteq U$ and $\rho \not\subseteq X$ for all $X \in \mathcal X$, where
$U = \bigcap_{j} \D_j^+(n_j') \cap \bigcap_{m_j' \neq \infty} \D_j^-(m_j')$ (cf.\ the labels of $\mathfrak G^\cup$) and $\mathcal X$ consists of the sets that $\rho$ has to skip:
for $\avec{s} = (\avec{n}, \avec{m})$, these are $\D_j^+(x)$ with $n_j < x < n_j'$, $\D_j^-(x)$ with $m_j < x < m_j'$ if $m_j' \neq \infty$, and $\D_j^-(x)$ with $m_j < x \leq \max \D_j^-$ if $m_j \neq \infty = m_j'$;
for $\avec{s} = \avec{-1}$, these are $\D_j^-(0)$ with $m_j' = \infty$.
As $\rho \subseteq U$, we have $\rho \not\subseteq X$ iff $\rho \cap (U \setminus X) \neq \emptyset$. Thus, the labels of the edges from $\avec{s}$ to $\avec{s}'$ are exactly the subsets of $U$ intersecting every set in $\mathcal Y = \{U \setminus X \mid X \in \mathcal X\}$; in particular, such edges exist iff $\emptyset \notin \mathcal Y$. It follows that
\[
\rho_{\avec{s}, \avec{s}'} = \bigcup \{ Y \in \mathcal Y \mid |Y| = 1 \}.
\]
Indeed, if $\{A\} \in \mathcal Y$, then every label contains $A$; otherwise, $U \setminus \{A\}$ is a label.
Moreover, $\avec{s} \hookrightarrow_{\rho_{\avec{s}, \avec{s}'}} \avec{s}'$ if $\rho_{\avec{s}, \avec{s}'}$ intersects every $Y \in \mathcal Y$, and $\avec{s} \leadsto_{\rho_{\avec{s}, \avec{s}'}} \avec{s}'$ otherwise.
As $|\mathcal X| \leq \cp(\tp+1) + \cm(\tm+1)$, this can be done in time polynomial in $|\sigma|$ and the size of $E$, and so $\mathfrak G^\cap$ can be constructed in time $\textit{poly}(|\sigma|\tpcp\tmcm)$.

To complete the proof of Theorem~\ref{th:qpd-sepmg-unique}, it remains to apply the marking algorithm from  Lemma~\ref{th:marking-alg} to $\mathfrak G^\cap$. The details are straightforward and left to the reader.


\section{A Glimpse at SAT Encodings}\label{sec:sat}

Most of our lower-bound proofs were obtained by reductions from SAT-related problems, such as SAT, $\sharp$SAT, \textsc{UniqueSAT}, and the minimum- and maximum-cardinality variants of SAT. In this section, we briefly explore reductions in the opposite direction, encoding fitting problems as propositional satisfiability problems, with the aim of outlining a promising direction for future research. This approach complements the graph-based algorithms developed in Section~\ref{algs}. Recall that, by Theorem~\ref{thm:NPforthree}, deciding whether $\sepa(E,\Qpd) \neq \emptyset$ is $\NP$-complete when the number of examples is unbounded. Theorems~\ref{thm:ptimeproofs1} and~\ref{th:algs-1} provide graph-based algorithms for deciding fitting existence and constructing fitting queries, with running time exponential in the number of examples. Although these algorithms yield optimal complexity bounds when the number of examples is bounded and may be preferable in practice for small example sets, SAT-based encodings offer an alternative for handling larger example sets by exploiting existing SAT solvers. To illustrate this approach, we present an encoding of fitting existence for $\Qpd$, leaving a systematic investigation of SAT-based techniques for analysing the fitting space and their practical performance to future work.

Let $E = (E^+, E^-)$, $\sigma = \sig(E)$, and $N = \min\{\max \D \mid \D \in E^+\}$. Recall that $\dep(\q) \leq N$, for every $\q \in \sepa(E,\Qpd)$.
To obtain a uniform representation of queries of potentially different temporal depths, we represent each query $\q = \rho_0 \Diamond \rho_1  \dots \Diamond \rho_k$ in normal form, for $k \leq N$, by $\rho_0 \Diamond \rho_1  \dots \Diamond \rho_N$ with the `padding' $\rho_{k+1} = \dots = \rho_N = \top$. Although the resulting query need not be in normal form, it is equivalent to $\q$.
We use the following propositional variables:
\begin{itemize}
\item[--] $x_{i,A}$, for $0 \leq i \leq N$ and $A \in \sigma$, indicating that $A \in \rho_i$;

\item[--] $u_i$, for $1 \leq i \leq N$, indicating that $i \leq k$, that is, position $i$ belongs to the original query rather than its padding;

\item[--] $r^\D_{i,t}$, for $\D \in E^+ \cup E^-$, $0 \leq i \leq N$, and $0 \leq t \leq \max \D$, indicating that $\D \leftarrow_t \rho_0 \Diamond \dots \Diamond \rho_{\min\{i,k\}}$ (see the proof of Lemma~\ref{lem:sep-bounded-diamond-prod} for the definition of $\leftarrow_t$).
\end{itemize}
For $\D = \delta_0 \dots \delta_{\max \D}$ and $i,t$ as above, let $\textsc{match}^\D_{i,t}$ abbreviate the formula $\bigwedge_{A \in \sigma \setminus \delta_t} \neg x_{i,A}$, expressing that $\rho_i \subseteq \delta_t$.
The encoding comprises the following constraints, where we adopt the conventions $u_{N+1} = \bot$ and $r^\D_{i,-1} = \bot$. The first three constraints ensure that the variables $x_{i,A}$ and $u_i$ encode a padded query in normal form up to its padding. The next two recursively define the values of the $r^\D_{i,t}$, while the last two enforce the fitting conditions:
\begin{itemize}
\item[--] $u_{i+1} \to u_i$, for $1 \leq i < N$;

\item[--] $u_i \land \neg u_{i+1} \to \bigvee_{A \in \sigma} x_{i,A}$, for $1 \leq i \leq N$;

\item[--] $x_{i,A} \to u_i$, for $1 \leq i \leq N$ and $A \in \sigma$;

\item[--] $r^\D_{0,t} \leftrightarrow \textsc{match}^\D_{0,0}$, for $\D \in E^+ \cup E^-$ and $0 \leq t \leq \max \D$;

\item[--] $r^\D_{i,t} \leftrightarrow \big(u_i \land (r^\D_{i,t-1} \lor (r^\D_{i-1,t-1} \land \textsc{match}^\D_{i,t}))\big) \lor \big(\neg u_i \land r^\D_{i-1,t}\big)$, for $\D \in E^+ \cup E^-$, $1 \leq i \leq N$, and $0 \leq t \leq \max \D$;

\item[--] $r^\D_{N,\max \D}$, for $\D \in E^+$;

\item[--] $\neg r^\D_{N,\max \D}$, for $\D \in E^-$.
\end{itemize}
Let $\varphi_E$ be the conjunction of these constraints. It is readily seen that $\varphi_E$ is satisfiable iff $\sepa(E,\Qpd) \neq \emptyset$. Moreover, a fitting query can be extracted directly from any satisfying assignment: taking $k = \max\{i \mid u_i \text{ is true}\}$ ($k = 0$ if no such $i$ exists) and $\rho_i = \{A \in \sigma \mid x_{i,A} \text{ is true}\}$, we obtain $\q = \rho_0 \Diamond \rho_1 \Diamond \dots \Diamond \rho_k \in \sepa(E,\Qpd)$. Conversely, every query in $\sepa(E,\Qpd)$ determines a unique assignment to the variables $x_{i,A}$ and $u_i$, which extends uniquely to a satisfying assignment for $\varphi_E$ by the recursive constraints on the $r^\D_{i,t}$. Thus, the encoding establishes a one-to-one correspondence between the satisfying assignments for $\varphi_E$ and the queries in $\sepa(E,\Qpd)$, providing a parsimonious reduction from fitting counting to $\sharp$SAT.

We extend $\varphi_E$ to a formula $\varphi_E^{\it mg}$ whose satisfying assignments correspond precisely to the queries in $\sepmg(E,\Qpd)$. By {\bf (w-frontier)} in Section~\ref{sec:frontiers}, a query $\q \in \sepa(E,\Qpd)$ is most general iff every query obtained from $\q$ by one of the following weakening operations holds in some $\D \in E^-$:
\begin{itemize}
	\item[(1)] drop some $A$ from some $\rho_i$, for $0 \leq i \leq k$;
	\item[(2)] delete some $\rho_{i-1} = \top$, for $2 \leq i \leq k$ (that is, replace $\Diamond(\top \land \Diamond \q_i)$ by $\Diamond \q_i$).
\end{itemize}
To illustrate how these conditions can be encoded, we consider operation (1) for $i < k$. The case $i = k$ (where the resulting query may end with $\top$) and operation (2) can be handled analogously.

Let $0 \leq i < N$ and $A \in \sigma$, and suppose that $\q'$ is obtained from $\q$ by dropping $A$ from $\rho_i$, where $i < k$. For every $\D \in E^-$, we introduce fresh variables $r^{\D,i,A}_{j,t}$, for $0 \leq j \leq N$ and $0 \leq t \leq \max \D$, and use the same recursive constraints as for the variables $r^\D_{j,t}$, except that $\textsc{match}^\D_{i,t}$ is replaced by $\bigwedge_{B \in \sigma \setminus (\delta_t \cup \{A\})} \neg x_{i,B}$. Thus, $r^{\D,i,A}_{N,\max \D}$ expresses that $\D, 0 \models \q'$. To ensure that the resulting query holds in at least one negative example whenever the weakening operation is applicable, we add the constraints
\[
x_{i,A} \land u_{i+1} \to \bigvee_{\D \in E^-} r^{\D,i,A}_{N,\max \D}, \quad \text{for $0 \leq i < N$ and $A \in \sigma$.}
\]
The antecedent expresses that $A \in \rho_i$ and $i < k$. Let $\varphi_E^{\it mg}$ be the conjunction of $\varphi_E$, the constraints introduced above, and the analogous constraints for $i = k$ and operation (2). Since the values of all newly introduced variables are uniquely determined by those of the $x_{i,A}$ and $u_i$, the encoding preserves the one-to-one correspondence, now between the satisfying assignments of $\varphi_E^{\it mg}$ and the queries in $\sepmg(E,\Qpd)$.

A formula $\varphi_E^{\it ms}$ encoding the queries in $\sepms(E,\Qpd)$ can be constructed analogously using {\bf (s-frontier)} and the strengthening frontier given by operations 1, 2 and 4 of Theorem~\ref{thm:firstfrontier}. Since every query in this frontier entails $\q$, it is false in all examples in $E^-$. Thus, it suffices to impose the condition that, whenever a strengthening operation is applicable to $\q$, the resulting query fails to hold in at least one positive example.

These encodings yield polynomial-time parsimonious reductions from the corresponding fitting existence, counting, and uniqueness problems to SAT, $\sharp$SAT, and \textsc{UniqueSAT}, respectively, thus providing alternative proofs of the respective complexity upper bounds in Tables~\ref{T:sep-existence} and~\ref{count-T}.

The problems of computing and counting shortest and longest fitting queries can also be addressed within this framework by reducing them to cardinality optimisation and counting problems for satisfying assignments. To this end, for every variable $v$ of $\varphi_E$ other than $u_1, \dots, u_N$, we introduce a fresh variable $\bar v$ and add the constraint \mbox{$v \leftrightarrow \neg \bar v$}. The resulting formula has exactly as many satisfying assignments as $\varphi_E$, but each assignment makes exactly $M + \dep(\q)$ variables true, where $M$ is the number of variables of $\varphi_E$ other than $u_1, \dots, u_N$ and $\q$ is the fitting query encoded by the assignment. Consequently, the cardinality-minimal and cardinality-maximal satisfying assignments correspond precisely to the shortest and longest fitting queries, respectively. This gives parsimonious reductions from the corresponding counting problems to $\sharp\textsc{Min-Card-Sat}$ and $\sharp\textsc{Max-Card-Sat}$.

Overall, the graph-based algorithms of Section~\ref{algs} and the propositional encodings outlined here offer two complementary approaches to the computational analysis of the fitting space. While the former are attractive when the number of examples is small, the latter enable us to exploit the considerable advances in SAT solving~\cite{DBLP:series/faia/336}, model counting~\cite{DBLP:conf/sat/Thurley06,DBLP:conf/ijcai/LagniezM17}, and MaxSAT solving~\cite{DBLP:journals/jsat/IgnatievMM19}. The encoding techniques can also be extended to fitting problems for $\Qpnd$ and $\Qint$, although the encodings of extremal fitting queries are likely to be more involved. We leave a systematic development of these encodings and an experimental investigation to future work.

\section{Conclusions and Future Work}\label{sec:conc}

In this article, we have investigated the structure of the space of fitting temporal path queries and established tight complexity bounds for most of the associated existence, verification, uniqueness, and counting problems. We have also outlined two alternative approaches to implementing algorithms for these problems. Our results suggest several directions for future research.

First, a number of technical questions remain open. These include the exact complexity of query containment and evaluation for path $\Diamond$-queries, which lies between $\text{AC}^0$ and $\LogSpace$, and the entries left open in Table~\ref{count-T}. Of particular interest is whether our graph representation of the fitting space can be adapted to represent precisely the most specific or the most general fitting queries. Such representations would not only help settle the remaining complexity questions but also support efficient access to, and enumeration of, extremal fitting queries. Another challenge is to establish completeness results for the complexity class $\textsc{U}{\cdot}\textsc{OptP}[\log n]$ introduced in this article and to clarify its relationship with other complexity classes.

Second, a natural next step is to extend our investigation to more expressive temporal query languages. We have already obtained a number of results for branching queries, that is, conjunctive temporal queries without the path restriction, which will be reported elsewhere. Branching $\Diamond$-queries are particularly amenable to analysis because every such query is equivalent to a conjunction of path $\Diamond$-queries of polynomial total size~\cite{DBLP:conf/ijcai/JungRWZ24}. However, even with this property, the strengthening frontiers do not behave in the same way as for path queries and become exponential. With the next-time operator this property is lost, and even query containment becomes $\NP$-complete~\cite{DBLP:conf/dlog/JungRWZ25}. Queries with the until operator pose further challenges, even for path queries, as many of the structural properties and algorithmic techniques developed here may no longer apply~\cite{DBLP:conf/ijcai/FortinKRSWZ23}.

Third, from a practical perspective, we plan to evaluate experimentally both the graph-based algorithms and the SAT-based approach outlined in this article. In particular, it would be interesting to identify which characteristics of example sets and query languages favour one approach over the other, and to investigate how the two approaches could be combined to explore fitting spaces effectively.

Finally, we intend to explore the implications of our results for learning temporal queries from examples, in particular for active learning and unique characterisability. Rather than analysing the fitting space for a fixed set of examples, the aim here is to construct or select examples that progressively narrow down the fitting space until the intended query is uniquely determined. Results such as those in~\cite{DBLP:conf/ijcai/FunkJL22,DBLP:journals/tods/CateD22} suggest that strengthening and weakening frontiers will play a central role here, both in constructing distinguishing examples and in guiding the selection of informative examples during active learning.

\section*{Acknowledgements}
We would like to thank Jean Christoph Jung, Marie Fortin, Boris Konev, and Yury Savateev, with whom we have collaborated on closely related topics and whose ideas have significantly influenced this article.

\section*{Declaration of generative AI and AI-assisted technologies in the manuscript preparation process}
During the preparation of this work, the authors used ChatGPT and Claude  in order to proofread and check the correctness of results. After using these tools, the authors reviewed and edited the content as needed and take full responsibility for the content of the published article.

\bibliographystyle{elsarticle-num-names}
\bibliography{LTL,local,bib}



\appendix
\setcounter{figure}{0}

\section{Proof of Theorem~\ref{Optc-nxt} $(a)$}\label{app:optc}

\noindent
\textbf{Theorem~\ref{Optc-nxt}.} $(a)$ \emph{Counting $\lng(E, \Qint)$ or $\short(E, \Qint)$ is $\OptP$-complete when $|E^{+}|$ is unbounded.}

\begin{proof}
The upper bound follows from the proof of Theorem~\ref{Optc}. 
The lower bound for $\lng(E, \Qint)$ is shown by a parsimonious reduction from $\sharp \textsc{Max-Card-Sat}$. Let $\varphi$ be a CNF  with variables $X_0, \dots, X_n$ and the clauses numbered from $0$ to $m$. 
To describe the construction, we require some new notation. 
Given an assignment $\mathfrak a$, let $h(\mathfrak a)$ be the cardinality of $\mathfrak a$, $h(\mathfrak a, 0) = 0$ and  $h(\mathfrak a, i) = \mathfrak a(X_0) + \mathfrak a(X_1) + \dots + \mathfrak a(X_{i-1})$, for $i >0$.
Similarly to the proof for bounded $|E^-|$, we use queries $\q_{\mathfrak a} \in \Qint$ representing the assignments $\mathfrak a$ satisfying $\varphi$ so that $(a)$ holds---here and below we refer to the statements $(a)$--$(d)$ from the proof of Theorem~\ref{Optc}.
However, the construction of $\q_{\mathfrak a}$ is different. To encode $\mathfrak a$, we use the atoms $B$ (for begin), $Z$ (for end), $T_{i, w}, F_{i, w}$, $0 \leq w \leq i \leq n$, to say that $X_i$ is set to true ($T$) or false ($F$) in $\mathfrak a$ and that $h(\mathfrak a, i) = w$.
We also use $H_w$, $1 \leq w \leq n+1$, to represent $h(\mathfrak a)$ in a way that becomes clear below. Given $\mathfrak a$, we set
\begin{equation}\label{eq:qintoptp0}
\q_{\mathfrak a}= \Diamond B \nxt V_{0, h(\mathfrak a, 0)} \nxt V_{1, h(\mathfrak a, 1)} \nxt \dots \nxt V_{n, h(\mathfrak a, n)} \nxt H_{h(\mathfrak a)} \nxt H_{h(\mathfrak a)-1} \nxt \dots \nxt H_{1} \nxt Z,
\end{equation}
where $V_{i,w} = T_{i, w}$ if $\mathfrak a(X_i) = 1$, and $V_{i,w} = F_{i, w}$ if $\mathfrak a(X_i) = 0$.
For example, for $n = 2$ and $\mathfrak a$ with $\mathfrak a(X_0) = \mathfrak a(X_2) = 1$, $\mathfrak a(X_1) = 0$, we have $\q_{\mathfrak a} =\Diamond B \nxt T_{0,0}\nxt F_{1,1} \nxt T_{2,1} \nxt H_2 \nxt H_1 \nxt Z$.
It is readily verified that $(a)$ holds.
The longest $\q_{\mathfrak a}$ has $\dep(\q_{\mathfrak a}) = (n+1) + (n+1)+2$. Let $N = (n+1) + (n+1)+3$ and $\q_{\mathfrak a} = \Diamond \q_{\mathfrak a}'$. Observe that $\q_{\mathfrak a}'$ has only $\nxt$,  so we can treat it as a data instance $\D_{\mathfrak a}$ in the obvious way.

To construct $E$, we require the following notation.
Given data instances $\D = \delta_0 \delta_1 \dots \delta_k$ and $\D' = \delta_0' \delta_1' \dots \delta_{k'}'$, let $\D \cup \D' = (\delta_0 \cup \delta_0') (\delta_1 \cup \delta_1') \dots (\delta_l \cup \delta_l') \qr$, where $l = \min \{k, k'\}$, $\qr = \delta_{l+1} \dots \delta_{k}$ if $k > l$, $\qr = \delta_{l+1}' \dots \delta_{k'}'$ if $k' > l$,  and $\qr = \varepsilon$ if $k = k'$.
Now, let
\begin{multline*}
\D = \delta_0 \delta_1 \dots \delta_{n+1} \delta_{n+2} \delta_{n+3} \dots \delta_{2n+2} \delta_{2n+3} = \{B\} \{T_{0,w'}, F_{0,w'} \mid w' \leq 0\} \{T_{1,w'}, F_{1,w'} \mid w' \leq 1\} \dots \\ \{T_{n,w'}, F_{n,w'} \mid w' \leq n\} 
\{H_{n+1}, H_n, \dots, H_1, Z\} \{H_{n}, H_{n-1}, \dots, H_1, Z\} \dots \{H_1, Z\} \{Z\}.
\end{multline*}
Observe that
\begin{equation}\label{eq:qintoptp1}
\D = \bigcup\{\D_{\mathfrak a} \mid \mathfrak a \text{ an assignment}\}.	
\end{equation}
For $0 \leq i \leq n$, let $\D_{i}^{>} = \delta_{i+2} \dots \delta_{2n+3}$, $\D_{i}^{\leq} = \delta_0 \delta_1 \dots \delta_{i} \delta_{i+1}$, and $\D_{i}^{<} = \delta_0 \delta_1 \dots \delta_{i}$.
We define $\qr^+_{i,w}$ and $\qr^-_{i,w}$, for $0 \leq w \leq i \leq n$, recursively by taking $\qr^+_{0,0} = \{B\} \{T_{0,0}\}$, $\qr^+_{1,0}= \{B\} \{F_{0,0}\} \{T_{1,0}\}$, $\qr^-_{0,0} = \{B\} \{F_{0,0}\}$, $\qr^-_{1,0}= \{B\} \{F_{0,0}\} \{F_{1,0}\}$, and $\qr^+_{i,w} = \qr^+_{i-1,w-1} \{T_{i,w}\} \cup \qr^-_{i-1,w} \{T_{i,w}\}$.
Then $\qr^-_{i,w}$ is defined analogously with $\{F_{i,w}\}$ in place of $\{T_{i,w}\}$.
Intuitively, $\qr^+_{i,w}$ ($\qr^-_{i,w}$) is the union of the ($(i+1)$-prefixes of encodings of) assignments $\mathfrak a$ to $i$ variables with $h(\mathfrak a, i)=w$ setting $X_i$ to true (respectively, to false), i.e.,
\begin{equation}\label{eq:qintoptp2}
  \qr^+_{i,w} = (\textstyle\bigcup\{\D_{\mathfrak a} \mid \mathfrak a(X_i) = 1, h(\mathfrak a, i)=w\})^{\leq i}, \quad \quad \qr^-_{i,w} = (\textstyle\bigcup\{\D_{\mathfrak a} \mid \mathfrak a(X_i) = 0, h(\mathfrak a, i)=w\})^{\leq i}.
\end{equation}
It is important to observe that, for $0 \leq j < i \leq n$,
\begin{equation}\label{eq:qintoptp3}
 T_{j,w'}(j+1) \in \qr^+_{i,w} \text{ iff there exists } \mathfrak a \text{ with } \mathfrak a(X_j) = 1, h(\mathfrak a, j) = w', \mathfrak a(X_i) = 1, h(\mathfrak a, i) = w 
\end{equation}
and analogously for $F_{j,w'}(j+1)$ in place of $T_{j,w'}(j+1)$ and $\qr^-_{i,w}$ in place of $\qr^+_{i,w}$.
Now, for $0 \leq i \leq n$, define
\[
\mathcal C^+_i = \emptyset \qr^+_{i, 0} \D^>_i \emptyset^N \qr^+_{i, 1} \D^>_i \dots \emptyset^N \qr^+_{i, i} \D^>_i \emptyset^N \ \ \qr^-_{i, 0} \D^>_i \emptyset^N \qr^-_{i, 1} \D^>_i \dots \emptyset^N \qr^-_{i, i} \D^>_i.
\]
Intuitively, each $\mathcal C_i^+$ contains $(i+1)+(i+1)$-many `windows' separated by $\emptyset^N$. For $n =3$ and $i=2$, it is shown in Fig.~\ref{fig:opt-c-examp}.
\begin{figure}[tbp]
\tikzset{
    position label/.style={
       below = 3pt,
       text height = 1.5ex,
       text depth = 1ex
    },
   brace/.style={
     decoration={brace, mirror},
     decorate
   }
}
\newcommand{\win}[5]{%
  \begin{scope}[yshift=#1]
    \draw[thick,gray,-] (-0.2,0) -- (11,0);
    \slin{0,0}{\scriptsize$B$}{}
    \slin{1.2,0}{\scriptsize #3}{}
    \slin{2.4,0}{\scriptsize #4}{}
    \slin{3.6,0}{\scriptsize \bf #5}{}
    \slin{4.8,0}{\scriptsize\shortstack{$T_{3,0},F_{3,0}$\\$T_{3,1},F_{3,1}$\\$T_{3,2},F_{3,2}$\\$T_{3,3},F_{3,3}$}}{}
    \slin{6,0}{\scriptsize\shortstack{$H_4$\\$H_3$\\$H_2$\\$H_1$\\$Z$}}{}
    \slin{7.2,0}{\scriptsize\shortstack{$H_3$\\$H_2$\\$H_1$\\$Z$}}{}
    \slin{8.4,0}{\scriptsize\shortstack{$H_2$\\$H_1$\\$Z$}}{}
    \slin{9.6,0}{\scriptsize\shortstack{$H_1$\\$Z$}}{}
    \slin{10.8,0}{\scriptsize$Z$}{}
    \draw [brace, gray] (0,-.2) -- node [below = 0.1, pos=0.5] {\scriptsize #2} (10.8,-0.2);
  \end{scope}}

\centering
\begin{tikzpicture}

  \draw[thick,gray,-]  (-1.2,0) -- (-.2,0);
  \slin{-1,0}{\scriptsize$\emptyset$}{}; 
  \win{0cm}{$\qr^+_{2,0}\,\D^{>}_2$}{$F_{0,0}$}{$F_{1,0}$}{$T_{2,0}$}
  \draw[thick,gray,dotted] (11,0) -- (13,0);
  \draw [brace, gray] (11,-.2) -- node [below = 0.1, pos=0.5] {\scriptsize $\emptyset^N$} (13,-0.2);

  \draw[thick,gray,dotted]  (-1,-2.5) -- (-.2,-2.5);
  \win{-2.5cm}{$\qr^+_{2,1}\,\D^{>}_2$}{$T_{0,0},F_{0,0}$}{$T_{1,0},F_{1,1}$}{$T_{2,1}$}
  \draw[thick,gray,dotted] (11,-2.5) -- (13,-2.5);
  \draw [brace, gray] (11,-2.7) -- node [below = 0.1, pos=0.5] {\scriptsize $\emptyset^N$} (13,-2.7);

  \draw[thick,gray,dotted]  (-1,-5) -- (-.2,-5);
  \win{-5cm}{$\qr^+_{2,2}\,\D^{>}_2$}{$T_{0,0}$}{$T_{1,1}$}{$T_{2,2}$}
  \draw[thick,gray,dotted] (11,-5) -- (13,-5);
  \draw [brace, gray] (11,-5.2) -- node [below = 0.1, pos=0.5] {\scriptsize $\emptyset^N$} (13,-5.2);

  \draw[thick,gray,dotted]  (-1,-7.5) -- (-.2,-7.5);
  \win{-7.5cm}{$\qr^-_{2,0}\,\D^{>}_2$}{$F_{0,0}$}{$F_{1,0}$}{$F_{2,0}$}
  \draw[thick,gray,dotted] (11,-7.5) -- (13,-7.5);
  \draw [brace, gray] (11,-7.7) -- node [below = 0.1, pos=0.5] {\scriptsize $\emptyset^N$} (13,-7.7);

  \draw[thick,gray,dotted]  (-1,-10) -- (-.2,-10);
  \win{-10cm}{$\qr^-_{2,1}\,\D^{>}_2$}{$T_{0,0},F_{0,0}$}{$T_{1,0},F_{1,1}$}{$F_{2,1}$}
  \draw[thick,gray,dotted] (11,-10) -- (13,-10);
  \draw [brace, gray] (11,-10.2) -- node [below = 0.1, pos=0.5] {\scriptsize $\emptyset^N$} (13,-10.2);

  \draw[thick,gray,dotted]  (-1,-12.5) -- (-.2,-12.5);
  \win{-12.5cm}{$\qr^-_{2,2}\,\D^{>}_2$}{$T_{0,0}$}{$T_{1,1}$}{$F_{2,2}$}
\end{tikzpicture}
\caption{Data instances $\mathcal C_i^+$ for $n =3$ and $i=2$}
\label{fig:opt-c-examp}
\end{figure}
Each $\q_{\mathfrak a}'$ with $h(\mathfrak a, i) = w$ and $\mathfrak a(X_i) = 1$ is satisfied in the window $\qr^+_{i, w} \D^>_i$ (and only in this window).
Analogously, each $\q_{\mathfrak a}'$ with $h(\mathfrak a, i) = w$ and $\mathfrak a(X_i) = 0$ is satisfied in the window $\qr^-_{i, w} \D^>_i$ (and only in this window).

For $0 \leq w \leq n+1$, let $\qr_{w} = \qr^+_{n,w-1} \cup \qr^-_{n,w}$ if $w \leq n$, and $\qr_{w} = \qr^+_{n,w-1}$ if $w = n+1$. It follows that
\begin{equation}\label{eq:qintoptp31}
  \qr_{w} = (\textstyle\bigcup\{\D_{\mathfrak a} \mid h(\mathfrak a)=w\})^{\leq n},
\end{equation}
that is, $\qr_{w}$ is the union of the ($(n+1)$-prefixes of encodings of) assignments $\mathfrak a$ to $n$ variables with $h(\mathfrak a)=w$.
Observe that, for $0 \leq i \leq n$,
\begin{equation}\label{eq:qintoptp4}
 T_{i,w'}(i+1) \in \qr_{w} \text{ iff there exists } \mathfrak a \text{ with } \mathfrak a(X_i) = 1, h(\mathfrak a, i) = w', h(\mathfrak a) = w,
\end{equation}
and analogously for $F_{i,w'}(i+1) \in \qr_{w}$.
Let
\[
\mathcal B^+ = \emptyset \qr_{n+1} \{H_{n+1}\} \{H_{n}\} \dots \{H_{1}\} \{Z\} \ \ \emptyset^N \qr_{n} \{H_{n}\} \{H_{n-1}\} \dots \{H_{1}\} \{Z\} \dots  \ \  \emptyset^N \qr_{1} \{H_{1}\} \{Z\} \ \ \emptyset^N \qr_{0} \{Z\}.
\]
$\mathcal B^+$ contains $(n+2)$-many `windows' separated by $\emptyset^N$. Each $\q_{\mathfrak a}'$ with $h(\mathfrak a) = w$ is satisfied in $\qr_w \{H_{w}\} \{H_{w-1}\} \dots \{H_{1}\} \{Z\}$.
For instance, $\q_{\mathfrak a}'$ from the example above is satisfied in the window $\qr^+_{0, 0} \D^>_0$ of $\mathcal C_0^+$, in the window $\qr^-_{1, 1} \D^>_1$ of $\mathcal C_1^+$, in the window $\qr^+_{2, 1} \D^>_2$ of $\mathcal C_2^+$, and in the window $\qr_2 \{H_{2}\} \{H_{1}\} \{Z\}$ of $\mathcal B^+$.

Let $E^+_0 = \{\D, \mathcal B^+, \mathcal C^+_i \mid 0 \leq i \leq n\}$.
We now show that 
\begin{itemize}
\item[$(e)$] a $\Qint$-query $\q$ fits $E^+_0$ iff $\q_{\mathfrak a} \models \q$, for some assignment $\mathfrak a$
\end{itemize}

$(\Leftarrow)$ Let $\mathfrak a$ be an assignment. It suffices to show that $\q_{\mathfrak a}$ fits $E^+_0$.
Clearly, $\D, 0 \models \q_{\mathfrak a}'$ by~\eqref{eq:qintoptp1}.
For $0 \leq i \leq n$, $\qr^+_{i, h(\mathfrak a, i)} \D^>_i, 0 \models \q_{\mathfrak a}'$ if $\mathfrak a(X_i) = 1$, and $\qr^-_{i, h(\mathfrak a, i)} \D^>_i, 0 \models \q_{\mathfrak a}'$ if $\mathfrak a (X_i) = 0$ by~\eqref{eq:qintoptp2}.
Thus, $\mathcal C^+_i, 0 \models \q_{\mathfrak a}$.
Finally, $\mathcal B^+, 0 \models \q_{\mathfrak a}$ because $\qr_{h(\mathfrak a)} \{H_{h(\mathfrak a)}\} \{H_{h(\mathfrak a)-1}\} \dots \{H_{1}\} \{Z\}, 0 \models \q_{\mathfrak a}'$ by~\eqref{eq:qintoptp31}.

$(\Rightarrow)$ Suppose $\q = \Diamond \q' \in \Qint$ with $\q' = \rho_0 \nxt \rho_1 \nxt \dots \nxt \rho_t$ fits $E^+_0$.
Recall that $\rho_0 \neq \emptyset$ and observe that $\rho_0$ contains exactly one atom, which is one of $Z, H_w, B, T_{i, w}, F_{i, w}$.
Indeed, if $Z \in \rho_0$, $H_w \in \rho_0$, or $B \in \rho_0$, then $|\rho_0| = 1$ by the structure of $\mathcal B^+$.
If $T_{i, w} \in \rho_0$, then $\rho_0 = \{ T_{i, w} \}$ by the structure of $\mathcal C^+_i$, and similarly for $F_{i, w} \in \rho_0$.
In the same way we show that $|\rho_j| \leq 1$, $1 \leq j \leq t$, and if $\rho_j$ contains a symbol, then it is from the set above.
If $\rho_0 = \{ Z\}$, then, by the structure of $\mathcal B^+$, $t = 0$ and $\q_{\mathfrak a} \models \q$ for any assignment $\mathfrak a$.
If $\rho_0 = \{ H_w\}$, then, by the structure of $\mathcal B^+$, $\{H_{w}\} \{H_{w-1}\} \dots \{H_{1}\} \{Z\}, 0 \models \q'$.
Take an assignment $\mathfrak a$ making all the variables true.
Clearly, $\q_{\mathfrak a} \models \q$. Now, suppose $\rho_0 = \{ B\}$.
If $t = 0$, we are done similarly to the case $\rho_0 = \{ Z \}$.
Let $\rho_{j_0}$ be the next non-empty $\rho_j$ after $\rho_0$, which must exist because $\rho_t \neq \emptyset$.
If $\rho_{j_0} = \{ Z \}$ or $\rho_{j_0} = \{ H_w \}$, we are done by the same argument as above.
We consider the case $\rho_{j_0} = \{ T_{i_0,w_0} \}$ ($\rho_{j_0} = \{ F_{i_0,w_0} \}$ is analogous). 
By the structure of $\mathcal C^+_i$, we have $\qr^+_{i_0, w_0} \D^>_{i_0}, 0 \models \q'$.
If $j_0 = t$, take any assignment $\mathfrak a$ with $\mathfrak a(X_{i_0}) = 1$, $h(\mathfrak a, i_0) = w_0$. It follows from~\eqref{eq:qintoptp2} that $\q_{\mathfrak a} \models \q$ and we are done.
Otherwise, let $\rho_{j_1}$ be the next non-empty $\rho_j$ after $\rho_{j_0}$.
If $\rho_{j_1} = \{ Z\}$, then by the structure of $\mathcal B^+$, $t = j_1$.
Consider the window in $\mathcal B^+$ such that $\qr_{w} \{H_{w}\} \{H_{w-1}\} \dots \{H_{1}\} \{Z\}, 0 \models \q'$. Then $T_{i_0,w_0}(i_0+1) \in \qr_{w}$ and, by~\eqref{eq:qintoptp4}, there exists $\mathfrak a$ with $\mathfrak a(X_{i_0}) = 1$, $h(\mathfrak a, i_0) = w_0$, and $h(\mathfrak a) = w$.
It is immediate to check that $\q_{\mathfrak a} \models \q$.
The case $\rho_{j_1} = \{ H_{w}\}$ is analogous.
Let $\rho_{j_1} = \{ T_{i_1,w_1} \}$ ($\rho_{j_1} = \{ F_{i_1,w_1} \}$ is left to the reader).
By the structure of $\mathcal C_{i_1}^+$, we have $\qr^+_{i_1, w_1} \D^>_{i_1}, 0 \models \q'$.
By~\eqref{eq:qintoptp3}, there is an assignment $\mathfrak a_1$ with $\mathfrak a_1(X_{i_0}) = 1$ if $\rho_{j_0} = \{T_{i_0,w_0}\}$, and $\mathfrak a_1(X_{i_0}) = 0$ if $\rho_{j_0} = \{F_{i_0,w_0}\}$, $h(\mathfrak a_1, i_0) = w_0$, $\mathfrak a_1(X_{i_1}) = 1$ and $h(\mathfrak a_1, i_1) = w_1$.
If $j_1 = t$, it is readily verified that $\q_{\mathfrak a_1} \models \q$.
Otherwise, let $j_2$ be the next non-empty $\rho_j$ after $\rho_{j_1}$.
If $\rho_{j_2} = \{ Z\}$, then by the structure of $\mathcal B^+$, $t = j_2$.
Consider the window in $\mathcal B^+$ such that $\qr_{w} \{H_{w}\} \{H_{w-1}\} \dots \{H_{1}\} \{Z\}, 0 \models \q'$.
If $\rho_{j_1} = \{T_{i_1,w_1}\}$, we have $T_{i_1,w_1}(i_1+1) \in \qr_{w}$ and, by~\eqref{eq:qintoptp4}, there exists $\mathfrak a$ with $\mathfrak a(X_{i_1}) = 1$, $h(\mathfrak a, i_1) = w_1$, and $h(\mathfrak a) = w$.
 Similarly, if $\rho_{j_1} = \{F_{i_1,w_1}\}$, there exists $\mathfrak a$ with $\mathfrak a(X_{i_1}) = 0$.
Aiming to produce $\mathfrak a'$ such that $\q_{\mathfrak a'} \models \q$, we note that we cannot simply take the latter $\mathfrak a$, because it is not guaranteed that $\q_{\mathfrak a} \models \nxt^{j_0} \rho_{j_0}$.
Instead, we must combine $\mathfrak a_1$ with $\mathfrak a$ in the following way.
Take $\mathfrak a'$ that sets $X_{0}, \dots, X_{i_1}$ in the same way as $\mathfrak a_1$ and $X_{i_1+1}, \dots, X_n$ in the same way as $\mathfrak a$. It follows that $\mathfrak a'(X_{i_l}) = 1$ if $\rho_{j_l} = \{T_{i_l,w_l}\}$, and $\mathfrak a'(X_{i_l}) = 0$ if $\rho_{j_l} = \{F_{i_l,w_l}\}$, $h(\mathfrak a', i_l) = w_l$, for $0 \leq l \leq 1$, and $h(\mathfrak a') = w$.
It now easily follows that $\q_{\mathfrak a'} \models \q$. The proof for $\rho_{j_2} = \{ H_w\}$ is similar.
Let $\rho_{j_2} = \{ T_{i_2,w_2} \}$ ($\rho_{j_2} = \{ F_{i_2,w_2} \}$ is left to the reader). By the structure of $\mathcal C_{i_2}^+$, we have $\qr^+_{i_2, w_2} \D^>_{i_2}, 0 \models \q'$.
By~\eqref{eq:qintoptp3}, there is an assignment $\mathfrak a_2$ with $\mathfrak a_2(X_{i_1}) = 1$ if $\rho_{j_1} = \{T_{i_1,w_1}\}$, and $\mathfrak a_2(X_{i_1}) = 0$ if $\rho_{j_1} = \{F_{i_1,w_1}\}$, $h(\mathfrak a_2, i_1) = w_1$, $\mathfrak a_2(X_{i_2}) = 1$ and $h(\mathfrak a_2, i_2) = w_2$.
Again, we cannot assume that $\q_{\mathfrak a_2} \models \q$ because it is not guaranteed that $\q_{\mathfrak a_2} \models \nxt^{j_0} \rho_{j_0}$.
However, $\mathfrak a_2$ can be combined with $\mathfrak a_1$ above to obtain $\mathfrak a'$ that sets $X_{0}, \dots, X_{i_1}$ in the same way as $\mathfrak a_1$ and $X_{i_1+1}, \dots, X_n$ in the same way as $\mathfrak a_2$.
If $j_2 = t$, it is immediate to verify that $\q_{\mathfrak a'} \models \q$ and we are done.
Otherwise, we continue in the same manner as above.

As a result, we obtain the sequence $0 < j_0 < \dots < j_k$ such that $\rho_{j_l} \neq \emptyset$, $0 \leq l  \leq k$, $\rho_{j_l} = \{ T_{i_l, w_l}\}$ or $\rho_{j_l} = \{ F_{i_l, w_l}\}$, for $0 \leq l \leq k-1$, and $\rho_{j_k} = \{ Z \}$ or $\rho_{j_k} = \{ H_w \}$.
Then, for $1 \leq l \leq k-1$, there exists an assignment $\mathfrak a_l$ such that $\mathfrak a_l (X_{i_{l-1}}) = 1$ iff $\rho_{j_{l-1}} = \{ T_{i_{l-1}, w_{l-1}}\}$, $\mathfrak a_l (X_{i_{l}}) = 1$ iff $\rho_{j_{l}} = \{ T_{i_{l}, w_{l}}\}$, $h(\mathfrak a_l, i_{l-1}) = w_{l-1}$, and $h(\mathfrak a_l, i_{l}) = w_{l}$.
Moreover, there exists an assignment $\mathfrak a$ with $\mathfrak a(X_{i_{k-1}}) = 1$ iff $\rho_{j_{k-1}} = \{ T_{i_{k-1}, w_{k-1}}\}$, $h(\mathfrak a, i_{k-1}) = w_{k-1}$, and $h(\mathfrak a) = w$, where $w$ is such that $T_{i_{k-1},w_{k-1}}(i_{k-1}+1) \in \qr_{w}$ or $F_{i_{k-1},w_{k-1}}(i_{k-1}+1) \in \qr_{w}$.
We combine the assignments $\mathfrak a_1, \mathfrak a_2, \dots, \mathfrak a_{k-1}, \mathfrak a$ into $\mathfrak a'$ as follows.
It sets the variables $X_0, \dots, X_{i_1}$ as $\mathfrak a_1$, $X_{i_1+1}, \dots, X_{i_2}$ as $\mathfrak a_2$, \dots, $X_{i_{k-2}+1}, \dots, X_{i_{k-1}}$ as $\mathfrak a_{k-1}$, and the remaining variables $X_{i_{k-1}+1}, \dots, X_n$ as $\mathfrak a$.
It follows that $\q_{\mathfrak a'} \models \q$.
This completes the proof of the case $\rho_0 = \{ B\}$.
The proof for the remaining cases $\rho_0 = \{ T_{i,w}\}$ or $\rho_0 = \{ F_{i,w}\}$ easily follows from the proof for $\rho_0 = \{ B\}$ above. Thus, we obtain $(e)$.

Now, we define the data instances $\D^+_c$, for the clauses $0 \leq c \leq m$, such that $(b)$ holds.
Let the $c$th clause be $X_{i_0} \lor X_{i_1} \dots \lor X_{i_k} \lor \bar X_{j_{0}} \lor \bar X_{j_{1}} \dots \lor \bar X_{j_l}$.
Then
\begin{multline*}
\D^+_c = \emptyset \D^<_{i_0} \{T_{i_0,0}, \dots, T_{i_0,i_0}\}\D^>_{i_0} \emptyset^N \D^<_{i_1} \{T_{i_1,0}, \dots, T_{i_1,i_1}\}\D^>_{i_1} \emptyset^N \dots \D^<_{i_k} \{T_{i_k,0}, \dots, T_{i_k,i_k}\}\D^>_{i_k} \emptyset^N \\
 \D^<_{j_0} \{F_{j_0,0}, \dots, F_{j_0,j_0}\}\D^>_{j_0} \emptyset^N  \D^<_{j_1} \{F_{j_1,0}, \dots, F_{j_1,j_1}\}\D^>_{j_1} \emptyset^N \dots \D^<_{j_l} \{F_{j_l,0}, \dots, F_{j_l,j_l}\}\D^>_{j_l} \emptyset^N.
\end{multline*}
Intuitively, $\D^+_c$ contains $(k+1)+(l+1)$ windows such that an assignment $\mathfrak a$ satisfies $X_{i_s}$ iff $\q'_{\mathfrak a}$ is satisfied in the window $\D^<_{i_s} \{T_{i_s,0}, \dots, T_{i_s,i_s}\}\D^>_{i_s}$;
similarly, $\mathfrak a$ satisfies $\bar X_{j_s}$ iff $\q'_{\mathfrak a}$ is satisfied in the window $\D^<_{j_s} \{F_{j_s,0}, \dots, F_{j_s,j_s}\}\D^>_{j_s}$. Thus, we have $(b)$.

In what follows we define $E^- = \{\D^-\}$ such that $(c)$ and $(d)$ hold.
By $(e)$, to ensure $(d)$ we only need $\D^-, 0 \models \q$, for every $\q \in \Qint$ that is \emph{strictly weaker} than some $\q_{\mathfrak a}$.
Recall that, for any $\mathfrak a$, $n+3 \leq \dep(\q_{\mathfrak a}) \leq n+3 + n+1$, with $\dep(\q_{\mathfrak a}) = n+3+h(\mathfrak a)$. For every $0 \leq w \leq n+1$, we construct $\D^-_w$ such that
\begin{itemize}
	\item[$(f)$] $\emptyset \D^-_w, 0 \models \q$ iff $\q \in \Qint$ is strictly weaker than some $\q_{\mathfrak a}$ with $h(\mathfrak a) = w$.
\end{itemize}
Recall that $\q_{\mathfrak a}$ takes the form~\eqref{eq:qintoptp0}. Thus, a strictly weaker $\q$ must have one of $B$, $V_{0, w'}$, $V_{1, w'}$, \dots, $V_{n, w'}$, $0 \leq w' \leq n$, $H_{w}$, $H_{w-1}$, \dots, $H_1$, $Z$ missing. Consider the data instance
\[
\delta_0 \delta_1 \dots \delta_{n+w+2} = \{B\} \{T_{0,w'}, F_{0,w'} \mid w' \leq 0\} \{T_{1,w'}, F_{1,w'} \mid w' \leq 1\} \dots \{T_{n,w'}, F_{n,w'} \mid w' \leq n\} \{H_w\} \{H_{w-1}\} \dots \{H_1\} \{Z\}
\]
and take
\[
\D^-_w = \emptyset \delta_1 \dots \delta_{n+w+2} \emptyset^N  \delta_0 \emptyset \delta_2 \dots \delta_{n+w+2} \dots \emptyset^N \delta_0 \delta_1 \dots \delta_{n+w} \emptyset \delta_{n+w+2} \emptyset^N \delta_0 \delta_1 \dots \delta_{n+w+1}.
\]
So, we obtain $(f)$. It remains to take $\D^- = \emptyset \D^-_0 \emptyset^N \D^-_1 \emptyset^N \dots \D^-_{n+1}$. Then we have $(d)$ and it is readily seen that $(c)$ holds as well. This completes the proof of the $\OptP$-lower bound for counting $\lng(E, \Qint)$. 
The lower bound for $\short(E, \Qint)$ is shown using a similar  reduction from $\sharp \textsc{Min-Card-Sat}$ since, by $(a)$, $|\short(E, \Qint)|$ for $E$ constructed above, coincides with the number of cardinality-minimal assignments satisfying $\varphi$.  
\end{proof}

%

\section{Proof of Lemma~\ref{th:most-gen-poly}}\label{app:most-gen}

\noindent
\textbf{Lemma~\ref{th:most-gen-poly}.} \emph{
A query $\q \in \Qpd$ is the unique element of $\sepmg(E,\Qpd)$ iff $\q = \q_{\pi}$, for a separating path $\pi$ of the form~\eqref{eq:sep-pi-cap} in $\mathfrak G^{\cap}$ containing only $\hookrightarrow$-edges, such that $\rho_\ell = \emptyset$ implies $|\avec{l}(\avec{n}_\ell)| =1$, and there is a containment witness for $\q_{\pi'}$ and  $\q_{\pi}$, for each separating path $\pi'$ in $\mathfrak G^{\cap}$.}

\begin{proof}
Throughout this proof, it will be convenient to call a path of $\mathfrak G$ \emph{separating} if its last edge is of the form $\avec{s} \to_\rho (\avec{n}', \avec{\infty})$ with $\rho \neq \emptyset$. It is readily seen that Proposition~\ref{th:sepms-unique-crit} holds with this definition too.

$(\Leftarrow)$ Let $\pi$ in the form~\eqref{eq:sep-pi-cap} be such that there is a containment witness for $\q_{\pi'}$ and $\q_\pi$, for each separating path $\pi'$ in $\mathfrak G^\cap$. 
Consider the path $\nu = \avec{-1} \to_{\rho_0} \avec{s}_0 \to_{\rho_1} \dots \to_{\rho_{\ell-1} }\avec{s}_{\ell-1} \to_{\tau_\ell }\avec{s}_\ell$ in $\mathfrak G$, 
which has the same nodes $\avec{s}_i = (\avec{n}_i, \avec{m}_i)$, $0 \le i \le \ell$, and the same labels $\rho_0, \dots, \rho_{\ell-1}$ as $\pi$, and whose last label $\tau_\ell$ is as in the definition of $\q_\pi$.
We claim that $\nu$ is a separating path in $\mathfrak G$.
Indeed, for $i < \ell$, and for $i = \ell$ if $\rho_\ell \neq \emptyset$, the edges of $\nu$ are in $\mathfrak G$ by the definition of $\hookrightarrow$.
If $\rho_\ell = \emptyset$, then the time points where $\tau_\ell = \avec{l}(\avec{n}_\ell)$ holds form a subset of those where $\emptyset$ holds containing every $n_{\ell,j}$ in $\D_j^+$; so $\avec{s}_{\ell-1} \to_{\emptyset} (\avec{n}_\ell, \avec{\infty})$ implies $\avec{s}_{\ell-1} \to_{\tau_\ell} (\avec{n}_\ell, \avec{\infty})$.
Moreover, $\avec{m}_\ell = \avec{\infty}$ as $\pi$ is separating, and $\tau_\ell \neq \emptyset$ by the condition on $\rho_\ell$.
We show that there is a containment witness for $\q_{\nu'}$ and $\q_\nu$, for each separating path $\nu'$ in $\mathfrak G$. 
Take such a $\nu' = \avec{-1} \to_{\rho_0'} \avec{s}_0' \to_{\rho_1'} \dots \to_{\rho_{\ell'}'} \avec{s}_{\ell'}'$ with $\avec{s}_i' = (\avec{n}_i', \avec{m}_i')$.
Let its counterpart in $\mathfrak G^\cap$ be $\pi' = \avec{-1} \Rightarrow_{\rho_{\avec{-1}, \avec{s}_0'}} \avec{s}_0' \Rightarrow_{\rho_{\avec{s}_0', \avec{s}_1'}} \dots \Rightarrow_{\rho_{\avec{s}_{\ell'-1}', \avec{s}_{\ell'}'}} \avec{s}_{\ell'}'$. 
Clearly, by~\eqref{eq:intersection1}, there is a containment witness for $\q_{\nu'}$ and $\q_{\pi'}$ and $\pi'$ is a separating path in $\mathfrak G^\cap$.
If the last edge of $\pi'$ is $\hookrightarrow_\emptyset$ and $|\avec{l}(\avec{n}_{\ell'}')| = 1$, then the last label of $\q_{\pi'}$ is $\avec{l}(\avec{n}_{\ell'}')$, which coincides with $\rho_{\ell'}'$ since $\emptyset \neq \rho_{\ell'}' \subseteq \avec{l}(\avec{n}_{\ell'}')$.
Now, there is a containment witness for $\q_{\pi}$ and $\q_{\nu}$, for $\q_{\pi'}$ and $\q_\pi$, and for $\q_{\nu'}$ and $\q_{\pi'}$.
Thus, by composition, we have a containment witness for $\q_{\nu'}$ and $\q_\nu$ as required.
It remains to observe that $\nu$ is the only separating path in $\mathfrak G$ with this property: for two such paths, their queries are equivalent, hence equal as they are in normal form, and so the paths coincide.
We are done by Proposition~\ref{th:sepms-unique-crit} and Lemma~\ref{lem:containment}.

$(\Rightarrow)$ By Proposition~\ref{th:sepms-unique-crit}, there exists a separating path $\pi$ in $\mathfrak G$ such that $\q = \q_\pi$ and $\q_\nu \models \q_\pi$ for each separating path $\nu$ in $\mathfrak G$. Let the sequence of vertices of $\pi$ be $\avec{-1}, \avec{s}_0, \dots, \avec{s}_n$, with $\avec{s}_i = (\avec{n}_i, \avec{m}_i)$.
Here and below, we use that, for separating paths $\nu_1$ and $\nu_2$ of $\mathfrak G$ of the same length, $\q_{\nu_1} \models \q_{\nu_2}$ iff each label of $\nu_1$ contains the corresponding label of $\nu_2$: by Lemma~\ref{lem:containment}, as both queries are in normal form, there is a containment witness for them, and it must be the identity, being monotone with $h(0) = 0$.

We claim that
\[
\pi' = \avec{-1} \hookrightarrow_{\rho_{\avec{-1}, \avec{s}_0}} \avec{s}_0 \hookrightarrow_{\rho_{\avec{s}_0, \avec{s}_1}} \avec{s}_1 \dots \hookrightarrow_{\rho_{\avec{s}_{n-1}, \avec{s}_{n}}} \avec{s}_{n}
\]
is a separating path in $\mathfrak G^\cap$. Indeed, since $\avec{-1} \to_{\rho_0} \avec{s}_0$  in $\mathfrak G$, it follows that $\avec{-1} \Rightarrow_{\rho_{\avec{-1}, \avec{s}_0}} \avec{s}_0$ for $\Rightarrow \in \{\hookrightarrow, \leadsto\}$. Suppose first that $n > 0$ (for $n = 0$, the only edge is treated as the case $i = n$ below). To see that $\avec{-1} \hookrightarrow_{\rho_{\avec{-1}, \avec{s}_0}} \avec{s}_0$, consider all the paths $\nu = \avec{-1} \to_{\rho} \avec{s}_0 \to_{\rho_1} \avec{s}_1 \dots \to_{\rho_n}\avec{s}_n$, where $\rho_i$ are as in $\pi$. Because they are all separating, we have $\q_\nu \models \q_\pi$, and so, by the observation above, $\rho \models \rho_0$ for each $\avec{-1} \to_{\rho} \avec{s}_0$. It follows by~\eqref{eq:intersection1} that $\rho_{\avec{-1}, \avec{s}_0} \models \rho_0$. Obviously, $\rho_0 \models \rho_{\avec{-1}, \avec{s}_0}$, so $\rho_0 =\rho_{\avec{-1}, \avec{s}_0}$ and $\avec{-1} \hookrightarrow_{\rho_{\avec{-1}, \avec{s}_0}} \avec{s}_0$. Similarly, using the fact that $\avec{s}_{i-1} \to_{\rho_i} \avec{s}_i$ is in $\mathfrak G$ and~\eqref{eq:intersection1}, we obtain $\rho_i =\rho_{\avec{s}_{i-1}, \avec{s}_i}$ and $\avec{s}_{i-1} \hookrightarrow_{\rho_{\avec{s}_{i-1}, \avec{s}_i}} \avec{s}_i$ for $i < n$. To show the same for $i = n$, consider first the case $\avec{s}_{n-1} \not \to_{\emptyset} \avec{s}_n$. Then all the paths $\nu = \avec{-1} \to_{\rho_0} \avec{s}_0 \to_{\rho_1} \avec{s}_1 \dots \to_{\rho_{n-1}} \avec{s}_{n-1} \to_{\rho}\avec{s}_n$, where $\rho_i$ are as in $\pi$, are separating, so $\q_\nu \models \q_\pi$ and $\rho \models \rho_n$. Using the argument above we obtain $\rho_n =\rho_{\avec{s}_{n-1}, \avec{s}_n}$ and $\avec{s}_{n-1} \hookrightarrow_{\rho_{\avec{s}_{n-1}, \avec{s}_n}} \avec{s}_n$. Alternatively, if $\avec{s}_{n-1} \to_{\emptyset} \avec{s}_n$, we readily obtain $\avec{s}_{n-1} \hookrightarrow_{\emptyset} \avec{s}_n$ from the definition of $\hookrightarrow$.
It remains to show that $\rho_{\avec{s}_{n-1}, \avec{s}_{n}} = \emptyset$ implies $|\avec{l}(\avec{n}_n)| =1$. Suppose $\rho_{\avec{s}_{n-1}, \avec{s}_{n}} = \emptyset$, then $\avec{s}_{n-1} \to_\emptyset \avec{s}_{n}$. 
Suppose, for the sake of contradiction, that $|\avec{l}(\avec{n}_n)| \geq 2$, and let $A, B \in \avec{l}(\avec{n}_n)$ be distinct.
As $\avec{s}_{n-1} \to_\emptyset \avec{s}_{n}$, it follows, as in the proof of $(\Leftarrow)$, that $\avec{s}_{n-1} \to_{\{A\}} \avec{s}_{n}$ and $\avec{s}_{n-1} \to_{\{B\}} \avec{s}_{n}$.
We observe that both $\pi_1 = \avec{-1} \to_{\rho_0} \avec{s}_0 \dots \to_{\rho_{n-1}}\avec{s}_{n-1} \to_{\{A\}} \avec{s}_{n}$ and $\pi_2 = \avec{-1} \to_{\rho_0} \avec{s}_0 \dots \to_{\rho_{n-1}}\avec{s}_{n-1} \to_{\{B\}} \avec{s}_{n}$ are separating paths in $\mathfrak G$. But because $\rho_n \neq \emptyset$ in $\pi$, we cannot have both $\{A\} \models \rho_n$ and $\{B\} \models \rho_n$, so, by the observation above, either $\q_{\pi_1} \not \models \q_\pi$ or $\q_{\pi_2} \not \models \q_\pi$, which is a contradiction.
Hence, in this case $\rho_n = \avec{l}(\avec{n}_n)$, as $\emptyset \neq \rho_n \subseteq \avec{l}(\avec{n}_n)$. So, in all cases, $\q_{\pi'} = \q_\pi = \q$.

Now, we show that any separating path
\[
\nu' = \avec{-1} \Rightarrow_{\rho_{\avec{-1}, \avec{s}_0'}} \avec{s}_0' \Rightarrow_{\rho_{\avec{s}_0', \avec{s}_1'}} \avec{s}_1' \dots \Rightarrow_{\rho_{\avec{s}_{l-1}', \avec{s}_{l}'}} \avec{s}_{l}'
\]
in $\mathfrak G^\cap$ is such that there is a containment witness for $\q_{\nu'}$ and $\q_{\pi'}$. Recall that the path $\pi$ with $\rho_0 = \rho_{\avec{-1}, \avec{s}_0}$, $\rho_i = \rho_{\avec{s}_{i-1}, \avec{s}_i}$ for $1 \leq i \leq n-1$, and $\rho_n = \rho_{\avec{s}_{n-1}, \avec{s}_n}$ if $\rho_{\avec{s}_{n-1}, \avec{s}_n} \neq \emptyset$ and $\rho_n = \avec{l}(\avec{n}_n)$ otherwise, is such that $\q_\nu \models \q_\pi$ for each separating path
\[
\nu = \avec{-1} \to_{\rho_0^\nu} \avec{s}_0' \dots \to_{\rho_{l-1}^\nu} \avec{s}_{l-1}' \to_{\rho_{l}^\nu} \avec{s}_{l}'
\]
in $\mathfrak G$. We need the following result:
\begin{lemma} 
There exists a sequence $0 = i_0 < i_1 < \dots < i_n \leq l$ such that $\rho_{i_0}^\nu \models \rho_0$, \dots, $\rho_{i_n}^\nu \models \rho_n$ for all $\nu$ in $\mathfrak G$ as above.
\end{lemma}
\begin{proof}
For $i_0 = 0$, the result is straightforward given that $\q_\nu \models \q_\pi$ for every $\nu$.
It will be convenient, for a path $\mu$ of the form $\avec{s}_0 \to_{\rho'_1} \dots \to_{\rho'_k} \avec{s}_k$ in $\mathfrak G$, with $\avec{s}_0 \neq \avec{-1}$, to define the query $\q_\mu = \Diamond \rho_1' \Diamond \rho_2' \Diamond \dots \Diamond \rho_k'$ and for a path $\pi$ in $\mathfrak G$ and $0 < i \leq n$, to define $\pi^i$ as $\avec{s}_{i-1} \to_{\rho_{i}} \dots \to_{\rho_n} \avec{s}_n$, and similarly $\nu^i$ as $\avec{s}_{i-1}' \to_{\rho_{i}^\nu} \dots \to_{\rho_l^\nu} \avec{s}_l'$, for $0 < i \leq l$.
We use the following observations, where all queries involved are in normal form, so that $\models$ can be replaced by containment witnesses:
$(\alpha)$ $\q_\nu \models \q_\pi$ implies $\q_{\nu^1} \models \q_{\pi^1}$, and $\q_{\nu^i} \models \q_{\pi^j}$ implies $\q_{\nu^{i+1}} \models \q_{\pi^{j+1}}$, for $i < l$ and $j < n$, since a witness maps $\rho_j$ to a position $\geq 1$;
$(\beta)$ if $\rho_i^\nu \not\models \rho_j$, then $\q_{\nu^i} \models \q_{\pi^j}$ iff $\q_{\nu^{i+1}} \models \q_{\pi^j}$, for $i < l$, and $\q_{\nu^l} \not\models \q_{\pi^j}$ for $i = l$, since no witness can map $\rho_j$ to the position of $\rho_i^\nu$;
$(\gamma)$ labels of different paths $\nu$ at different positions can be combined into a single separating path of $\mathfrak G$.
We first establish that:
\begin{description}
  \item[$(i_1)$] there exists $i_1$ such that $\rho_{i_1}^\nu \models \rho_1$ for every $\nu$ and $\q_{\nu^{i_1}} \models \q_{\pi^1}$ for every $\nu$
\end{description}
Indeed, suppose for the sake of contradiction that for all $0 < i \leq l$ either $\rho_i^\nu \not \models \rho_1$ for some $\nu$ or $\q_{\nu^i} \not \models \q_{\pi^1}$ for some $\nu$. Take $i = 1$; if $\q_{\nu^1} \not \models \q_{\pi^1}$ for some $\nu$ then we immediately obtain a contradiction to $\q_{\nu} \models \q_{\pi}$ for all $\nu$. It means that $\rho_1^\nu \not \models \rho_1$ for some $\nu$. Denote $\rho_1^\nu$ by  $\rho_1^*$. Take $i = 2$; if $\q_{\nu^2} \not \models \q_{\pi^1}$ for some $\nu$ then we have a path $\avec{s}_0' \to_{\rho_1^*} \nu^2$ in $\mathfrak G$ such that $\q_{\avec{s}_0' \to_{\rho_1^*} \nu^2} \not \models \q_{\pi^1}$. By $(\beta)$, $(\gamma)$ and $(\alpha)$, this contradicts $\q_\nu \models \q_\pi$ for the corresponding separating path $\nu$. It implies that $\rho_2^\nu \not \models \rho_1$ for some $\nu$. Denote $\rho_2^\nu$ by $\rho_2^*$. We proceed in this manner and suppose we have not obtained a contradiction until $i = l-1$. This implies that we have $\rho_1^*, \dots, \rho_{l-1}^*$ such that $\rho_1^* \not \models \rho_1, \dots, \rho_{l-1}^* \not \models \rho_1$. Take $i = l$; if $\q_{\nu^l} \not \models \q_{\pi^1}$ for some $\nu$ then we have a path $\avec{s}_0' \to_{\rho_1^*} \dots \to_{\rho_{l-1}^*} \nu^l$ in $\mathfrak G$ such that $\q_{\avec{s}_0' \to_{\rho_1^*} \dots \to_{\rho_{l-1}^*} \nu^l} \not \models \q_{\pi^1}$. This is a contradiction. It implies that $\rho_l^\nu \not \models \rho_1$ for some $\nu$ and we denote $\rho_l^\nu$ by $\rho_l^*$. Now we have a path $\avec{s}_0' \to_{\rho_1^*} \dots \to_{\rho_l^*} \avec{s}_l'$ in $\mathfrak G$ such that $\q_{\avec{s}_0' \to_{\rho_1^*} \dots \to_{\rho_l^*}  \avec{s}_l'} \not \models \q_{\pi^1}$, which is a contradiction. We established $(i_1)$. Now we can show:
\begin{description}
  \item[$(i_2)$] there exists $i_2 > i_1$ such that $\rho_{i_2}^\nu \models \rho_2$ for every $\nu$ and $\q_{\nu^{i_2}} \models \q_{\pi^2}$ for every $\nu$
\end{description}
Indeed, suppose for the sake of contradiction that for all $i_1 < i \leq l$ either $\rho_i^\nu \not \models \rho_2$ for some $\nu$ or $\q_{\nu^i} \not \models \q_{\pi^2}$ for some $\nu$. Take $i = i_1+1$; if $\q_{\nu^{i}} \not \models \q_{\pi^2}$ for some $\nu$ then we immediately obtain a contradiction to $\q_{\nu^{i_1}} \models \q_{\pi^1}$ for all $\nu$ established by $(i_1)$. It means that  $\rho_{i_1+1}^\nu \not \models \rho_2$ for some $\nu$. Denote $\rho_{i_1+1}^\nu$ by $\rho_{i_1+1}^*$. Similarly to the proof above, we continue exploring possible values of $i \leq l$. We will obtain a contradiction at the latest for $i = l$ and the case $\rho_i^\nu \not \models \rho_2$ for some $\nu$. In that case, we will have $\q_{\avec{s}_{i_1}' \to_{\rho_{i_1+1}^*}\, \dots\, \to_{\rho_l^*}  \avec{s}_l'} \not \models \q_{\pi^2}$ which, by $(\beta)$, $(\gamma)$ and $(\alpha)$, contradicts $\q_{\nu^{i_1}} \models \q_{\pi^1}$ for all $\nu$.

Relying on $(i_2)$, we can prove $(i_3)$ with the same argument as above. After we have established $(i_n)$, the proof of the lemma is complete.
\end{proof}

We now use the sequence $0 = i_0 < i_1 < \dots < i_n \leq l$ from the lemma above. It follows by~\eqref{eq:intersection1} that $\rho_{\avec{-1}, \avec{s}_{0}'} \models \rho_{0}$, $\rho_{\avec{s}_{i_1-1}', \avec{s}_{i_1}'} \models \rho_1$, \dots, $\rho_{\avec{s}_{i_{n-1}-1}', \avec{s}_{i_{n-1}}'} \models \rho_{n-1}$. If $i_n < l$ or $\rho_{\avec{s}_{l-1}', \avec{s}_{l}'} \neq \emptyset$, then it also follows that $\rho_{\avec{s}_{i_{n}-1}', \avec{s}_{i_{n}}'} \models \rho_{n}$. Suppose $i_n = l$ and $\rho_{\avec{s}_{l-1}', \avec{s}_{l}'} = \emptyset$. Then $\avec{s}_{l-1}' \to_\emptyset \avec{s}_l'$: otherwise, all labels of this edge are non-empty and occur in some $\nu$, so $\rho_n \subseteq \rho_{\avec{s}_{l-1}', \avec{s}_{l}'} = \emptyset$, contrary to $\rho_n \neq \emptyset$.
Thus, as in the proof of $(\Leftarrow)$, the labels of this edge are subsets of $\avec{l}(\avec{n}_l')$, and $\rho_n \subseteq \{A\}$ for every $A \in \avec{l}(\avec{n}_l')$; as $\rho_n \neq \emptyset$, we obtain $\avec{l}(\avec{n}_l') = \rho_n$, which is the last label of $\q_{\nu'}$.
In either case, $h(k) = i_k$ is a containment witness for $\q_{\nu'}$ and $\q_{\pi'}$, which completes the proof of $(\Rightarrow)$.
\end{proof}

\end{document}